%% file: main.tex
\pdfoutput=1
\documentclass{article} %
\usepackage{iclr2027_conference,times}

\input{math_commands.tex}

\usepackage{hyperref}
\usepackage{url,cleveref}

\usepackage{algorithm}
\usepackage{amsthm}
\usepackage{algpseudocode}
\usepackage{booktabs}
\usepackage{multirow}
\algrenewcommand\algorithmicrequire{\textbf{Initialize:}}
\usepackage{mathtools}
\usepackage{graphicx,enumitem}
\usepackage{xcolor}
\newcommand{\rev}[1]{#1}

\newcommand{\worst}[1]{\ensuremath{\bm{#1}}}
\DeclarePairedDelimiter\abs{\lvert}{\rvert}
\DeclarePairedDelimiter{\paren}{(}{)}
\DeclarePairedDelimiter{\bracket}{[}{]}
\newcommand{\nn}{\nonumber}

\DeclarePairedDelimiter{\norm}{\|}{\|}
\DeclarePairedDelimiter{\bracec}{\{}{\}}
\newtheorem{theorem}{Theorem}

\newtheorem{lemma}{Lemma}
\newtheorem{proposition}{Proposition}
\newtheorem{assumption}{Assumption}
\newtheorem{remark}{Remark}

\newcommand{\zou}[1]{}
\title{GIRO: Robust Reinforcement Learning with Generative Model Induced Uncertainty Set}

\author{Zilong Deng \\
Arizona State University
\And
Alvaro Velasquez \\
Department of Computer Science \\
University of Colorado Boulder \\
\texttt{alvaro.velasquez@colorado.edu}
\And
Shaofeng Zou \\
School of Electrical, Computer and Energy Engineering \\
Arizona State University \\
\texttt{zou@asu.edu}
}

\iclrfinalcopy
\begin{document}

\maketitle

\begin{abstract}

Offline model-based reinforcement learning uses learned transition dynamics to generate training experience, but policies optimized against an estimated model may exploit its errors and fail under distribution shift. We introduce GIRO, a distributionally robust RL method that defines an uncertainty set of generative transition models through a training-loss budget. Because shared model parameters couple transitions across state–action pairs, the resulting set is generally non-rectangular, making robust policy evaluation challenging. GIRO alternates adversarial model updates with robust policy improvement. For robust policy evaluation, it uses a primal-only update that decreases policy value when the loss constraint is satisfied and reduces constraint violation otherwise. Under stated assumptions, we bound robust evaluation suboptimality and constraint violation and establish a stationarity guarantee for policy improvement. Across nine D4RL task–dataset combinations and eight test perturbations, GIRO attains the highest aggregate worst-case return and lowest aggregate across-perturbation variance among the compared methods.
\end{abstract}

\section{Introduction}

Reinforcement learning (RL) \citep{sutton1998reinforcement} has achieved strong empirical performance across a wide range of sequential decision-making problems, but its dependence on environment interaction can make training expensive, slow, and unsafe. A common strategy for improving data efficiency is to replace direct interaction with simulated experience, which can reduce reliance on costly or risky real-world interactions, support planning through simulated trajectories, and represent stochastic or multimodal transitions. Rather than relying on a hand-designed simulator, recent methods learn generative environment models \citep{ha2018recurrent} that predict future states conditioned on the agent's actions and can be used to generate synthetic trajectories for policy optimization.

Generative dynamics models, e.g., encoder-decoder architectures \citep{hafner2020mastering,hafner2023mastering,micheli2022transformers,wang2025drama}, and diffusion-based world models \citep{jiang2025world4rl,ding2024diffusion,alonso2024diffusion,li2025dawm}, have shown promise in modeling complex, high-dimensional transition distributions. These advances suggest that learned simulators can provide increasingly realistic training environments for downstream control.
However, policies optimized within a learned simulator may exploit model errors and consequently transfer poorly to the real environment. 

Distributionally robust RL \citep{ou2025sequential} offers a way to address this problem by optimizing a policy against the worst-case transition dynamics in an uncertainty set, rather than against a single learned simulator. Accounting for plausible model errors can discourage policies from relying on inaccurate simulated transitions. Applying this approach to generative dynamics models, however, raises two challenges. The uncertainty set must reflect what the offline data tell us about the model while allowing meaningful variation in its predicted transitions. Moreover, shared generative-model parameters jointly determine transitions across state–action pairs, generally yielding a non-rectangular uncertainty set for which standard robust dynamic programming methods do not directly apply.

Many classical robust MDP formulations construct an uncertainty set by placing a divergence or distance ball around the estimated transition distribution at each state–action pair \citep{shi2023the,panaganti2022sample,clement2021first,wang2025modelfree,wang2023robust,ho2026efficient,ma2022distributionally}. This approach is natural in tabular settings, where conditional distributions can be estimated from transition counts, and rectangularity enables Bellman-style optimization. In continuous or high-dimensional spaces, however, estimating and calibrating a separate uncertainty set for every state–action pair is difficult. Moreover, rectangular sets allow these distributions to vary independently, potentially admitting combinations of transitions that cannot be generated by any single model with shared parameters.

These limitations motivate us to define an uncertainty set through the parameters of a generative transition model. Building on the loss-budget construction of \citet{wen2026distributionally}, we include models whose training loss on the offline data falls below a prescribed threshold, constraining adversarial dynamics by their aggregate fit to observed transitions. This does not require a separate uncertainty radius at every state–action pair, and the construction retains the dependence among transitions induced by shared parameters.  
Moreover, within this uncertainty set, generative models can produce next states beyond those observed in the finite dataset, allowing the worst-case search to consider transitions that are absent from the observed samples. Parameterizing the set also turns the search over transition kernels into an optimization over model parameters, while shared parameters preserve dependencies across state–action pairs. This coupling makes the uncertainty set generally non-rectangular, creating the main challenge for robust policy evaluation and improvement.

To solve the resulting robust RL problem, we introduce Generative-model-Induced Robust Policy Optimization (GIRO), which alternates between robust policy evaluation and robust policy improvement. Robust policy evaluation is challenging because the loss-defined uncertainty set is generally non-rectangular and does not admit a simple projection in transition-kernel space \citep{wang2023policy,li2026policy}. We address this challenge by deriving model gradients using diffusion trajectories or VAE state–latent pairs, and by adapting a primal-only update for the adversarial model. The update decreases policy value when the model satisfies the loss budget and switches to reducing the loss when the budget is violated, without introducing dual variables or projecting transition kernels \citep{xu2021crpo,lan2020algorithms}. We establish bounds on the evaluation gap and constraint violation, followed by an approximate stationarity guarantee for policy improvement.

Finally, we evaluate GIRO on a range of D4RL benchmark tasks \citep{fu2020d4rl}, using both conditional VAE and diffusion models trained on the corresponding offline datasets. We evaluate the trained policies across eight disturbance settings, including additive state and action noise and changes to body mass and friction parameters. Our results show that GIRO achieves stronger worst-case performance under transition disturbances and maintains more consistent performance across different disturbance types.

\section{Related Work}
\noindent \textbf{Distributionally Robust RL.}
In distributionally robust RL, one seeks to optimize the worst-case return over an uncertainty set of transition kernels \citep{ou2025sequential}. Uncertainty sets are commonly distinguished by their coupling structure, e.g.,  $s$-rectangular, $(s,a)$-rectangular, $d$-rectangular and non-rectangular, and local geometry, e.g., total variation, chi-square, Kullback--Leibler (KL), or Wasserstein distance \citep{shi2023the,panaganti2022sample,clement2021first,wang2025modelfree,wang2023robust,ho2026efficient,ma2022distributionally}. 

Non-rectangular uncertainty sets couple multiple states or trajectories, so the Bellman equation generally fails, and convergence becomes more challenging. Recent methods for non-rectangular settings \citep{wang2026non,wang2023policy,li2026policy} are not directly applicable to our problem because they assume that the transition model \(P_{\xi}\) is
affine in \(\xi\) and require projecting the model parameter \(\xi\) onto an
explicit uncertainty set.   Our uncertainty set is defined by the generative model parameters and its
training loss, so it does not allow such a projection. 
Parametric RMDPs are closely related to our work, as our uncertainty set is also parameterized. However, existing formulations typically assume them to be rectangular, e.g., \citep{black2022robust}, whereas ours is non-rectangular and couples transitions across state--action pairs.

\noindent\textbf{RL using Generative World Models.}
Model-based RL is often more sample-efficient than direct policy learning, as it first learns a generative model for the transition dynamics and then optimizes the policy using that \cite{agarwal2020model,li2024q}. A widely used class of world models is latent world models, which typically follow an encoder--decoder architecture coupled with a latent dynamics model \citep{hafner2020mastering, hafner2023mastering,micheli2022transformers,wang2025drama, li2025dawm}. More recently, diffusion-based world models have also been explored for generating imagined states \citep{jiang2025world4rl, ding2024diffusion, alonso2024diffusion}. Policies are then trained on synthetic data produced by these generative models. However, more expressive generative models do not by themselves ensure that policies trained on synthetic trajectories are robust to errors in the learned dynamics; during optimization, a policy may exploit those errors and perform poorly in the real environment. In contrast, we explicitly account for potential errors in the learned dynamics by optimizing policies against worst-case transition models within a training-loss-constrained uncertainty set. 

\section{Preliminaries}\label{Sec:Problem Formulation}
\textbf{MDPs and Offline RL.}
We consider a Markov decision process (MDP) defined by the tuple
\(\paren*{\mathcal{S}, \mathcal{A}, \mathsf{P}, R, \gamma}\), where
\(\mathcal{S}\) denotes the state space, \(\mathcal{A}\) denotes the action
space, \(\mathsf{P}:\mathcal{S}\times\mathcal{A}\to\Delta(\mathcal{S})\) is the
transition kernel, and \(\mathsf{P}(\cdot| s,a)\) denotes the probability distribution of the next state after taking action \(a\) in state \(s\).
The function \(R:\mathcal{S}\times\mathcal{A}\to\mathbb{R}\) denotes the
reward function with $R(s,a)\in[0,1]$, $\rho\in \Delta(\mathcal{S})$ is the initial state distribution, and \(\gamma\in[0,1)\) is the discount factor. A \textit{stationary} policy $\pi : \mathcal{S} \to \Delta(\mathcal{A})$ maps each state to a distribution over actions. In this work, we denote by $d_{\pi,s}^{\mathsf{P}}$ the occupancy measure of policy $\pi$ starting from initial state $s$ under transition kernel $\mathsf{P}$. For an initial state distribution $\rho \in \Delta(\mathcal{S})$, we define
$d_{\pi,\rho}^{\mathsf{P}} = \mathbb{E}_{s \sim \rho}\!\left[d_{\pi,s}^{\mathsf{P}}\right]$. We focus on the infinite-horizon discounted setting, in which both the transition kernel and the reward function are stationary.
The objective in standard RL is to find a policy
\(\pi\) that maximizes the expected discounted reward:
$\max_\pi
V_{\pi}^{\mathsf{P}}(s)
:=
\mathbb{E}_{\pi, \mathsf{P}}
\bracket*{
\sum_{t=0}^{\infty} \gamma^t R(s_t,a_t)
\,\middle|\, s_0=s
}.
$
The value function
under the initial state distribution \(\rho\) is given by
$
V_{\pi}^{\mathsf{P}}(\rho)
=
\mathbb{E}_{s\sim \rho}
\bracket*{
V_{\pi}^{\mathsf{P}}(s)
}.
$

In offline RL, the agent has access only to a fixed dataset of transitions collected from the underlying MDP,
$
\mathcal{D} = \bracec*{(s_i, a_i, s_i', R_i)}_{i=1}^{|\mathcal{D}|}.
$
The objective of offline RL is to learn a policy that maximizes the expected return in the true environment using only this offline dataset.

\noindent\textbf{Distributionally Robust MDPs.}
In distributionally robust MDPs, the goal is to find a
policy that is robust to uncertainty in the transition dynamics. When the transition kernel is uncertain, we represent the candidate kernels by an uncertainty set 
\(\mathcal{P}\). The goal is to find a policy \(\pi\) that maximizes the return under the
worst-case transition kernel within 
\(\mathcal{P}\):
\begin{align}\label{Eq:DRRL_problem}
    f = \max_{\pi}\min_{\mathsf P\in\mathcal{P}} V_{\pi}^{\mathsf P}(\rho).
\end{align}
The inner minimization problem $\min_{\mathsf P\in\mathcal{P}} V_{\pi}^{\mathsf P}(\rho)$ for a given $\pi$ is usually referred to as robust policy evaluation. The structure of the uncertainty set \(\mathcal{P}\) largely determines the difficulty of the robust RL problem. Uncertainty sets can be divided into two categories based on their coupling structure: rectangular and
non-rectangular. Two commonly used rectangular uncertainty
sets are \((s,a)\)-rectangular and \(s\)-rectangular uncertainty sets, defined
as follows:
\begin{align}
    (s,a)\text{-rectangular:}
    \quad
    \mathcal{P}
    =
    \prod_{(s,a)\in\mathcal{S}\times\mathcal{A}}
    \mathcal{P}_{s,a},
    \nonumber \qquad
    s\text{-rectangular:}
    \quad
    \mathcal{P}
    =
    \prod_{s\in\mathcal{S}}
    \mathcal{P}_{s}.
\end{align} 
Here, \(\mathcal P_{s,a}\subseteq\Delta(\mathcal S)\) is the set of admissible next-state distributions for a given state-action pair, whereas \(\mathcal P_s\subseteq\Delta(\mathcal S)^{\mathcal A}\) is a set of action-indexed collections \((\mathsf P (\cdot\mid s,a))_{a\in\mathcal A}\). Thus, \((s,a)\)-rectangularity allows transition distributions to vary independently across state-action pairs, while \(s\)-rectangularity allows coupling across actions at the same state but not across states.
A non-rectangular uncertainty set
\(\mathcal{P}\subseteq \Delta(\mathcal{S})^{\mathcal{S}\times\mathcal{A}}\)
 is neither \(s\)-rectangular nor \((s,a)\)-rectangular. 
 
 In this work, let $\xi$ be the parameter of the generative model for the transition dynamics, and we will construct a parameter set \(\Xi\subseteq\mathbb{R}^d\) such that the uncertainty set can be represented as
$
    \mathcal{P}     =
    \bracec*{\mathsf P_{\xi} : \xi\in\Xi}.
$
For non-rectangular uncertainty sets, transition distributions cannot in general be minimized independently across states, and the standard robust Bellman decomposition need not apply. In this work, we restrict attention to stationary Markov policies, a commonly used policy class in practical RL.
\section{Generative Model Induced Uncertainty Sets Construction}

To account for potential errors in the transition dynamics predicted by a generative model used as a simulator, we construct a model-induced uncertainty set for distributionally robust offline RL. Given an offline dataset, we train a generative transition model and a separate reward model. We then bound the transition model's empirical training loss to define an uncertainty set over its parameters and the corresponding transition kernels. We instantiate this construction with conditional diffusion models and conditional variational autoencoders (VAEs).

\noindent\textbf{Conditional Diffusion Model.}
We approximate the transition kernel $\mathsf P(\cdot\mid s,a)$ with a conditional diffusion model that generates the next state $s'$ from $(s,a)$. For the analysis, we adopt the SDE formulation of \citet{song2020score} and let $s' \sim \mathsf P(\cdot\mid s,a)$ denote a clean next-state sample from the true dynamics.

\textit{Forward process.}
The forward diffusion process evolves a clean next-state sample
$s'$ into a sequence of progressively noisier states. Let $x_k$
denote the state at diffusion time $k\in[0,K]$, with $x_0 = s'$, where $k$ indexes the
continuous diffusion process. The forward dynamics are described by
the stochastic differential equation
\begin{align}
    d x_k
    =
    b(x_k,k)\,dk
    +
    r(k)\,d w_k,
\end{align}
where \(b(\cdot,k)\) is the drift coefficient, \(r(k)\) is the diffusion
coefficient, and \(w_k\) is a standard Brownian motion. As \(k\) approaches
\(K\), the distribution of \(x_k\) approaches a simple prior distribution, typically a standard Gaussian.

Let $P_k(x_k\mid s,a)$ denote the marginal of $x_k$, $P_{k\mid 0}(x_k\mid s',s,a)$ its conditional given $s'$, and $P(x_{0:K}\mid s,a)$ the induced trajectory distribution. Throughout, $\mathsf P$ denotes a transition kernel over the state space and $P$ a distribution induced by a generative model (diffusion or VAE).

\textit{Reverse process.}
By starting from samples of the prior distribution at time \(K\) and reversing the diffusion process, we can obtain samples from the conditional next-state distribution at diffusion time \(0\). A result by Anderson
\citep{anderson1982reverse,song2020score} states that the reverse of a diffusion process is also a diffusion process, running backward in time and
governed by the reverse-time stochastic differential equation
\begin{align}
    d x_k
    &=
    \paren*{
        b(x_k,k)
        -
        r^2(k)\nabla_{x_k}\log P_k(x_k\mid s,a)
    }\,dk +
    r(k)\,d\bar{w}_k,
\end{align}
where \(\bar{w}_k\) is a Brownian motion when time flows backward from \(K\)
to \(0\). If the marginal
score \(\nabla_{x_k}\log P_k(x_k\mid s,a)\) were known for all \(k\), we
could simulate the reverse process to generate samples from the conditional
next-state distribution.
In practice, we approximate the unknown marginal score with a neural score
model \(u_\xi(x_k,k,s,a)\), parameterized by
\(\xi\in\mathbb{R}^d\). We train the score model using the standard denoising
score-matching objective, which replaces the unknown marginal score with the
tractable conditional score of the forward diffusion process:
\begin{align*}
    &J(\xi)
    =
    \frac{1}{2}
    \int_0^K
    \mathbb{E}_{\mathcal D,\mathsf P}
    \Bigg[
    \mathbb{E}_{x_k\sim P_{k\mid 0}(\cdot\mid s',s,a)}
    \Big[  r^2(k)
        \norm*{
            \nabla_{x_k}\log P_{k\mid 0}(x_k\mid s',s,a)
            -
            u_{\xi}(x_k,k,s,a)
        }^2
    \Big]\Bigg]
    dk.
\end{align*}
After training, the learned reverse diffusion process induces a conditional generative transition kernel, denoted by \(\mathsf {P}_{\xi}(\cdot\mid s,a)\), which serves as the learned generative model for the transition kernel.

The denoising score-matching objective provides an empirical measure of how well the diffusion model fits the offline dataset. We then define the diffusion-based uncertainty set as
\begin{align}\label{Def:diffusion_uncertainty_set}
    \Xi
    \coloneqq
    \left\{
        \xi : J(\xi) \le \tau
    \right\},
    \qquad
    \mathcal{P}
    \coloneqq
    \left\{
        \mathsf P_\xi : \xi \in \Xi
    \right\},
\end{align}
where $\tau$ is a prescribed tolerance level and $P_\xi$ denotes the transition kernel induced by the diffusion model with parameters $\xi$.

\noindent\textbf{Conditional VAE.}
We next consider a conditional variational autoencoder (VAE) as the generative model for transition dynamics. A conditional VAE introduces an auxiliary latent variable \(z\) and parameterizes this transition distribution as
\begin{align}
\mathsf P_{\xi}(s'\mid s,a)
=
\int P_{\xi}(s'\mid s,a,z')\,P_{\xi}(z'\mid s,a)\,dz' .
\end{align}
Here, \(P_{\xi}(z'\mid s,a)\) is the conditional prior, or latent transition predictor, and \(P_{\xi}(s'\mid s, a,z)\) is the decoder. For notational simplicity, we use \(\xi\) to denote the parameters of both components.

We introduce an encoder
$q_{\zeta}(z' \mid s,a,s')$
that maps a real next-state sample $s'$ to the latent space.
The model is trained by minimizing the negative conditional ELBO:
\begin{equation}
J_{\mathrm{VAE}}(\xi,\zeta)
=
\mathbb{E}_{\substack{(s,a)\sim\mathcal{D},\; s'\sim \mathsf P(\cdot\mid s,a)\\ z'\sim q_{\zeta}(\cdot\mid s,a,s')}}
\bigg[
-\log p_{\xi}(s'\mid s,a,z')
+ \log \frac{q_{\zeta}(z'\mid s,a,s')}{p_{\xi}(z'\mid s,a)}
\bigg].
\end{equation}
This objective trains the decoder to predict the next state from \((s,a,z')\), while regularizing the encoder toward the conditional prior. To define the uncertainty set for the conditional VAE world model, we first train the model on the offline transition dataset. Let
$
    (\xi_0,\zeta_0)
    \in
    \argmin_{\xi,\zeta}
    J_{\mathrm{VAE}}(\xi,\zeta).$
After this pretraining step, we fix the encoder \(q_{\zeta_0}\) and define an uncertainty set over the generative parameters \(\xi\):
\begin{align}\label{Def:VAE_uncertainty_set}
    \Xi_{\mathrm{VAE}}
    =
    \left\{
    \xi:
    J_{\mathrm{VAE}}(\xi,\zeta_0)
    \leq \tau
    \right\},  \mathcal{P}_{\text{VAE}}=\bracec*{\mathsf P_{\xi}: \xi \in \Xi_{\text{VAE}}}.
\end{align}
We keep the encoder fixed when defining the uncertainty set because it is used
only during pretraining and does not participate in the generative sampling
process used for subsequent policy optimization.

\section{Robust Algorithm and Convergence Results}
In this section, we introduce our design of robust RL with a generative model-induced uncertainty set and its convergence analysis. Specifically, we will solve the robust RL problem in \cref{Eq:DRRL_problem} with diffusion model induced uncertainty set in  \cref{Def:diffusion_uncertainty_set} and VAE induced uncertainty set in \cref{Def:VAE_uncertainty_set}.

\subsection{Algorithm Design}

To solve the problem in \cref{Eq:DRRL_problem}, we take a robust policy gradient approach \citep{wang2023policy,li2022first,wang2023policy,sun2024policy,li2026policy}. Let the policy be parameterized by $\theta$: $\pi_\theta$.
The robust objective in \cref{Eq:DRRL_problem} is generally nondifferentiable. As shown in Lemma~2.2 of \citet{li2022first}, its Fr\'echet supergradient can be obtained by evaluating the policy gradient under its worst-case transition kernel:
\begin{align}\label{Eq:policy_improvement}
h(\theta) =\frac{1}{1-\gamma}
\mathbb{E}_{\substack{
    (s,a)\sim d_{\pi_\theta,\rho}^{\mathsf{P}_{\xi^\star}},\;
    s'\sim\mathsf{P}_{\xi^\star}(\cdot| s,a)
}}
\left[
    \nabla_\theta\log\pi_\theta(a| s)
    \left(
        R(s,a)
        +\gamma V_{\pi_\theta}^{\mathsf{P}_{\xi^\star}}(s')
    \right)
\right].
\end{align}
where
$
    \mathsf P_{\xi^*}
    \in
    \argmin_{\mathsf P_\xi\in\mathcal P}
    V_{\pi_\theta}^{\mathsf P_\xi}(\rho)
$ denotes the worst-case transition kernel in the uncertainty set given policy $\pi_\theta$.
Thus, solving \cref{Eq:DRRL_problem} requires identifying the worst-case transition kernel within the generative-model-induced uncertainty set and evaluating its value function.

We adopt an adversarial training approach that updates the generative model's parameters using gradients of the robust value function w.r.t. the generative model parameter $\xi$. To ensure that the adversarially updated generative model remains within the prescribed uncertainty set, we use a primal-only method~\citep{xu2021crpo,lan2020algorithms}: when the uncertainty constraint is satisfied, the generative model is updated to decrease the policy value; when the constraint is violated, the update is redirected toward reducing the constraint violation. After robust policy evaluation, we perform robust policy optimization using \cref{Eq:policy_improvement}. We then derive the gradient with respect to the transition-kernel parameter $\xi$ in the  following proposition.
\begin{proposition}[Model gradient]\label{Prop: Model Gradient}
The gradient of $V_{\pi}^{P_{\xi}}(\rho)$ with respect to the transition-kernel parameter $\xi$ is given by
\begin{align}
\label{Eq:model_gradient}
\nabla_{\xi}V_{\pi}^{\mathsf P_{\xi}}(\rho)
=
\frac{1}{1-\gamma}
\mathbb{E}_{(s,a)\sim d_{\pi,\rho}^{\mathsf P_{\xi}}}
\left[
\mathbb{E}_{s'\sim \mathsf P_\xi(\cdot\mid s,a)}
\Big[
\nabla_{\xi}\log \mathsf P_{\xi}(s'\mid s,a)
G_{\pi}^{\mathsf P_{\xi}}(s,a,s')
\Big]
\right],
\end{align}
where
$
G_{\pi}^{\mathsf P_{\xi}}(s,a,s')
=
\gamma V_{\pi}^{\mathsf P_{\xi}}(s')
+
R(s,a)
-
V_{\pi}^{\mathsf P_{\xi}}(s).
$
\end{proposition}
The proof of Proposition~\ref{Prop: Model Gradient} is provided in Appendix~\ref{Prof:inner loop}. Since $P_{\xi}(s' \mid s,a)$ is not directly accessible for either diffusion or VAE-based models, we further provide the corresponding model gradients for diffusion models:
\begin{align}
\nabla_{\xi}V_{\pi}^{\mathsf P_{\xi}}(\rho)
=
\frac{1}{1-\gamma}
\mathbb{E}_{(s,a)\sim d_{\pi,\rho}^{\mathsf P_{\xi}}}
\Bigg[
\mathbb{E}_{x_{0:K}\sim P_{\xi}(\cdot \mid s,a)}
\Big[\nabla_{\xi}\log P_{\xi}(x_{0:K}\mid s,a)
\,G_{\pi}^{\mathsf P_{\xi}}(s,a,x_0)
\Big]
\Bigg],
\end{align}
\rev{where $P_{\xi}(x_{0:K}\mid s,a)$ denotes the conditional
trajectory density induced by the diffusion model
parameterized by $\xi$, given the state--action pair $(s,a)$.}
An analogous gradient holds for conditional VAE models, and we defer its derivation to Appendix~\ref{Prof:inner loop}.
We are now ready to present our Algorithm~\ref{Alg:GIRO}. The overall algorithm follows a double loop structure scheme: \textbf{Inner loop}: worst-case transition kernel identification and evaluation of the corresponding value function, which is essentially a robust policy evaluation problem; and \textbf{Outer Loop}: robust policy improvement.

For the inner loop, in order to find the worst-case transition kernel, a naive approach is to run gradient descent using \cref{Eq:model_gradient}. But the key challenge is that we also need to enforce the constraint that the resulting generative model is still in the uncertainty set, which is non-rectangular. Existing methods achieve this through a projection method, e.g., \citep{wang2026non,wang2023policy,li2026policy}, which, however, requires a linear affine structure of the uncertainty set, and therefore cannot be applied to our problem.

In this paper, we develop a primal-only method.
More specifically, given the predefined loss threshold $\tau$ and tolerance $\eta$, if $J(\xi) \geq \tau + \eta$, i.e., the model $\xi$ is outside of the uncertainty set, we update the model in the direction of $\nabla_{\xi} J(\xi)$ to reduce the loss; otherwise, we use the approximate-natural-gradient direction (will be defined later in \Cref{sec:innerconvergence}).
To estimate the model gradient, we use Monte Carlo and sample from the current policy and generative model and use the learned value function to estimate the gradient.%

For the outer loop, we perform a robust policy gradient $\theta \leftarrow \theta + \beta h(\theta)$ with respect to the value function induced by the worst-case transition kernel in the inner loop, where $h(\theta)$ is defined in \cref{Eq:policy_improvement} and $\beta$ is the outer loop learning rate.

\begin{algorithm}[h!]
\caption{Robust RL with Generative Model Induced Uncertainty Set}
\label{Alg:GIRO}
\begin{algorithmic}[1]
\State \textbf{Input:} Offline dataset $\mathcal{D}$, generative model parameter $\xi_0$, initial policy parameter $\theta_0$.
\For{$t = 0, 1, \dots, T-1$}
    \State Find the worst-case model $\xi_t$ using Algorithm~\ref{Alg:Find_worst_P}.
    \State Update $\theta_{t+1}$ using the robust policy gradient in
    \cref{Eq:policy_improvement}.
\EndFor
\end{algorithmic}
\end{algorithm}
\begin{algorithm}[h!]
\caption{Robust Policy Evaluation}\label{Alg:Find_worst_P}
\begin{algorithmic}[1]
    \State \textbf{Initialize:} diffusion model parameters $\xi_t$; policy $\pi_{\theta_t}$.
    \State Set $\xi_t^0 \gets \xi_t$
    \For{$i = 0, 1, \dots, N-1$}
        \State Compute the uncertainty loss $J(\xi_t^i)$.
        \If{$J(\xi_t^i) \leq \tau + \eta$}
            \State Sample trajectories $\mathcal{D}_i = \{(s_0, a_0, s_1, \dots)\}$ from $\mathsf P_{\xi_t^i}$ under policy $\pi_{\theta_t}$.
            \State Train the critic $V_{\pi_{\theta_t}}^{\mathsf P_{\xi_t^i}}$  with $\mathcal{D}_i$.
            \State Update the model by a natural-gradient step as in \cref{eq:naturalgradientxi}
        \Else
            \State Update the model parameters to reduce the constraint violation:
            $
                \xi_t^{i+1} \gets \xi_t^i - \alpha\, \nabla_{\xi} J(\xi_t^i).
            $
        \EndIf
    \EndFor
\end{algorithmic}
\end{algorithm}

\subsection{Convergence Results}
In this section, we present convergence results. We show that the inner robust policy evaluation is guaranteed to find the worst-case parameter in $\Xi$ under mild conditions, and that the outer policy optimization loop converges to a stationary point. The lack of global optimality in the outer loop primarily stems from the non-convexity of the policy network; global convergence might be possible if stricter assumptions are enforced. Detailed proofs are provided in Appendices~\ref{Prof:inner loop} and~\ref{Prof: outer loop}. We first establish several useful auxiliary lemmas.

\subsubsection{Translation of the Generative Model Induced Uncertainty Set}\label{Sec2}
In this section, we show that the uncertainty sets induced by diffusion
models and conditional VAEs admit equivalent KL-based characterizations.
Specifically, the diffusion-based uncertainty set can be expressed as a KL
constraint over the induced diffusion-trajectory distributions, whereas the conditional VAE-based uncertainty set can be expressed as a KL constraint over
the joint distribution of the latent variable and the generated sample.
\begin{lemma}\label{Lemma: Equivalence of uncertainty sets}
    The uncertainty set induced from the diffusion model can be equivalently written as
    \begin{align}
    \Xi
    =
    \Bigg\{
    \xi :
    &\;
    \mathbb{E}_{(s,a)\sim \mathcal{D}}
    \Big[
    \KL\!\left(
    P(x_{0:K}\mid s,a)
    \,\middle\|\,
    P_{\xi}(x_{0:K}\mid s,a)
    \right)
    \Big]\leq
    \tau - C_1 + C_2
    \Bigg\}.
    \end{align}
    where $C_1$ and $C_2$ are $\xi$-independent constants. Similarly, the uncertainty set induced by the conditional VAE can be equivalently written as
    \begin{align}
    \Xi_{\mathrm{VAE}}
    =
    \left\{
    \xi :
    \mathbb{E}_{(s,a)\sim\mathcal D}
    \left[
    \mathrm{KL}
    \Big(
    q_{\zeta_0,P}(s',z\mid s,a)
    \,\big\|\,
    P_{\xi}(s',z\mid s,a)
    \Big)
    \right]
    \leq
    \tau'
    \right\},
    \end{align}
    where
     $\tau' = 
        \tau
        -
        \mathbb{E}_{(s,a)\sim\mathcal D}
        \Big[
        \mathcal H(\mathsf P(\cdot\mid s,a))
        \Big].$
\end{lemma}
The main difference between the generative uncertainty set and KL-based constraints is that the true model distribution appears on the left-hand side, yielding a reverse KL constraint. This makes our setting fundamentally different from both KL-regularized RL and KL-constrained RL.

\begin{remark}
  Lemma~\ref{Lemma: Equivalence of uncertainty sets} is central to the inner-loop convergence analysis. It converts the generative model training loss, up to a constant independent of $\xi$, into a reverse-KL constraint. This allows us to analyze the two update rules using the same KL-based measure and combine their progress bounds.
\end{remark}

\subsubsection{Inner Loop Convergence Results}\label{sec:innerconvergence}
To establish convergence of the inner loop, we make assumptions on the generative world model as in \citep{agarwal2021theory}. We next state the key assumptions and define the constants appearing in the theorem below. The complete list of assumptions is deferred to the Appendix. Throughout this section, we suppress the time index $t$ and treat $\pi$ as fixed. Let $\xi^*$ denote the worst-case transition-kernel parameter solving $\min_{\xi \in \Xi} V_{\pi}^{\mathsf P_{\xi}}(\rho)$, and let $\mathsf P^* = \mathsf P_{\xi^*}$.
\begin{assumption}
    \begin{enumerate}[leftmargin=*, nosep]
    \item The log-likelihood $\log P_{\xi}(x_{0:K}|s,a)$ is $l$-smooth.
    \item The KL divergence between the worst-case transition kernel and the initial model is bounded as
    \begin{align}
    \mathbb{E}_{(s,a)\sim d_{\pi,\rho}^{P^*}}
    \left[
        \KL\!\left(
            P^*(x_{0:K}\mid s,a)
            \,\middle\|\,
            P_{\xi_0}(x_{0:K}\mid s,a)
        \right)
    \right]
    \leq B_{\KL}.
    \end{align}
    \item There exists a constant \(\lambda>0\) such that
        $
        \inf_{\substack{\xi: J(\xi)\geq\tau+\eta}}
        \norm*{\nabla_\xi J(\xi)}^2
        \geq \lambda \eta.
        $
\end{enumerate}
\end{assumption}
Consider the diffusion model first. To analyze the inner-loop update, we define
\begin{align*}
w_i^*
&=
\operatorname*{arg\,min}_{\|w\|_2 \leq W}
\mathbb{E}_{(s,a)\sim d_{\pi,\rho}^{P_{\xi_i}}}
\Bigg[
\mathbb{E}_{x_{0:K}\sim P_{\xi_i}(\cdot\mid s,a)}
\Big[\left(
w^\top \nabla_{\xi}\log P_{\xi_i}(x_{0:K}\mid s,a)
-
G(s,a,x_0)
\right)^2
\Big]
\Bigg],
\end{align*}
and when $J(\xi_i)\leq \tau +\eta$, we update the generative model parameter as follows:
\begin{align}\label{eq:naturalgradientxi}
\xi_{i+1}
=
\xi_i - \alpha w_i^*,
\end{align}
where $W$ is the boundedness constant used in the approximate-natural gradient analysis and appears in the final convergence bound. The update for the conditional VAE world model is analogous and is omitted for brevity.

We are now ready to state the convergence result for the inner loop. We note that the convergence results apply to both diffusion and VAE. Let $\xi_{\text{out}}$ be selected uniformly at random from
$
\left\{\xi_i : J(\xi_i) \leq \tau + \eta,\ i \in [0,N-1]\right\}.
$

\begin{theorem}[Convergence of robust policy evaluation]\label{thm:inner}
In Algorithm~\ref{Alg:Find_worst_P}, let $N \geq \frac{2B_{\KL} l}{W^2}$ and choose
\begin{equation*}
\alpha = \sqrt{\frac{2B_{\KL}}{lW^2N}}
\quad \text{and} \quad
\eta = 4\sqrt{\frac{2B_{\KL}lW^2}{\lambda^2N}} + \frac{4\max\bracec*{\epsilon_1,\epsilon_2}}{\lambda }.
\end{equation*}
Then
\begin{align}\label{Eq:inner_V_diff}
\mathbb{E}\bracket*{V_{\pi}^{P_{\xi_{\text{out}}}}(\rho) - V_{\pi}^{P^*}(\rho)}
\leq
\sqrt{\frac{8B_{\KL}lW^2}{(1-\gamma)^2N}}
+
\frac{2\max\bracec*{\epsilon_{1}, \epsilon_2}}{1-\gamma},
\end{align}
and
\begin{align}\label{Eq:inner_j_diff}
\mathbb{E}\!\left[J(\xi_{\text{out}})\right] - \tau \leq \eta.
\end{align}
Here, $\epsilon_1$ captures world-model approximation and statistical errors, while $\epsilon_2$ measures the distribution mismatch between the offline data and policy execution under the worst-case transition kernel; see Appendix~\ref{Prof:inner loop} for its definition.
\end{theorem}
As shown in Theorem~\ref{thm:inner}, starting from the initial generative model parameter $\xi_0$, the inner robust policy evaluation procedure is guaranteed to identify the worst-case transition-kernel parameter up to small errors determined by the representational capacity of the generative model. The non-vanishing terms in \cref{Eq:inner_V_diff} and \cref{Eq:inner_j_diff} as $N\to\infty$ mainly arise from function approximation error and the distribution mismatch between the offline dataset and the occupancy measure induced by the worst-case transition kernel. Moreover, \cref{Eq:inner_j_diff} guarantees that the output world-model parameter $\xi_{\mathrm{out}}$ remains within the uncertainty set up to the same type of approximation and distribution-shift errors.

\subsubsection{Outer Loop Convergence}
In this section, we present the outer loop convergence results. 
Let $\Phi(\theta,\xi) = V_{\pi_{\theta}}^{P_{\xi}}(\rho)$ and $\Psi(\theta) = \min_{\xi\in \Xi} V_{\pi_{\theta}}^{P_{\xi}}(\rho)$. We assume that $\log\pi_\theta(a\mid s)$ is $l_\theta$-smooth and that
$\norm*{\nabla_\theta\log\pi_\theta(a\mid s)}\leq B_\Theta$ for all $(s,a)$.
Then, by Lemma~3.4 of \citep{zhang2020global}, $\Phi(\theta,\xi)$ is smooth with respect to $\theta$, i.e.,
$
\|\nabla_{\theta}\Phi(\theta_1,\xi) - \nabla_{\theta}\Phi(\theta_2,\xi)\|
\leq L_{\Theta}\|\theta_1 - \theta_2\|,
$
where
$
L_{\Theta}
=
\frac{l_{\theta}}{(1-\gamma)^2}
+
\frac{(1+\gamma)B_{\Theta}^2}{(1-\gamma)^3}.
$
$\Psi$ is $L_\pi$-Lipschitz continuous, where $L_\pi = \frac{B_\Theta}{(1-\gamma)^2}$. Then we define the Moreau envelope of $\Psi$ as
$
    \Psi_{\frac{1}{2L_{\Theta}}}(\theta) = \max_{\theta'} \bracec*{\Psi(\theta') - L_{\Theta} \norm*{\theta' - \theta}^2}.
$
\begin{theorem}[Convergence of robust policy improvement]\label{thm:outer} In algorithm \ref{Alg:GIRO}, the average squared norm of the gradient of the
Moreau envelope satisfies
    \begin{align}
        \frac{1}{T}
        \sum_{t=0}^{T-1}
        \left\|
            \nabla_\theta
            \Psi_{\frac{1}{2L_{\Theta}}}(\theta_t)
        \right\|^2
        \leq
        4\sqrt{\frac{L_{\pi}^3L_{\Theta}\|\theta_T-\theta_0\|}{{T}}}
    +
    \frac{4L_{\Theta}}{T}
    \sum_{t=0}^{T-1}
    \epsilon_t  .
    \end{align}
    Here, $\epsilon_t$ denotes the suboptimality gap between the value under the model parameter $\xi_t$ and the worst-case model $P_t^*$:
    \begin{align}
    \epsilon_t
    =
    V_{\pi_t}^{P_{\xi_t}}(\rho)
    -
    V_{\pi_t}^{P_t^*}(\rho).
    \end{align}
    The parameter $\xi_t$ is obtained by Algorithm~\ref{Alg:Find_worst_P}, whose convergence guarantee is given in \cref{Eq:inner_V_diff}.
\end{theorem}
Theorem~\ref{thm:outer} provides a stationarity guarantee through the Moreau envelope of $\Psi$. This formulation is necessary because $\Psi(\theta)$ is generally nondifferentiable~\citep{wang2023policy}. Moreover, since the inner-loop error $\epsilon_t$ contains terms that do not vanish as $N\to\infty$, the final convergence bound includes a non-vanishing residual term.

\section{Experiments}

We evaluate the robustness of our proposed algorithm on standard offline RL benchmarks under controlled perturbations. \rev{The GIRO results reported in the main text use a conditional
variational autoencoder (CVAE) world model, denoted GIRO (VAE).} We consider eight perturbation settings that introduce noise into the state or action space or modify the agent's body mass or environmental friction.

For the MuJoCo experiments, we use the D4RL \citep{fu2020d4rl} offline datasets for three tasks---HalfCheetah, Hopper, and Walker2d---under three dataset regimes: medium, medium-replay, and medium-expert. All results are reported over three random seeds. We compare our algorithm with the model-free methods CQL \citep{kumar2020conservative} and IQL \citep{kostrikov2021offline}, as well as the model-based methods RAMBO \citep{rigter2022rambo}, MOPO \citep{yu2020mopo}, and MOBILE \citep{sun2023model}. Model-Based SAC denotes a standard SAC agent trained on synthetic transitions generated by the CVAE world model, whereas our algorithm uses the same SAC backbone with robust policy evaluation. For all other methods, we evaluate the released checkpoints from OfflineRLKit \citep{offinerlkit}.

We use two complementary robustness metrics. Table \ref{tab:d4rl_robustness_compact} reports the worst-case return for each method and task, defined as the lowest mean return across the eight perturbation settings. Table \ref{tab:d4rl_disturbance_variance} reports the variance of the mean returns across these settings, where a lower value indicates more consistent performance under perturbations. Further details on the experimental protocol and perturbation configurations are provided in \Cref{Sec:experiment_details} in the appendix.

\begin{table*}[h]
\centering
\caption{Worst-case normalized D4RL scores across eight disturbances
(mean $\pm$ population SD over three seeds; last row: sum over nine tasks).
\rev{Model-based SAC and GIRO (VAE) use CVAE world models.}}
\label{tab:d4rl_robustness_compact}
\resizebox{\textwidth}{!}{%
\begin{tabular}{lccccccc}
\toprule
Dataset & Model-based SAC & CQL & MOPO & IQL & RAMBO & Mobile & \rev{\textbf{GIRO(VAE)}}\\
\midrule
HC-M        & $66.2 \pm 1.8$  & $47.7 \pm 0.2$  & $69.9 \pm 5.6$  & $46.3 \pm 0.4$  & $76.2 \pm 0.8$  & $70.7 \pm 5.3$  & $64.6 \pm 1.3$ \\
HC-MR       & $32.8 \pm 12.1$ & $42.0 \pm 0.4$  & $55.5 \pm 1.2$  & $39.5 \pm 2.1$  & $60.0 \pm 0.4$  & $56.3 \pm 1.4$  & $47.1 \pm 1.1$ \\
HC-ME       & $62.9 \pm 7.0$  & $68.0 \pm 4.4$  & $45.8 \pm 5.1$  & $65.9 \pm 1.4$  & $68.8 \pm 6.9$  & $62.8 \pm 6.1$  & $68.8 \pm 4.4$ \\
\addlinespace
Hopper-M    & $40.4 \pm 29.5$ & $48.3 \pm 0.9$  & $30.9 \pm 11.7$ & $57.1 \pm 3.8$  & $53.2 \pm 17.7$ & $82.4 \pm 29.0$ & $97.9 \pm 1.4$ \\
Hopper-MR   & $35.9 \pm 2.5$  & $70.0 \pm 28.1$ & $83.5 \pm 19.2$ & $65.9 \pm 9.7$  & $73.4 \pm 20.8$ & $80.1 \pm 13.5$ & $95.9 \pm 0.8$ \\
Hopper-ME   & $63.4 \pm 14.4$ & $75.8 \pm 2.0$  & $63.9 \pm 42.1$ & $56.8 \pm 10.9$ & $96.2 \pm 4.9$  & $78.7 \pm 4.4$  & $78.3 \pm 4.6$ \\
\addlinespace
Walker2d-M  & $68.8 \pm 9.8$  & $82.0 \pm 1.1$  & $82.5 \pm 2.3$  & $74.5 \pm 8.5$  & $86.3 \pm 1.2$  & $75.5 \pm 8.0$  & $83.9 \pm 0.6$ \\
Walker2d-MR & $79.2 \pm 5.6$  & $63.4 \pm 18.7$ & $73.5 \pm 16.0$ & $65.7 \pm 6.9$  & $72.3 \pm 8.4$  & $87.8 \pm 0.7$  & $79.1 \pm 8.6$ \\
Walker2d-ME & $97.4 \pm 13.9$ & $108.1 \pm 1.4$ & $106.1 \pm 5.5$ & $102.9 \pm 2.1$ & $62.5 \pm 37.0$ & $112.8 \pm 2.5$ & $98.7 \pm 16.1$ \\
\midrule
Worst-Case Sum $\uparrow$ & $547.0$ & $605.4$ & $611.6$ & $574.6$ & $648.9$ & $707.1$ & $\mathbf{714.2}$ \\
\bottomrule
\end{tabular}%
}
\end{table*}
\begin{table*}[h]
\centering
\caption{Return variance across eight disturbances
(lower is better; last row: sum over nine tasks).
\rev{Model-based SAC and GIRO (VAE) use CVAE world models.}}
\label{tab:d4rl_disturbance_variance}
\resizebox{\textwidth}{!}{%
\begin{tabular}{lccccccc}
\toprule
Dataset & Model-based SAC & CQL & MOPO & IQL & RAMBO & Mobile & \rev{\textbf{GIRO(VAE)}} \\   
\midrule
HC-M        & $1.46$  & $0.91$   & $3.47$   & $0.37$   & $0.73$  & $2.69$   & $0.51$ \\
HC-MR       & $67.95$ & $4.42$   & $45.01$  & $3.02$   & $13.57$ & $38.99$  & $14.94$ \\
HC-ME       & $94.10$ & $56.43$  & $83.69$  & $77.64$  & $85.40$ & $158.32$ & $60.34$ \\
\addlinespace
Hopper-M    & $72.51$ & $39.44$  & $156.55$ & $78.60$  & $36.56$ & $64.08$  & $0.59$ \\
Hopper-MR   & $51.85$ & $74.52$  & $54.28$  & $88.00$  & $33.06$ & $88.87$  & $1.38$ \\
Hopper-ME   & $52.85$ & $101.12$ & $42.13$  & $205.16$ & $7.90$  & $120.68$ & $28.64$ \\
\addlinespace
Walker2d-M  & $23.20$ & $0.56$   & $3.17$   & $5.84$   & $0.08$  & $21.67$  & $0.15$ \\
Walker2d-MR & $4.84$  & $43.16$  & $12.76$  & $11.97$  & $3.21$  & $0.46$   & $9.88$ \\
Walker2d-ME & $24.35$ & $0.19$   & $5.94$   & $3.46$   & $18.54$ & $0.33$   & $21.34$ \\
\midrule
Variance Sum $\downarrow$ & $393.12$ & $320.76$ & $407.00$ & $474.06$ & $199.06$ & $496.09$ & $\mathbf{137.78}$ \\
\bottomrule
\end{tabular}%
}
\end{table*}
\section{Conclusion}
In this work, we study the problem of distributionally robust RL with a generative-model-induced uncertainty set. To solve this problem, we introduce a novel algorithm of GIRO, which adversarially updates the generative model to find the worst-case value function for robust policy evaluation, and performs robust policy improvement. We analyze the theoretical convergence of GIRO and establish guarantees for both its inner and outer optimization loops. Compared with well-established baselines, our algorithm achieves superior worst-case performance and exhibits greater consistency under environmental perturbations.

\newpage
\section{Use of Large Language Models (LLMs)}

We disclose the use of large language models (LLMs) in the preparation of this paper. LLMs were used solely as writing assistance tools for language polishing, grammar correction, and improving readability. They were not used for research ideation, experimental design, data analysis, or the generation of scientific content. All technical ideas, theoretical developments, proofs, and experimental results presented in this paper are the authors' own work. The authors take full responsibility for the final content of this paper.

\section{Reproducibility Statement}

We have made several efforts to ensure reproducibility. For the theoretical results, all assumptions are stated in Section~5.2 and in full in Appendices~A.2 and~A.3, and complete proofs of Lemma~1, Proposition~1, and Theorems~1 and~2 are provided in Appendix~A. For the experiments, we use the publicly available D4RL datasets, and our implementation builds on the open-source OfflineRL-Kit codebase (Appendix~B.1). Appendix~B describes the world-model training, the robust policy training, and the differences between the implementation and the analyzed algorithm. The hyperparameters are listed in Tables~3--5, and the evaluation perturbations are defined in Appendix~C.1.
\bibliography{iclr2027_conference}
\bibliographystyle{iclr2027_conference}
\appendix

\section{Theoretical Proofs}
\subsection{KL Reformulation of Generative Model Induced Uncertainty Sets} \label{Appendix:equavalence of uncertainty sets}
Starting with the diffusion world model, we first show that $J(\xi)$ is equivalent to the score-matching loss up to an additive constant that is independent of \(\xi\):
\begin{align}\label{Eq:dif_trans_1}
    J(\xi) = J_{\mathrm{SM}}(\xi) + C_1 ,
\end{align}
where
\begin{align}
    C_1
    &=
    \frac{1}{2}\int_0^K
    \mathbb{E}_{\mathcal{D},\mathsf P}
    \Biggl[
    \mathbb{E}_{x_k\sim P_{k\mid 0}(\cdot\mid s',s,a)}
    \Biggl[ r^2(k)
        \Biggl(
            \left\|
                \nabla_{x_k}\log P_{k\mid 0}(x_k\mid s',s,a)
            \right\|^2
            \nn \\
            &\qquad -\left\|
                \nabla_{x_k}\log P_k(x_k\mid s,a)
            \right\|^2
        \Biggl)
    \Biggl]
    \Biggl] dk.
\end{align}
For each $(s,a)$, define the conditional score-matching objective as
\begin{align}
J_{\mathrm{SM}}(\xi;s,a)
\coloneqq
\frac{1}{2}\int_0^K
\mathbb{E}_{x_k\sim P_k(\cdot\mid s,a)}
\left[
r^2(k)
\norm*{
\nabla_{x_k}\log P_k(x_k\mid s,a)
-
u_\xi(x_k,k,s,a)
}^2
\right]dk .
\end{align}
By Girsanov's theorem,
\begin{align}
J_{\mathrm{SM}}(\xi;s,a)
&=
\KL\paren*{
P(x_{0:K}\mid s,a)
\middle\|
P_\xi(x_{0:K}\mid s,a)
}
-
\KL\paren*{
P_K(\cdot\mid s,a)
\middle\|
\nu
},
\end{align}
where $\nu=\mathcal N(0,I)$ and
$P_\xi(x_{0:K}\mid s,a)$ denotes the conditional trajectory distribution
induced by the diffusion world model. The terminal-distribution term is
independent of $\xi$, and
\[
C_2
\coloneqq
\mathbb{E}_{(s,a)\sim\mathcal D}
\left[
\KL\paren*{P_K(\cdot\mid s,a)\middle\|\nu}
\right]
\geq 0.
\]Since $\KL\paren*{P_K(\cdot|s,a)\|\nu}$ is $\xi$ independent, we have that
\begin{align}\label{Eq:dif_trans_2}
    J_{SM}(\xi) &= \mathbb{E}_{(s,a)\sim \mathcal{D}}\bracket*{\KL\paren*{P(x_{0:K}|s,a)\|P_{\xi}(x_{0:K}|s,a)}} - \mathbb{E}_{(s,a)\sim \mathcal{D}}\bracket*{\KL\paren*{P_K(\cdot|s,a)\|\nu}} \nn \\
    & = \mathbb{E}_{(s,a)\sim \mathcal{D}}\bracket*{\KL\paren*{P(x_{0:K}|s,a)\|P_{\xi}(x_{0:K}|s,a)}} - C_2,
\end{align}
where
\begin{align}
    C_2 = \mathbb{E}_{(s,a)\sim \mathcal{D}}\bracket*{\KL\paren*{P_K(\cdot|s,a)\|\nu}},
\end{align}
and $C_2$ is also $\xi$ independent. With \cref{Eq:dif_trans_1} and \cref{Eq:dif_trans_2}, the uncertainty set in \cref{Def:diffusion_uncertainty_set} can be written as:
\begin{align}
    \Xi
    &=
    \big\{
        \xi :
        \mathbb{E}_{(s,a)\sim \mathcal{D}}
        \left[
            \KL\!\left(
                P(x_{0:K}\mid s,a)
                \,\middle\|\,
                P_{\xi}(x_{0:K}\mid s,a)
            \right)
        \right]  \leq
        \tau - C_1 + C_2
    \big\}.
\end{align}
For notational simplicity, define
\begin{align}
    \tau' := \tau - C_1 + C_2 .
\end{align}
Then
\begin{align}
    \Xi
    =
    \left\{
        \xi :
        \mathbb{E}_{(s,a)\sim \mathcal{D}}
        \left[
            \KL\!\left(
                P(x_{0:K}\mid s,a)
                \,\middle\|\,
                P_{\xi}(x_{0:K}\mid s,a)
            \right)
        \right]
        \leq
        \tau'
    \right\}.
\end{align}
For the Conditional VAE world model, when we fix the encoder parameter \(\zeta_0\), we have that
\begin{align}
    &J_{\mathrm{VAE}}(\xi,\zeta_0) \nn \\
    &=
    \mathbb{E}_{(s,a)\sim\mathcal D,\;s'\sim P(\cdot\mid s,a)}
    \Bigg[
    \mathbb{E}_{z\sim q_{\zeta_0}(\cdot\mid s,a,s')}
    \Big[
    -\log p_{\xi}(s'\mid s,a,z)
    \Big]
    +
    \mathrm{KL}
    \Big(
    q_{\zeta_0}(z\mid s,a,s')
    \|
    p_{\xi}(z\mid s,a)
    \Big)
    \Bigg] \nn \\
    &=
    \mathbb{E}_{(s,a)\sim\mathcal D}
    \Bigg[
    \mathbb{E}_{s'\sim P(\cdot\mid s,a),\;z\sim q_{\zeta_0}(\cdot\mid s,a,s')}
    \Bigg[
    \log
    \frac{
    P(s'\mid s,a)q_{\zeta_0}(z\mid s,a,s')
    }{
    p_{\xi}(s'\mid s,a,z)p_{\xi}(z\mid s,a)
    }
    \Bigg]
    +
    \mathcal H(P(\cdot\mid s,a))
    \Bigg] \nn \\
    &=
    \mathbb{E}_{(s,a)\sim\mathcal D}
    \Big[
    \mathrm{KL}_{(s',z)}
    \Big(
    q_{\zeta_0,P}(s',z\mid s,a)
    \|
    P_{\xi}(s',z\mid s,a)
    \Big)
    +
    \mathcal H(P(\cdot\mid s,a))
    \Big],
\end{align}
where
\begin{align}
    q_{\zeta_0,P}(s',z\mid s,a)
    &\coloneqq
    P(s'\mid s,a)q_{\zeta_0}(z\mid s,a,s'), \\
    P_\xi(s',z\mid s,a)
    &\coloneqq
    P_{\xi}(s'\mid s,a,z)P_{\xi}(z\mid s,a).
\end{align}
The entropy term is independent of \(\xi\). Therefore, the uncertainty set can be equivalently written as
\begin{align}
    \Xi_{\mathrm{VAE}}
    &=
    \left\{
    \xi:
    \mathbb{E}_{(s,a)\sim\mathcal D}
    \Big[
    \mathrm{KL}_{(s',z)}
    \Big(
    q_{\zeta_0,P}(s',z\mid s,a)
    \|
    P_{\xi}(s',z\mid s,a)
    \Big)
    \Big]
    \leq \tau'
    \right\}, \nn \\
    \tau'
    &\coloneqq
    \tau
    -
    \mathbb{E}_{(s,a)\sim\mathcal D}
    \Big[
    \mathcal H(P(\cdot\mid s,a))
    \Big].
\end{align}
\subsection{Convergence of the Inner Loop}\label{Prof:inner loop}

In this section, we prove the convergence of Algorithm~\ref{Alg:Find_worst_P} for finding an \(\epsilon\)-optimal worst-case transition kernel, parameterized by \(\xi\), for a given policy \(\pi\). In this section, we omit the index \(t\) for notational simplicity.
The key problem is to solve
\begin{align}\label{Eq:Robust_PE_problem}
    \min_{\xi \in \Xi} V_{\pi}^{P_{\xi}}(\rho).
\end{align}

We first introduce several useful lemmas.

\begin{lemma}[Performance Difference Lemma for Transition Kernels]
For any two transition kernels \(P_1\) and \(P_2\), we have
\begin{align}\label{Eq:performance_difference}
     &V_{\pi}^{\mathsf P_1}(\rho) - V_{\pi}^{\mathsf P_2}(\rho) \nn \\
     &=
     \frac{1}{1-\gamma}
     \mathbb{E}_{(s,a)\sim d_{\pi,\rho}^{\mathsf P_1}}
     \left[
        \mathbb{E}_{s'\sim \mathsf P_1(\cdot\mid s,a)}
        \left[
            G_{\pi}^{\mathsf P_2}(s,a,s')
        \right]
     \right],
\end{align}
where
\begin{align}
    G_{\pi}^{\mathsf P}(s,a,s')
    =
    \gamma V_{\pi}^{\mathsf P}(s') + R(s,a) - V_{\pi}^{\mathsf P}(s).
\end{align}
The discounted state--action occupancy density is defined as
\begin{align}\label{eq:def_occupancy_measure}
    d_{\pi,\rho}^{\mathsf P}(s,a)
    =
    (1-\gamma)
    \sum_{h=0}^{\infty}
    \gamma^h
    p_h^{\pi,\rho,\mathsf P}(s,a),
\end{align}
where \(p_h^{\pi,\rho,\mathsf P}\) denotes the joint density of
\((s_h,a_h)\) with respect to a fixed reference measure, assuming
these densities exist. The trajectory follows
\(s_0\sim\rho\), \(a_h\sim\pi(\cdot\mid s_h)\), and
\(s_{h+1}\sim\mathsf P(\cdot\mid s_h,a_h)\).
We use \(d_{\pi,s}^{\mathsf P}\) to denote the corresponding
discounted occupancy measure when \(s_0=s\).
\end{lemma}
\begin{proof}
Expanding \(V_{\pi}^{\mathsf P_1}\) using the Bellman equation, we have that
    \begin{align}
        &V_{\pi}^{\mathsf P_1}(\rho) - V_{\pi}^{\mathsf P_2}(\rho) \nn \\
        &= \mathbb{E}_{s_0\sim\rho,a_0\sim\pi(\cdot|s_0)}\bracket*{R(s_0,a_0) + \gamma \mathbb{E}_{s_1\sim \mathsf P_1(\cdot|s_0,a_0)}\bracket*{V_{\pi}^{\mathsf P_1}(s_1)} - V_{\pi}^{\mathsf P_2}(s_0)} \nn \\
        &=\mathbb{E}_{s_0\sim\rho,a_0\sim\pi(\cdot|s_0),s_1\sim \mathsf P_1(\cdot|s_0,a_0)}\bracket*{\gamma \paren*{{V_{\pi}^{\mathsf P_1}(s_1)} -  V_{\pi}^{\mathsf P_2}(s_1)}+ R(s_0,a_0) + \gamma V_{\pi}^{\mathsf P_2}(s_1)- V_{\pi}^{\mathsf P_2}(s_0)}  \nn \\
        &= \frac{1}{1-\gamma}\mathbb{E}_{(s,a)\sim d_{\pi,\rho}^{\mathsf P_1}, s'\sim \mathsf P_1(\cdot|s,a)}\bracket*{\gamma V_{\pi}^{\mathsf P_2}(s') + R(s,a) - V_{\pi}^{\mathsf P_2}(s)} \nn \\
        &=\frac{1}{1-\gamma}\mathbb{E}_{(s,a)\sim d_{\pi,\rho}^{\mathsf P_1}, s'\sim \mathsf P_1(s'|s,a)}\bracket*{G_{\pi}^{\mathsf P_2}(s,a,s')}.
    \end{align}
This completes the proof.
\end{proof}
\begin{lemma}[Gradient with Respect to the Transition Kernel]
The gradient of \(V_{\pi}^{P_{\xi}}(\rho)\) with respect to the transition-kernel parameter \(\xi\) is given by
\begin{align}
    \nabla_{\xi}V_{\pi}^{\mathsf P_{\xi}}(\rho) = \frac{1}{1-\gamma}\mathbb{E}_{(s,a)\sim d_{\pi,\rho}^{\mathsf P_{\xi}}} \bracket*{
        \mathbb{E}_{x_{0:K}\sim \mathsf P_\xi(\cdot|s,a)}\bracket*{\nabla_{\xi}\log P_{\xi}(x_{0:K}|s,a)G_{\pi}^{\mathsf P_{\xi}}(s,a,x_0)}
    }.
\end{align}
\end{lemma}
\begin{proof}
First, since the initial distribution \(\rho\) does not depend on \(\xi\), we can interchange the gradient
    \begin{align}
        \nabla_{\xi}V_{\pi}^{\mathsf P_\xi}(\rho) &= \nabla_{\xi}\mathbb{E}_{\bar{s}\sim \rho} \bracket*{V_\pi^{\mathsf P_{\xi}}(\bar{s})} = \mathbb{E}_{\bar{s}\sim \rho} \bracket*{\nabla_{\xi}V_\pi^{\mathsf P_{\xi}}(\bar{s})}.
    \end{align}
Next, expand $V_\pi^{P_{\xi}}$ with Bellman equation, we have that
    \begin{align}
        &\nabla_{\xi}V_\pi^{\mathsf P_{\xi}}(\bar{s}) \nn \\
        &= \nabla_{\xi}\paren*{\mathbb{E}_{\bar{a}\sim \pi(\cdot|\bar{s})} \bracket*{R(\bar{s},\bar{a}) + \gamma \mathbb{E}_{\bar{s}'\sim \mathsf P_{\xi}(\cdot|\bar{s},\bar{a})}\bracket*{V_{\pi}^{\mathsf P_{\xi}}(\bar{s}')}}} \nn \\
        &\overset{(i)}{=}\gamma \mathbb{E}_{\bar{a}\sim \pi(\cdot|\bar{s})}\bracket*{\nabla_{\xi} \mathbb{E}_{\bar{x}_{0:K}\sim P_{\xi}(\cdot|\bar{s},\bar{a})} \bracket*{V_{\pi}^{\mathsf P_{\xi}}(\bar{x}_0)}}
        \nn \\
        &=\gamma \mathbb{E}_{\bar{a}\sim \pi(\cdot|\bar{s}),\bar{x}_{0:K}\sim P_{\xi}(\cdot|\bar{s},\bar{a})} \Big[\nabla_\xi \log P_{\xi}(\bar{x}_{0:K}|\bar{s},\bar{a})V_{\pi}^{\mathsf P_{\xi}}(\bar{x}_0) + \nabla_{\xi} V_{\pi}^{\mathsf P_{\xi}}(\bar{x}_0)\Big] \nn \\
        &=\frac{\gamma}{1-\gamma} \mathbb{E}_{({s},{a})\sim d_{\pi,\bar{s}}^{\mathsf P_{\xi}}}
            \Big[\mathbb{E}_{x_{0:K}\sim P_{\xi}(\cdot|s,a)}\Big[\nabla_\xi \log P_{\xi}(x_{0:K}|s,a)  V_{\pi}^{\mathsf P_{\xi}}(x_0)\Big]\Big] \nn \\
        &=\frac{1}{1-\gamma} \mathbb{E}_{(s,a)\sim d_{\pi,\bar{s}}^{\mathsf P_{\xi}}}
            \Big[\mathbb{E}_{x_{0:K}\sim P_{\xi}(\cdot|s,a)}\Big[\nabla_\xi \log P_{\xi}(x_{0:K}|s,a)  G_{\pi}^{\mathsf P_{\xi}}(s,a,x_0)\Big]\Big],
    \end{align}
where (i) follows since \(\bar{s}'_0\) is the generated next state associated with the diffusion trajectory \(\bar{s}'_{0:K}\). Moreover, since
\begin{align}
    \mathbb{E}_{\bar{s}\sim \rho}
    \left[
        d_{\pi,\bar{s}}^{\mathsf P_{\xi}}(s,a)
    \right]
    =
    d_{\pi,\rho}^{\mathsf P_{\xi}}(s,a),
\end{align}
the desired result follows. This completes the proof.
Similarly, the gradient with respect to the transition kernel for the VAE world model can be written as:
\begin{align}
    \nabla_{\xi}V_{\pi}^{\mathsf P_{\xi}}(\rho) = \frac{1}{1-\gamma}\mathbb{E}_{(s,a)\sim d_{\pi,\rho}^{\mathsf P_{\xi}}} \Big[
        \mathbb{E}_{(s',z)\sim P_\xi(\cdot|s,a)}\Big[ \nabla_{\xi}\log P_{\xi}(s',z|s,a)G_{\pi}^{\mathsf P_{\xi}}(s,a,s')\Big]
    \Big].
\end{align}
\end{proof}
Next, we derive separate bounds for the two update regimes, depending on whether
\(J(\xi_i) \leq \tau+\eta\) or \(J(\xi_i) > \tau+\eta\).

When \(J(\xi_i) \leq \tau+\eta\), from Algorithm \ref{Alg:Find_worst_P}, we update the transition model with approximate NPG update. The standard NPG update rule is
\begin{align}\label{Eq:NPG_update}
    \xi_{i+1}
    =
    \xi_i
    -
    \alpha F(\xi_i)^{\dagger}
    \nabla_{\xi} V_{\pi}^{\mathsf P_{\xi_i}}(\rho).
\end{align}
Here, \(\dagger\) denotes the Moore--Penrose pseudoinverse, and \(F(\xi_i)\) is the Fisher information matrix:
\begin{align}
    F(\xi)
    &=
    \mathbb{E}_{(s,a)\sim d_{\pi,\rho}^{P_{\xi}}}
    \Big[
        \mathbb{E}_{x_{0:K}\sim P_\xi(\cdot\mid s,a)}
        \Big[
            \nabla_{\xi}\log P_{\xi}(x_{0:K}\mid s,a) 
            \left(
                \nabla_{\xi}\log P_{\xi}(x_{0:K}\mid s,a)
            \right)^{T}
        \Big]
    \Big].
\end{align}
It is helpful to define
\begin{align}
    L_G \paren*{w;\xi,d,P} = \mathbb{E}_{(s,a)\sim d}\bracket*{\mathbb{E}_{x_{0:K}\sim P(\cdot|s,a)}\bracket*{
        \paren*{w^T\nabla_\xi \log P_{\xi_i}(x_{0:K}|s,a) - G_{\pi}^{\mathsf P_{\xi_i}}(s,a,x_0)}^2
    }}.
\end{align}
The update rule $w_i^*$ satisfies
\begin{align}\label{eq:def_wi*}
    w_i^* = \argmin_{\norm{w}\leq W} L_G \paren*{w;\xi_i,d_{\pi,\rho}^{P_{\xi_i}},P_{\xi_i}}.
\end{align}

When $J(\xi_i) > \tau + \eta$, we minimize $J(\xi_i)$ with gradient descent. From Section~\ref{Sec2} we have
\begin{align}
    J(\xi) = \mathbb{E}_{(s,a)\sim \mathcal{D}}\bracket*{\KL\paren*{P(x_{0:K}|s,a)\|P_{\xi}(x_{0:K}|s,a)}} + C_1 - C_2.
\end{align}
Since $C_1$ and $C_2$ are $\xi$ independent, the gradient of $J(\xi)$ is
\begin{align}
    \nabla_{\xi}J(\xi) = \mathbb{E}_{(s,a)\sim \mathcal{D}} \bracket*{
        \mathbb{E}_{x_{0:K}\sim P(\cdot|s,a)} \bracket*{
            -\nabla_{\xi} \log P_{\xi}(x_{0:K}|s,a)
        }
    }.
\end{align}
The corresponding update rule is
\begin{align}\label{Eq:KL_update}
    \xi_{i+1} = \xi_i + \alpha {w_i} =  \xi_i - \alpha \nabla_{\xi}J(\xi) .
\end{align}

Next, we introduce some useful definitions and assumptions for the SDE-based diffusion model. Let $\xi^* = \argmin_{\xi \in \Xi}V_{\pi}^{P_{\xi}}(\rho)$ and $P^{*} = P_{\xi^*}$.
\begin{assumption}
    \begin{enumerate}
    \item $\log P_{\xi}(x_{0:K}|s,a)$ is $l$-smooth.
    \item $\norm*{\mathbb{E}_{(s,a)\sim \mathcal{D}}\bracket*{
    \mathbb{E}_{x_{0:K}\sim P(\cdot|s,a)}\bracket*{
        \nabla_\xi \log P_{\xi_i}(x_{0:K}|s,a)}
    }} \leq B_{\xi}$.
    \item $\mathbb{E}_{(s,a)\sim \mathcal{D}}\bracket*{
    \mathbb{E}_{x_{0:K}\sim P(\cdot|s,a)}\bracket*{
        \norm*{\nabla_\xi \log P_{\xi_i}(x_{0:K}|s,a)}^2}
    } \leq M_\xi^2$.
    \item $L_G(w_i^*;\xi_i,d_{\pi,\rho}^{P^*}, P^*) \leq \epsilon_{\text{bias}}$.
    \item $\mathbb{E}_{(s,a)\sim d_{\pi,\rho}^{P^*}} \bracket*{
    \KL\paren*{P^*(x_{0:K}|s,a)\|P_{\xi_0}(x_{0:K}|s,a)}
    } \leq B_{\KL}$.
    \item ${\sup_{w}\frac{w^T\Sigma^{(i)}_{d^*} w}{w^T\Sigma^{(i)}_{\rho} w}}\leq \kappa$, and ${\sup_{w}\frac{w^T\Sigma^{(i)}_{d^*} w}{w^T\Sigma^{(i)}_{\mathcal{D},P} w}}\leq \kappa'$,
    
    where $\Sigma_{\rho}^{(i)} \coloneqq \mathbb{E}_{s\sim \rho, a\sim \pi, x_{0:K} \sim P_{{\xi}_i}}\bracket*{\nabla_{\xi}\log P_{\xi_i}(x_{0:K}|s,a) \paren*{\nabla_{\xi}\log P_{\xi_i}(x_{0:K}|s,a)}^T} $,
    
     $\Sigma_{d^*}^{(i)} \coloneqq \mathbb{E}_{s\sim d_{\pi,\rho}^{P^*},a\sim\pi, x_{0:K} \sim P^*}\bracket*{\nabla_{\xi}\log P_{\xi_i}(x_{0:K}|s,a) \paren*{\nabla_{\xi}\log P_{\xi_i}(x_{0:K}|s,a)}^T}$,

     and $\Sigma_{\mathcal{D},P}^{(i)} \coloneqq \mathbb{E}_{(s,a)\sim \mathcal{D}, x_{0:K} \sim P}\bracket*{\nabla_{\xi}\log P_{\xi_i}(x_{0:K}|s,a) \paren*{\nabla_{\xi}\log P_{\xi_i}(x_{0:K}|s,a)}^T}$.
     \item There exists \(\lambda>0\) such that
        $
        \inf_{\substack{\xi: J(\xi)\geq\tau+\eta}}
        \norm*{\nabla_\xi J(\xi)}^2
        \geq \lambda \eta.
        $
        \end{enumerate}
\end{assumption}
Next, we will derive separate bounds for these two update paths.
\subsubsection{Case 1: \(J(\xi_i) \leq \tau+\eta\)}
The last assumption rules out stationary points outside the relaxed
uncertainty set. Together with the smoothness of \(J\) and a sufficiently
small step size, it ensures that each constraint-restoration update makes
uniform progress toward the set
\(\{\xi:J(\xi)\leq\tau+\eta\}\).
 When $J(\xi_i) \leq \eta + \tau$, we have that
\begin{align}
    &\mathbb{E}_{(s,a)\sim d_{\pi,\rho}^{P^*}} \bracket*{
        \KL\paren*{P^*(\cdot|s,a)\|P_{\xi_i}(\cdot|s,a)} - 
        \KL\paren*{P^*(\cdot|s,a)\|P_{\xi_{i+1}}(\cdot|s,a)}
    } \nn \\
    & = \mathbb{E}_{(s,a)\sim d_{\pi,\rho}^{P^*}}\bracket*{
        \mathbb{E}_{x_{0:K}\sim P^*(\cdot|s,a)}\bracket*{
            \log \frac{P_{\xi_{i+1}}(x_{0:K}|s,a)}{P_{\xi_{i}}(x_{0:K}|s,a)}
        }
    } \nn \\
    & \overset{(i)}{\geq} \mathbb{E}_{(s,a)\sim d_{\pi,\rho}^{P^*}}\bracket*{
        \mathbb{E}_{x_{0:K}\sim P^*(\cdot|s,a)}\bracket*{
            \nabla_{\xi} \log P_{\xi_i}(x_{0:K}|s,a)
        }
    }\paren*{\xi_{i+1} - \xi_i} - \frac{l}{2}\norm*{\xi_{i+1} - \xi_i}^2 \nn \\
    & = -\alpha \mathbb{E}_{(s,a)\sim d_{\pi,\rho}^{P^*}} \bracket*{
        \mathbb{E}_{x_{0:K}\sim P^*(\cdot|s,a)}\bracket*{
            G_{\pi}^{\mathsf P_{\xi_i}}(s,a,x_0)
        }
    } - \frac{\alpha^2 l}{2}\norm*{w_i^*}^2 \nn \\
        &\qquad + \alpha \mathbb{E}_{(s,a)\sim d_{\pi,\rho}^{P^*}} \bracket*{
            \mathbb{E}_{x_{0:K}\sim P^*(\cdot|s,a)}\bracket*{
                -\paren*{\nabla_{\xi}\log P_{\xi_i}(x_{0:K}|s,a)}^Tw_i^* + {G}_{\pi}^{\mathsf P_{\xi_i}}(s,a,x_0)
            }
        },
\end{align}
where (i) follows from the $l$-smoothness of $\log P_{\xi}(\cdot|s,a)$ with respect to \(\xi\).
From the performance difference lemma \cref{Eq:performance_difference}, we have that
\begin{align}\label{Eq:KL_bound_1}
    &V_{\pi}^{P_{\xi_i}}(\rho) - V_{\pi}^{P^*}(\rho) \nn \\
    & = - \frac{1}{1-\gamma}\mathbb{E}_{(s,a)\sim d_{\pi,\rho}^{P^*}}\bracket*{\mathbb{E}_{x_{0:K}\sim P^*(\cdot|s,a)}\bracket*{G_{\pi}^{\mathsf P_{\xi_i}}(s,a,x_0)}}\nn \\
    &\leq \frac{1}{\alpha(1-\gamma)}\paren*{\mathbb{E}_{(s,a)\sim d_{\pi,\rho}^{P^*}}\bracket*{
        \KL\paren*{P^*(\cdot|s,a)\|P_{\xi_{i}}(\cdot|s,a)} - 
        \KL\paren*{P^*(\cdot|s,a)\|P_{\xi_{i+1}}(\cdot|s,a)} 
    }}  \nn \\
        & \qquad + \frac{\alpha l}{2(1-\gamma)}\norm*{w_i^*}^2 \nn \\
        &\qquad + \frac{1}{1-\gamma} \underbrace{\mathbb{E}_{(s,a)\sim d_{\pi,\rho}^{\mathsf P^*}} \bracket*{
                \mathbb{E}_{x_{0:K}\sim P^*(\cdot|s,a)}\bracket*{
                    \paren*{\nabla_{\xi}\log P_{\xi_i}(x_{0:K}|s,a)}^Tw_i^* - {G}_{\pi}^{\mathsf P_{\xi_i}}(s,a,x_0)
                }
            } }_{\text{err}_i}.
\end{align}
$\text{err}_{i}$ can be bounded as
\begin{align}
    \text{err}_{i} &= \mathbb{E}_{(s,a)\sim d_{\pi,\rho}^{P^*}}\bracket*{
        \mathbb{E}_{x_{0:K}\sim P^*(\cdot|s,a)}\bracket*{
            \paren*{\nabla_{\xi}\log P_{\xi_i}(x_{0:K}|s,a)}^Tw_i^* - G_{\pi}^{P_{\xi_i}}(s,a,s')
        }
    }\nn \\
    &\leq \sqrt{\mathbb{E}_{(s,a)\sim d_{\pi,\rho}^{P^*}}\bracket*{
        \mathbb{E}_{x_{0:K}\sim P^*(\cdot|s,a)}\bracket*{
            \paren*{\paren*{\nabla_{\xi}\log P_{\xi_i}(x_{0:K}|s,a)}^Tw_i^{*} - G_{\pi}^{P_{\xi_i}}(s,a,s')}^2
        }
    }}\nn \\
    &= \sqrt{L_G(w_i^*;\xi_i,d_{\pi,\rho}^{P^*}, P^*)} \leq \sqrt{\epsilon_{\text{bias}}}\eqqcolon \epsilon_1.
\end{align}
\subsubsection{Case 2: \(J(\xi_i) > \tau+\eta\)}
When $J(\xi) \geq \eta + \tau$, we update $\xi$ to minimize $J(\xi)$. For notational convenience, let
\begin{align}
    g^{(i)}_{\mathcal{D},P} = \mathbb{E}_{(s,a)\sim \mathcal{D}}\bracket*{
    \mathbb{E}_{x_{0:K}\sim P(\cdot|s,a)}\bracket*{
        \nabla_\xi \log P_{\xi_i}(x_{0:K}|s,a)}
    },
\end{align}
and 
\begin{align}
    g^{(i)}_{d^*,P^*} = \mathbb{E}_{(s,a)\sim d_{\pi,\rho}^{P^*}}\bracket*{
        \mathbb{E}_{x_{0:K}\sim P^*(\cdot|s,a)}\bracket*{
        \nabla_\xi \log P_{\xi_i}(x_{0:K}|s,a)}
    }.
\end{align}
And the update rule is:
\begin{align}
    \xi_{i+1} = \xi_{i} + \alpha g^{(i)}_{\mathcal{D},P},
\end{align}
Similar to \cref{Eq:KL_bound_1}, when $\alpha \leq {\frac{1}{l}}$, we have that  

\begin{align}\label{Eq:KL_bound_2}
    &\mathbb{E}_{(s,a)\sim d_{\pi,\rho}^{P^*}} \bracket*{
        \KL\paren*{P^*(\cdot|s,a)\|P_{\xi_i}(\cdot|s,a)} - 
        \KL\paren*{P^*(\cdot|s,a)\|P_{\xi_{i+1}}(\cdot|s,a)}
    } \nn \\
    &\geq \mathbb{E}_{(s,a)\sim d_{\pi,\rho}^{P^*}}\bracket*{
        \mathbb{E}_{x_{0:K}\sim P^*(\cdot|s,a)}\bracket*{
            \nabla_{\xi} \log P_{\xi_i}(x_{0:K}|s,a)
        }
    }\paren*{\xi_{i+1} - \xi_i} - \frac{l}{2}\norm*{\xi_{i+1} - \xi_i}^2 \nn \\
    & = \alpha \paren*{\mathbb{E}_{(s,a)\sim d_{\pi,\rho}^{P^*}, x_{0:K}\sim P^*(\cdot|s,a)}\bracket*{\nabla_{\xi} \log P_{\xi_i}(x_{0:K}|s,a)}}^T
    g^{(i)}_{\mathcal{D},P} - \frac{\alpha^2l}{2}\norm*{g^{(i)}_{\mathcal{D},P}}^2 \nn \\
    & = \alpha \paren*{ g_{d^*,P^*}^{(i)} - g_{\mathcal{D,P}}^{(i)}}^T g^{(i)}_{\mathcal{D},P} + \alpha (g_{\mathcal{D,P}}^{(i)})^T g^{(i)}_{\mathcal{D},P}
        - \frac{\alpha^2l}{2}\norm*{g^{(i)}_{\mathcal{D},P}}^2 \nn \\
    & =  - \alpha \text{err}_{\text{shift}}^{(i)} + \paren*{\alpha - \frac{\alpha^2 l }{2}}\norm*{g^{(i)}_{\mathcal{D},P}}^2 \nn \\
    &\geq - \alpha \text{err}_{\text{shift}}^{(i)} + \frac{\alpha}{2}\norm*{g^{(i)}_{\mathcal{D},P}}^2,
\end{align}
where the distribution-shift error is defined as
\begin{align}
\mathrm{err}_{\mathrm{shift}}^{(i)}
:=
\left(
g_{\mathcal D,P}^{(i)}
-
g_{d^*,P^*}^{(i)}
\right)^\top g^{(i)}_{\mathcal{D},P}.
\end{align}
Rearranging, we have
\begin{align}\label{eq:geq_prog}
    \frac{\alpha}{2}\norm*{g^{(i)}_{\mathcal{D},P}}^2 \leq \alpha \text{err}_{\text{shift}}^{(i)}  + \mathbb{E}_{(s,a)\sim d_{\pi,\rho}^{P^*}} \bracket*{
        \KL\paren*{P^*(\cdot|s,a)\|P_{\xi_i}(\cdot|s,a)} - 
        \KL\paren*{P^*(\cdot|s,a)\|P_{\xi_{i+1}}(\cdot|s,a)}
    }.
\end{align}
Then, we proceed to bound the error terms. First, we bound \(\text{err}_{\mathrm{shift}}^{(i)}\):
\begin{align}
    \text{err}_{\text{shift}}^{(i)}&= \paren*{g_{\mathcal{D},P}^{(i)} - g_{d^*,P^*}^{(i)} }^T w_i\nn \\ 
    &\overset{(i)}{\leq} \sqrt{2} \operatorname{Hel}\paren*{\mu_{d_{\pi,\rho}^{P^*}, P^*} , \mu_{\mathcal{D},P}} \paren*{\sqrt{w_i^T\Sigma_{d^*}^{(i)} w_i} + \sqrt{w_i^T\Sigma_{\mathcal{D},P}^{(i)} w_i}} \nn \\
    &\overset{(ii)}{\leq} \sqrt{2} \operatorname{Hel} \paren*{\mu_{d_{\pi,\rho}^{P^*}, P^*} , \mu_{\mathcal{D},P}} \paren*{\sqrt{\kappa'} +1}\sqrt{w_i^T\Sigma_{\mathcal{D},P}^{(i)} w_i}\nn \\
    &\leq \sqrt{2}\operatorname{Hel} \paren*{\mu_{d_{\pi,\rho}^{P^*}, P^*} , \mu_{\mathcal{D},P}}\paren*{\sqrt{\kappa'} +1}M_\xi B_{\xi} \eqqcolon \epsilon_2,
\end{align}
where $\mu_{d,p}(s,a,x_{0:K}) \coloneqq d(s,a)P(x_{0:K}| s,a)$ denotes the joint distribution, and $\operatorname{Hel}$ denotes the Hellinger distance. Inequality (i) follows by applying the Cauchy--Schwarz inequality to the Hellinger factorization \cite{gibbs2002choosing}, whereas inequality (ii) follows from the stated assumptions.

Let
\begin{align}
    \mathcal{N}_{0}
    :=
    \left\{ i : J(\xi_i) \leq \tau+\eta \right\},
    \qquad
    \mathcal{N}_{1}
    :=
    \left\{ i : J(\xi_i) > \tau+\eta \right\}.
\end{align}
Combining \cref{Eq:KL_bound_1} and \cref{eq:geq_prog}, we have that
\begin{align}
    &\alpha (1-\gamma) \sum_{i\in \mathcal{N}_0}\paren*{V_{\pi}^{P_{\xi}}(\rho) - V_{\pi}^{P^*}(\rho)} + \frac{\alpha}{2}\sum_{i\in\mathcal{N}_1}\norm*{g^{(i)}_{\mathcal{D},P}}^2 \nn \\
    &\leq \sum_{i=0}^{N-1}\mathbb{E}_{(s,a)\sim d_{\pi,\rho}^{P^*}} \bracket*{
        \KL\paren*{P^*(\cdot|s,a)\|P_{\xi_{i}}(\cdot|s,a)} - 
        \KL\paren*{P^*(\cdot|s,a)\|P_{\xi_{i+1}}(\cdot|s,a)}
    } \nn \\
        & \qquad + \sum_{i\in \mathcal{N}_0} \paren*{\frac{\alpha^2 l}{2}\norm*{w_i}^2 + \alpha\text{err}_i} + \sum_{i\in \mathcal{N}_1}\paren*{\alpha \text{err}_{\text{shift}}^{(i)} } \nn \\
    &\leq \mathbb{E}_{(s,a)\sim d_{\pi,\rho}^{P^*}} \bracket*{
        \KL\paren*{P^*(\cdot|s,a)\|P_{\xi_0}(\cdot|s,a)}
    }  + \frac{\alpha^2 l W^2 N }{2} + \alpha\paren*{\sum_{i\in \mathcal{N}_0}{\text{err}_i}+ \sum_{i\in \mathcal{N}_1} \text{err}_{\text{shift}}^{(i)}}.
\end{align}
When $i \in \mathcal{N}_1$, from the assumptions we have that
\begin{align}
    \norm*{g^{(i)}_{\mathcal{D},P}}^2 \geq \lambda \eta.
\end{align}
Then we have that,
\begin{align}\label{Eq:diff_bound}
    &\alpha\sum_{i\in \mathcal{N}_0}\paren*{V_{\pi}^{P_{\xi}}(\rho) - V_{\pi}^{P^*}(\rho)} + \frac{\alpha\lambda\eta}{2(1-\gamma)}|\mathcal{N}_1|\nn \\
    &\leq \frac{1}{1-\gamma}\mathbb{E}_{(s,a)\sim d_{\pi,\rho}^{P^*}} \bracket*{
        \KL\paren*{P^*(\cdot|s,a)\|P_{\xi_0}(\cdot|s,a)}
    } + \frac{\alpha^2 l W^2 N}{2(1-\gamma)}+ \frac{\alpha}{1-\gamma}\paren*{\sum_{i\in \mathcal{N}_0}\text{err}_i+ \sum_{i\in \mathcal{N}_1} \text{err}_{\text{shift}}^{(i)}}.
\end{align}
\begin{lemma}
If 
\begin{align}\label{Eq:contradiction}
    \frac{\alpha\lambda\eta}{4(1-\gamma)}N &\geq \frac{1}{1-\gamma}\mathbb{E}_{(s,a)\sim d_{\pi,\rho}^{P^*}} \bracket*{
        \KL\paren*{P^*(\cdot|s,a)\|P_{\xi_0}(\cdot|s,a)}
    } \nn \\
    & \qquad+ \frac{\alpha^2 l W^2 N}{2(1-\gamma)}+ \frac{\alpha}{1-\gamma}\paren*{\sum_{i\in \mathcal{N}_0}\text{err}_i+ \sum_{i\in \mathcal{N}_1} \text{err}_{\text{shift}}^{(i)}},
\end{align}
then we have the following holds
\begin{enumerate}
    \item $|\mathcal{N}_0| \neq 0$
    \item One of the following two statements must hold
    \begin{enumerate}
        \item $|\mathcal{N}_0| \geq \frac{N}{2}$
        \item $\sum_{i\in\mathcal{N}_0} \paren*{V_{\pi}^{P_{\xi_i}}(\rho) - V_{\pi}^{P^*}(\rho)} \leq 0$
    \end{enumerate}
\end{enumerate}
\end{lemma}
\begin{proof}
    If $|\mathcal{N}_0| = 0$, then we have
    \begin{align}
        &\frac{\alpha\lambda\eta}{2(1-\gamma)} N \nn \\
        &\leq \frac{1}{1-\gamma}\mathbb{E}_{(s,a)\sim d_{\pi,\rho}^{P^*}} \bracket*{
        \KL\paren*{P^*(\cdot|s,a)\|P_{\xi_0}(\cdot|s,a)}
    } \nn \\
    &\qquad+ \frac{\alpha^2 l W^2 N}{2(1-\gamma)}+ \frac{\alpha}{1-\gamma}\paren*{\sum_{i\in \mathcal{N}_0}\text{err}_i+ \sum_{i\in \mathcal{N}_1} \text{err}_{\text{shift}}},
    \end{align}
    which contradict with \cref{Eq:contradiction}.

    If $\sum_{i\in \mathcal{N}_0} \paren*{V_{\pi}^{P_{\xi_i}}(\rho) - V_{\pi}^{P^*}(\rho)} \leq 0$, then (b) in item 2 holds. If $\sum_{i\in \mathcal{N}_0} \paren*{V_{\pi}^{P_{\xi_i}}(\rho) - V_{\pi}^{P^*}(\rho)} \geq 0$, then we have that 
    \begin{align}
    &\frac{\alpha\lambda\eta}{2(1-\gamma)} |\mathcal{N}_1| \nn \\
    &\leq \frac{1}{1-\gamma}\mathbb{E}_{(s,a)\sim d_{\pi,\rho}^{P^*}} \bracket*{
    \KL\paren*{P^*(\cdot|s,a)\|P_{\xi_0}(\cdot|s,a)}
    } \nn \\
    & \qquad+ \frac{\alpha^2 l W^2 N}{2(1-\gamma)} + \frac{\alpha}{1-\gamma}\paren*{\sum_{i\in \mathcal{N}_0}\text{err}_i+ \sum_{i\in \mathcal{N}_1} \text{err}_{\text{shift}}}.
    \end{align}
    If $|\mathcal{N}_0| \leq N/2$, then we have that $|\mathcal{N}_1| \geq N/2$. Then \cref{Eq:diff_bound} implies that
    \begin{align}
        &\frac{\alpha\lambda\eta}{2(1-\gamma)} \frac{N}{2} \leq\frac{\alpha\lambda\eta}{2(1-\gamma)} |\mathcal{N}_1| \nn \\
        &\leq \frac{1}{1-\gamma}\mathbb{E}_{(s,a)\sim d_{\pi,\rho}^{P^*}} \bracket*{
            \KL\paren*{P^*(\cdot|s,a)\|P_{\xi_0}(\cdot|s,a)}
        }  + \frac{\alpha^2 l W^2 N}{2(1-\gamma)}+ \frac{\alpha}{1-\gamma}\paren*{\sum_{i\in \mathcal{N}_0}\text{err}_i+ \sum_{i\in \mathcal{N}_1} \text{err}_{\text{shift}}},
    \end{align}
    which contradict with \cref{Eq:contradiction}.
\end{proof}
Define $\epsilon_{\text{max}} = \max \bracec*{\epsilon_1, \epsilon_2}$.
If we choose
\begin{align}
    \alpha = \sqrt{\frac{2 B_{KL}}{l W ^2 N}}, \quad N \geq \frac{2B_{\KL}l}{W^2}
\end{align}
and
\begin{align}
    \eta = 4\sqrt{\frac{2B_{\KL}lW^2}{\lambda^2N}} + \frac{4\epsilon_{\text{max}}}{\lambda },
\end{align}
We have that
\begin{align}
    \mathbb{E}\bracket*{V_{\pi}^{P_{\text{out}}}(\rho)  - V_{\pi}^{P^*}(\rho)} \leq \sqrt{\frac{8B_{\KL} l W^2}{(1-\gamma)^2 N}}+ \frac{2\epsilon_{\text{max}}}{(1-\gamma)},
\end{align}
and
\begin{align}
    \mathbb{E}\bracket*{J(\xi_{\text{out}})} - \tau \leq  4\sqrt{\frac{2B_{\KL}lW^2}{\lambda^2N}} + \frac{4\epsilon_{\text{max}}}{\lambda}.
\end{align}
\begin{proof}
    We first prove the convergence of $V_\pi^{P_{\text{out}}}(\rho)$. With our selection of $\eta$, \cref{Eq:contradiction} is satisfied. Then from \cref{Eq:diff_bound} we have that
    \begin{align}
        &\alpha\sum_{i\in \mathcal{N}_0}\paren*{V_{\pi}^{P_{\xi}}(\rho) - V_{\pi}^{P^*}(\rho)} \nn \\
        &\leq \alpha\sum_{i\in \mathcal{N}_0}\paren*{V_{\pi}^{P_{\xi}}(\rho) - V_{\pi}^{P^*}(\rho)} + \frac{{\alpha \lambda} \eta}{2(1-\gamma)} |\mathcal{N}_1|\nn \\
    &\leq \frac{1}{1-\gamma}\mathbb{E}_{(s,a)\sim d_{\pi,\rho}^{P^*}} \bracket*{
            \KL\paren*{P^*(\cdot|s,a)\|P_{\xi_0}(\cdot|s,a)}
        }  + \frac{\alpha^2 l W^2 N}{2(1-\gamma)}+ \frac{\alpha}{1-\gamma}\paren*{\sum_{i\in \mathcal{N}_0}\text{err}_i+ \sum_{i\in \mathcal{N}_1} \text{err}_{\text{shift}}} \nn \\
    &\leq \frac{B_{KL}  }{1-\gamma} + \frac{\alpha^2 l W^2 N}{2(1-\gamma)}+\frac{\alpha N \epsilon_{\text{max}}}{1-\gamma}.
    \end{align}
Then we have that whether $\mathbb{E}\bracket*{V_{\pi}^{P_{\text{out}}}(\rho) - V_{\pi}^{P^*}(\rho)} \leq 0$ or
\begin{align}
    \mathbb{E}\bracket*{V_{\pi}^{P_{\text{out}}}(\rho) - V_{\pi}^{P^*}(\rho)} &= \frac{1}{|\mathcal{N}_0|}\sum_{i\in \mathcal{N}_0}\paren*{V_{\pi}^{P_{\xi}}(\rho) - V_{\pi}^{P^*}(\rho)} \nn \\
    &\leq \frac{4B_{\KL} }{\alpha(1-\gamma)N} + \frac{2\epsilon_{\text{max}}}{(1-\gamma)} \nn \\
    &= \sqrt{\frac{8B_{\KL} l W^2}{(1-\gamma)^2 N}}+ \frac{2\epsilon_{\text{max}}}{(1-\gamma)}.
\end{align}
Then we proceed to bound the constraints violation,
\begin{align}
    \mathbb{E}\bracket*{J(\xi_{\text{out}})} - \tau &= \frac{1}{|\mathcal{N}_0|}\sum_{i \in \mathcal{N}_0}J(\xi_i) - \tau \nn \\
    &\leq \eta = 4\sqrt{\frac{2B_{\KL}lW^2}{\lambda^2N}} + \frac{4\epsilon_{\text{max}}}{\lambda }.
\end{align}

\end{proof}
\subsection{Convergence of the Outer Loop.}\label{Prof: outer loop}
We first present the assumptions we make to prove the convergence of the outer-loop.

\begin{assumption}
    \begin{enumerate}
    \item $ \log \pi_{\theta}(a|s)$ is $l_{\theta}$-smooth.
    \item $\norm*{\nabla_{\theta} \log \pi_{\theta}(a|s)} \leq B_{\Theta}$
\end{enumerate}
\end{assumption}
Let $\Phi (\theta,\xi) = V_{\pi_{\theta}}^{P_\xi}(\rho)$, and $\Psi(\theta) = \min_{\xi\in\Xi} V_{\pi_{\theta}}^{P_{\xi}}(\rho)$.
First, we have the following lemmas.
\begin{lemma}$\Phi (\theta,\xi)$ is smooth about $\theta$:
    \begin{align}
    \norm*{\nabla_{\theta}\Phi (\theta_1,\xi) - \nabla_{\theta}\Phi (\theta_2,\xi)} \leq L_{\Theta} \norm*{\theta_1 - \theta_2},
\end{align}
where 
\begin{align}
    L_{\Theta} = \frac{l_{\theta}}{(1-\gamma)^2} + \frac{(1+\gamma)B_{\Theta}^2}{(1-\gamma)^3}.
\end{align}
And we have that,
\begin{align}
    \abs*{\Phi (\theta_1,\xi) - \Phi (\theta_2,\xi)} \leq \frac{B_{\Theta}}{(1-\gamma)^2} \norm*{\theta_1 - \theta_2}.
\end{align}
\end{lemma}
\begin{lemma}
    $\norm*{\nabla_{\theta}\Phi(\theta,\xi)}$ is bounded:
    \begin{align}
        \norm*{\nabla_{\theta}\Phi(\theta,\xi)} \leq L_{\pi} = \frac{B_{\Theta}}{(1-\gamma)^2}.
    \end{align}
\end{lemma}
\begin{lemma}\label{Lemma:Psi_continuous}
The robust objective $\Psi(\theta)$ is $\frac{B_{\Theta}}{(1-\gamma)^2}$-Lipschitz continuous, i.e.,
\begin{align}
|\Psi(\theta_1)-\Psi(\theta_2)|
\leq
\frac{B_{\Theta}}{(1-\gamma)^2}
\|\theta_1-\theta_2\|.
\end{align}
\end{lemma}

\begin{proof}
Let $\xi_i \in \argmin_{\xi\in\Xi}\Phi(\theta_i,\xi)$ for $i=1,2$. Then
\begin{align}
\Psi(\theta_1)-\Psi(\theta_2)
&=
\Phi(\theta_1,\xi_1)-\Phi(\theta_2,\xi_2) \leq
\Phi(\theta_1,\xi_2)-\Phi(\theta_2,\xi_2) \leq
\frac{B_{\Theta}}{(1-\gamma)^2}
\|\theta_1-\theta_2\|.
\end{align}
Exchanging $\theta_1$ and $\theta_2$ gives the reverse inequality, and hence the result.
\end{proof}

Since $\Psi$ is Lipschitz continuous and $\Phi(\theta,\xi)$ is $L_{\Theta}$-smooth with respect to $\theta$ for every $\xi\in\Xi$, Lemma~3 of \citep{thekumparampil2019efficient} implies that $\Psi(\theta)=\min_{\xi\in\Xi}\Phi(\theta,\xi)$ is $L_{\Theta}$-weakly concave.

We have the Moreau envelope of $\Psi$ defined as:
\begin{align}
    \Psi_{\frac{1}{2L_{\Theta}}}(\theta) = \max_{\theta'} \bracec*{\Psi(\theta') - L_{\Theta} \norm*{\theta' - \theta}^2},
\end{align}
and let 
\begin{align}
    \tilde{\theta}_t = \argmax_{\theta}\bracec*{\Psi(\theta) - L_{\Theta} \norm*{\theta - \theta_t}^2}.
\end{align}
Then we have that
\begin{align}\label{Eq:Psi_ind}
    &\Psi_{\frac{1}{2L_{\Theta}}}(\theta_{t+1}) \nn \\ &= \max_{\theta} \bracec*{\Psi(\theta) - L_{\Theta} \norm*{\theta - \theta_{t+1}}^2} \nn \\
    &\geq \Psi(\tilde{\theta_t}) - L_{\Theta} \norm*{\theta_{t+1} - \tilde\theta_t}^2 \nn \\
    &=\Psi(\tilde{\theta_t}) -L_{\Theta} \norm*{\theta_{t} + \beta\nabla_{\theta}\Phi(\theta_t,\xi_t) - \tilde\theta_t}^2 \nn \\
    &= \Psi(\tilde{\theta_t}) - L_{\Theta} \norm*{\theta_t - \tilde\theta_t}^2 - L_{\Theta}\beta^2 \norm*{\nabla_{\theta}\Phi(\theta_t,\xi_t)}^2  - 2\beta L_{\Theta}\langle \theta_t -\tilde\theta_t, \nabla_{\theta}\Phi(\theta_t,\xi_t)\rangle \nn \\
    &\geq \Psi_{\frac{1}{2L_{\Theta}}}(\theta_t) - L_{\Theta}\beta^2 \norm*{\nabla_{\theta}\Phi(\theta_t,\xi_t)}^2  + 2\beta L_{\Theta} \paren*{\Psi(\tilde\theta_t) - \Psi(\theta_t) - \epsilon_t - \frac{L_{\Theta}}{2} \norm*{\tilde\theta_t - \theta_t}^2},
\end{align}
where the last inequality follows from
\begin{align}
    \Psi(\tilde\theta_t)\leq \Phi(\tilde\theta_t,\xi_t)&\leq \Phi(\theta_t,\xi_t) + \langle \tilde\theta_t - \theta_t, \nabla_{\theta}\Phi(\theta_t,\xi_t)\rangle + \frac{L_{\Theta}}{2} \norm*{\tilde\theta_t - \theta_t}^2 \nn \\
    &\leq \Psi(\theta_t) + \epsilon_t + \langle \tilde\theta_t - \theta_t, \nabla_{\theta}\Phi(\theta_t,\xi_t)\rangle + \frac{L_{\Theta}}{2} \norm*{\tilde\theta_t - \theta_t}^2.
\end{align}
By summing \cref{Eq:Psi_ind} up over $t$, we have that
\begin{align}
    \Psi_{\frac{1}{2L_{\Theta}}}(\theta_T) &\geq \Psi_{\frac{1}{2L_{\Theta}}}(\theta_0)  + 2\beta L_{\Theta} \sum_{t=0}^{T-1}\paren*{\Psi(\tilde\theta_t) - \Psi(\theta_t) - \epsilon_t - \frac{L_{\Theta}}{2} \norm*{\tilde\theta_t - \theta_t}^2}  - TL_{\Theta}\beta^2 L_{\pi}^2.
\end{align}
Rearrange, we have that
\begin{align}
    &\sum_{t=0}^{T-1}\paren*{\Psi(\tilde\theta_t) - \Psi(\theta_t)  - \frac{L_{\Theta}}{2} \norm*{\tilde\theta_t - \theta_t}^2} \leq \frac{\Psi_{\frac{1}{2L_{\Theta}}}(\theta_T) - \Psi_{\frac{1}{2L_{\Theta}}}(\theta_0)}{2\beta L_{\Theta}} + \frac{T\beta}{2} L_{\pi}^2 + \sum_{t=0}^{T-1}\epsilon_t.
\end{align}
We can bound the term in the summation as follows,
\begin{align}
    &\Psi(\tilde\theta_t) - \Psi(\theta_t) - \frac{L_{\Theta}}{2} \norm*{\tilde\theta_t - \theta_t}^2  \nn \\
    &=\Psi(\tilde\theta_t) - L_{\Theta} \norm*{\tilde\theta_t - \theta_t}^2 - \Psi(\theta_t) + L_{\Theta} \norm*{\tilde\theta_t - \theta_t}^2 - \frac{L_{\Theta}}{2} \norm*{\tilde\theta_t - \theta_t}^2 \nn \\
    &\overset{(i)}{\geq} {L_{\Theta}} \norm*{\tilde\theta_t - \theta_t}^2 = \frac{1}{4L_{\Theta}}\norm*{\nabla_\theta \Psi_{\frac{1}{2L_{\Theta}}}(\theta_t)}^2,
\end{align}
where (i) follows from the strong concavity of $\Psi(\theta) - L_{\Theta}\norm*{\theta - \theta_t}^2$, and $\tilde\theta_t$ is its optimal point. Also, we have that 
\begin{align}
    &\Psi_{\frac{1}{2L_{\Theta}}}(\theta_1) - \Psi_{\frac{1}{2L_{\Theta}}}(\theta_2) \nn \\ &= \max_{\theta} \bracec*{\Psi(\theta) - L_{\Theta} \norm*{\theta - \theta_1}^2} - \max_{\theta} \bracec*{\Psi(\theta) - L_{\Theta} \norm*{\theta - \theta_2}^2} \nn \\
    &\leq \sup_{u}\bracec*{\Psi(\theta_1+u) - \Psi(\theta_2+u)}\nn \\
    &\leq L_{\pi} \norm*{\theta_1 - \theta_2} \leq \frac{1}{1 - \gamma},
\end{align}
where the last inequality follows from the $L_\pi$-Lipschitz continuity of $\Psi$.
Combining the above results, we have that,
\begin{align}
    \frac{1}{4L_{\Theta}}\sum_{t=0}^{T-1}\norm*{\nabla_\theta \Psi_{\frac{1}{2L_{\Theta}}}(\theta_t)}^2 
    \leq \frac{ L_{\pi}\norm*{\theta_T - \theta_0}}{2\beta L_{\Theta}}+ \frac{T\beta}{2} L_{\pi}^2 + \sum_{t=0}^{T-1}\epsilon_t.
\end{align}
Choosing
\begin{align}
    \beta
    =
    \sqrt{\frac{\|\theta_T-\theta_0\|}{{L_{\Theta}L_{\pi}T}}},
\end{align}
we obtain
\begin{align}
    \frac{1}{T}
    \sum_{t=0}^{T-1}
    \left\|
        \nabla_\theta
        \Psi_{\frac{1}{2L_{\Theta}}}(\theta_t)
    \right\|^2
    \leq
    4\sqrt{\frac{L_{\pi}^3L_{\Theta}\|\theta_T-\theta_0\|}{{T}}}
    +
    \frac{4L_{\Theta}}{T}
    \sum_{t=0}^{T-1}
    \epsilon_t .
\end{align}
Thus, the stationarity measure converges at rate \(\mathcal O(T^{-1/2})\) up to the policy-evaluation error. However, this only provides a stationary-point guarantee rather than a global convergence guarantee. The latter is lost due to policy function approximation; under direct parameterization, one can derive global convergence with similar residual error terms.
\section{Experiment Details}\label{Sec:experiment_details}

\subsection{Codebase}
Since RAMBO \citep{rigter2022rambo} is the closest algorithm to ours, we build our algorithm on the OfflineRLKit codebase \citep{offinerlkit}, replacing its Gaussian dynamics model with more expressive generative world models, including diffusion models and conditional VAEs.
\rev{\subsection{Baseline Algorithms and Distinctions from GIRO}}

\begingroup

We compare GIRO with CQL, IQL, MOPO, RAMBO, and MOBILE,
using their OfflineRL-Kit implementations.

\paragraph{Model-free methods: CQL and IQL.}
CQL~\citep{kumar2020conservative} regularizes Q-values to
mitigate overestimation, while IQL~\citep{kostrikov2021offline}
uses expectile value regression and advantage-weighted
behavioral cloning. Neither method learns a world model,
whereas GIRO explicitly optimizes against adverse dynamics.

\paragraph{Penalty methods: MOPO and MOBILE.}
MOPO~\citep{yu2020mopo} penalizes synthetic rewards using
model uncertainty, while MOBILE~\citep{sun2023model}
penalizes Bellman estimates using disagreement across
dynamics models. GIRO instead searches for a worst-case
world model subject to a training-loss budget.

\paragraph{Adversarial method: RAMBO.}
RAMBO~\citep{rigter2022rambo} is the closest baseline,
as it also alternates policy improvement with adversarial
model updates. Although motivated by a constrained robust
RL formulation, its practical algorithm combines adversarial
return minimization with a fixed-weight negative
log-likelihood penalty. This regularized objective does not,
by itself, guarantee satisfaction of a prescribed uncertainty
constraint. GIRO instead solves the constrained robust RL
problem with an explicit training-loss budget.

In our experiments, MOPO, MOBILE, and RAMBO use ensembles
of dynamics models with Gaussian outputs, while GIRO uses
conditional VAE or diffusion world models.

\endgroup

\subsection{World Model Training}
\input{world_model_hyperparameter}
\subsection{Robust Policy Training}
\input{policy_training_hyperparameter}

\subsection{Hyperparameter Tuning}
\input{hyperparameter_table}

\section{More Experiment Results}\label{Apx:more_results}
\subsection{Detailed Robustness results}
Table~\ref{tab:d4rl_giro_robustness} presents the nominal and disturbed-environment evaluation results. Each result is averaged over three random seeds, with 20 evaluation episodes conducted for every combination of task, policy seed, and disturbance condition. We report the mean and standard deviation across seeds for each task and condition. The disturbance mechanisms applied to the evaluation environment are described below. GIRO and model-based SAC are trained with generated samples from the CVAE world model. GIRO diffusion results are trained with the diffusion world model.
\input{cvae_results}

\textbf{State-IID:} At every evaluation step, we independently sample uniform observation noise and add it to the state observed by the policy. For state dimension $j$, the noise is sampled as
$\epsilon_{t,j} \sim \mathcal{U}(-0.1\sigma_j,\,0.1\sigma_j)$,
where $\sigma_j$ is the standard deviation of that state dimension in the task's offline dataset.

\textbf{State-Static:} At the beginning of each episode, we sample a uniform bias for every state dimension using
$b_j \sim \mathcal{U}(-0.1\sigma_j,\,0.1\sigma_j)$.
The same bias vector is added to every state observed by the policy throughout that episode. A new bias is sampled for each episode.

\textbf{Action-IID:} At every evaluation step, we add independently sampled Gaussian noise to the action produced by the policy. For action dimension $j$, the noise standard deviation is $0.1|a_{t,j}|$. The perturbed action is clipped to the valid action range before being applied to the environment.

\textbf{Action-Static:} At the beginning of each episode, we sample a multiplicative gain for every action dimension as
$g_j \sim \mathcal{N}(1,\,0.1^2)$.
The same gain is applied throughout the episode, so the executed action is $\tilde{a}_{t,j}=g_j a_{t,j}$, followed by clipping to the valid action range.

\textbf{Mass Disturbance:} We multiply all MuJoCo body masses by a global scaling factor from $\{0.95,\,1.05\}$ during policy evaluation and report performance under each setting.

\textbf{Friction Disturbance:} We multiply all MuJoCo geometry-friction parameters by a global scaling factor from $\{0.95,\,1.05\}$ during policy evaluation and report performance under each setting.

\input{diffusion_results}

\begingroup
\subsection{Results Discussion}

GIRO (VAE) achieves the highest worst-case return on two
of nine datasets (Hopper-M and Hopper-MR), while GIRO
(Diffusion) leads on two others (HC-ME and Walker2d-MR).
RAMBO leads on four datasets and MOBILE on one.

The worst disturbances reveal shared weaknesses:
State-IID is worst for every policy on HC-ME, while
all worst cases on HC-MR occur under State-IID or
State-Static. On Hopper-M, Action-IID is worst for four
baselines, whereas GIRO (VAE) maintains a return of $100.5$
under this condition.

Hopper presents a challenging robustness test, with several
baselines showing large performance drops under perturbations.
GIRO (VAE) achieves its largest gains over the strongest
baselines on Hopper-M and Hopper-MR, maintaining worst-case
returns of $97.9$ and $95.9$, compared with $82.4$ and $83.5$.
These gains on challenging tasks contribute to its higher
aggregate worst-case score and are consistent with its
adversarial training objective.

\endgroup
\begingroup

\subsection{Results with large disturbance.}

The robustness evaluation in the main text perturbs body mass
and friction by $\pm 5\%$. To test larger shifts in the dynamics,
we scale the body mass and the friction coefficient of the
evaluation environment by factors of $0.8$, $0.9$, $0.95$,
$1.05$, $1.1$, and $1.2$, and evaluate every method with
20 episodes per condition and three seeds.
Table~\ref{tab:mass_friction_robustness} reports the normalized
score for each dataset and scaling factor, together with each
method's worst case over the twelve disturbed conditions,
and Table~\ref{tab:mass_friction_aggregate} sums the worst case
and the variance across the nine datasets.

The original GIRO hyperparameters were tuned for small
perturbations, so we also report GIRO (VAE, FT), which
fine-tunes the GIRO (VAE) checkpoints for an additional
$200{,}000$ steps with a single setting shared by all datasets:
a larger uncertainty budget (budget scale $1.02$), a larger
adversarial step size ($3\times10^{-6}$), and a doubled entropy
coefficient. We report the checkpoint after these $200{,}000$
steps for every dataset, without checkpoint selection.
GIRO (VAE, FT) attains the highest sum of worst-case returns
($603.4$, against $530.5$ for RAMBO and $476.4$ for the
original GIRO (VAE)) and the lowest sum of variances,
and it improves the worst-case performance of the original
checkpoints on seven of the nine datasets. 

To check whether this gain comes from fine-tuning itself, we
fine-tune RAMBO and Mobile in the same way: starting from the
released OfflineRL-Kit checkpoints evaluated above, each is
trained for an additional $200{,}000$ steps with a single
setting shared by all datasets. All other hyperparameters follow
the released per-dataset configurations, and only the robustness
hyperparameters are searched. For RAMBO, we search the
adversarial weight over $\{3\times10^{-4}, 10^{-3},
3\times10^{-3}\}$ (released: $0$ or $3\times10^{-4}$, depending
on the dataset), also continue training with the released
weights, and try a larger adversary learning rate of $10^{-3}$
(released: $3\times10^{-4}$) with weight $3\times10^{-4}$. For
Mobile, we scale the released per-dataset penalty coefficients
by $\times 1$, $\times 2$, and $\times 4$. Each setting is
trained on three seeds for all nine datasets and screened with
10 episodes at body-mass and friction scales of $\times 0.8$,
$\times 0.9$, $\times 1.1$, and $\times 1.2$. We select the
setting with the highest sum of worst-case returns and exclude
settings in which a run diverged. For RAMBO, the screening sums
are $468.8$ (released weights), $481.8$ ($3\times10^{-4}$),
$458.5$ ($10^{-3}$), and $511.1$ ($3\times10^{-3}$), and the
larger adversary learning rate diverges on Hopper-ME; we
therefore use $3\times10^{-3}$, ten times the largest released
value. For Mobile, the screening sums are $502.4$, $425.3$, and
$304.2$ for $\times 1$, $\times 2$, and $\times 4$, and the
$\times 4$ setting collapses on HalfCheetah-ME and Walker2d-ME;
we therefore keep the original coefficients. Fine-tuning does
not give the baselines a comparable gain: the sum of worst-case
returns is $515.2$ for RAMBO (FT) and $499.7$ for Mobile (FT),
compared with $530.5$ and $483.6$ before fine-tuning, and the
worst case improves on only three and four of the nine datasets,
respectively. Their sums of variances ($1466.5$ and $2241.9$)
also remain well above that of GIRO (VAE, FT).

\input{large_disturbance}

\endgroup
\end{document}

%% file: math_commands.tex
\usepackage{amsmath,amsfonts,bm}

\def\eqref#1{equation~\ref{#1}}

\def\1{\bm{1}}

\DeclareMathAlphabet{\mathsfit}{\encodingdefault}{\sfdefault}{m}{sl}
\SetMathAlphabet{\mathsfit}{bold}{\encodingdefault}{\sfdefault}{bx}{n}

\newcommand{\KL}{{\mathrm{KL}}}

\DeclareMathOperator*{\argmax}{arg\,max}
\DeclareMathOperator*{\argmin}{arg\,min}

%% file: world_model_hyperparameter.tex
Following previous works \cite{yu2020mopo, sun2023model, rigter2022rambo}, we adapt the essemble-elite structure of the world model. To implement our distributional robust RL algorithm we seperate the transition model and the reward model. The detailed training loss for diffusion world model and conditional VAE are shown in the main text, which is for the transition model. For the reward model we train with a seperate MSE loss. The detailed hyperparameter of the world models are shown in Table \ref{tab:wm_hyperparameter}.
\begin{table*}[h]
\centering
\caption{Hyperparameters used for ensemble-CVAE world-model and robust policy training.}
\label{tab:wm_hyperparameter}
\renewcommand{\arraystretch}{1.15}
\begin{tabular}{@{}lll@{}}
\toprule
& \textbf{Hyperparameter} & \textbf{Value} \\
\midrule

\multirow[t]{15}{*}{\textbf{CVAE world model}}
& Ensemble size / elite size & $7 / 5$ \\
& Prior network & $(d_s+d_a, 200, 200, 2d_z)$ \\
& Posterior network & $(2d_s+d_a, 200, 200, 2d_z)$ \\
& Transition decoder & $(d_s+d_a+d_z, 200, 200, 2d_s)$ \\
& Reward network & $(d_s+d_a, 200, 200, 1)$ \\
& Latent dimension $(d_z)$ & 8 \\
& Learning rate & $1 \times 10^{-4}$ \\
& Batch size & 256 \\
& Maximum pretraining epochs & 1000 \\
\midrule
\multirow[t]{15}{*}{\textbf{Diffusion world model}}
& Ensemble size / elite size & $7 / 5$ \\
& Input condition & $(d_s + d_a)$ \\
& Denoising network & $(d_s + d_s + d_a, 256)$ \\
& Denoising residual MLP blocks & $2$ \\
& Time embedding & sinusoidal embedding, dimension $64$ \\
& Reward network & $(d_s+d_a, 256, 256, 1)$ \\
& Hidden dimension & 256 \\
& Number of residual blocks & 2 \\
& Diffusion training steps & 100 \\
& DDIM sampling steps & 5 \\
& Learning rate & $3 \times 10^{-4}$ \\
& Batch size & 2048 \\
& Maximum pretraining epochs & 1000 \\
\bottomrule
\end{tabular}
\end{table*}

%% file: policy_training_hyperparameter.tex
For policy optimization, we follow the standard Soft Actor-Critic (SAC) implementation provided in OfflineRLKit. We use a 50\% real-data ratio, such that each training batch contains equal proportions of transitions generated by the world model and transitions sampled from the offline dataset. We also employ automatic entropy-temperature tuning. Our primary modification is the addition of a robust policy evaluation step. Detailed hyperparameter settings are reported in Table~\ref{tab:rb_train_hyperparameter}. To improve computational efficiency, our implementation uses standard gradient updates rather than natural gradient updates during adversarial world-model optimization.
\begin{table*}[h]
\centering
\caption{Hyperparameters for adversarial world-model updates and policy optimization.}
\label{tab:rb_train_hyperparameter}
\renewcommand{\arraystretch}{1.15}

{\small
\setlength{\tabcolsep}{4pt}
\begin{tabular}{@{}llcc@{}}
\toprule
\textbf{Component}
& \textbf{Hyperparameter}
& \textbf{CVAE}
& \textbf{Diffusion} \\
\midrule

\multirow[t]{7}{*}{\textbf{Robust model update}}
& Adversarial learning rate
& $1 \times 10^{-7}$
& $1 \times 10^{-5}$ \\
& Model-fit learning rate
& $1 \times 10^{-6}$
& $1 \times 10^{-4}$ \\
& Inner updates per policy step
& \multicolumn{2}{c}{1} \\
& Model-fit batch size
& 2048
& 256 \\
\midrule

\multirow[t]{9}{*}{\textbf{Policy optimization}}
& Actor architecture
& \multicolumn{2}{c}{$(d_s,256,256,2d_a)$} \\
& Critic architecture
& \multicolumn{2}{c}{$2 \times (d_s+d_a,256,256,1)$} \\
& Actor learning rate
& \multicolumn{2}{c}{$1 \times 10^{-4}$} \\
& Critic learning rate
& \multicolumn{2}{c}{$3 \times 10^{-4}$} \\
& Entropy learning rate
& \multicolumn{2}{c}{$1 \times 10^{-4}$} \\
& Discount factor $\gamma$
& \multicolumn{2}{c}{0.99} \\
& Soft-update parameter $\tau$
& \multicolumn{2}{c}{$5 \times 10^{-3}$} \\
& Policy batch size
& \multicolumn{2}{c}{256} \\

& Real-data ratio
& \multicolumn{2}{c}{0.5} \\
\bottomrule
\end{tabular}
}
\end{table*}

%% file: hyperparameter_table.tex
There are two main hyperparameters to tune in GIRO: the rollout length and the budget scale. We show how we tune them below.

\textbf{Rollout Length}. We sample short-horizon rollouts from the world models,
following prior work \cite{sun2023model,rigter2022rambo}, and tune the rollout
length over $[1, 5]$.

\textbf{Budget Scale}. We set the uncertainty-set budget relative to the
training loss of the pretrained world model, and tune the scale over
$[0.95, 1.05]$.
\begin{table}[!htbph]
\centering
\caption{Rollout lengths and budget scales for D4RL tasks.}
\label{tab:d4rl_mujoco_rollout_lengths}
\renewcommand{\arraystretch}{1.15}
\begin{tabular}{@{}l|lcc@{}}
\toprule
\textbf{World Model}
& \textbf{Task Name}
& \textbf{Rollout Length}
& \textbf{Budget Scale} \\
\midrule

\multirow{9}{*}{CVAE Models}
& halfcheetah-medium         & 1 & 0.95 \\
& hopper-medium              & 5 & 0.95 \\
& walker2d-medium            & 5 & 0.95 \\
\cmidrule(l){2-4}
& halfcheetah-medium-replay  & 5 & 1.00 \\
& hopper-medium-replay       & 5 & 1.00 \\
& walker2d-medium-replay     & 5 & 1.00 \\
\cmidrule(l){2-4}
& halfcheetah-medium-expert  & 3 & 1.00 \\
& hopper-medium-expert       & 4 & 1.00 \\
& walker2d-medium-expert     & 5 & 0.98 \\

\midrule

\multirow{8}{*}{Diffusion Models}
& halfcheetah-medium         & 3 & 1.02 \\
& hopper-medium              & 5 & 0.95 \\
& walker2d-medium            & 5 & 0.95 \\
\cmidrule(l){2-4}
& halfcheetah-medium-replay  & 5 & 1.05 \\
& hopper-medium-replay       & 3 & 1.05 \\
& walker2d-medium-replay     & 3 & 1.02 \\
\cmidrule(l){2-4}
& halfcheetah-medium-expert  & 3 & 1.05 \\
& hopper-medium-expert        & \rev{3} & 0.98 \\
& walker2d-medium-expert     & 5 & 0.95 \\

\bottomrule
\end{tabular}
\end{table}

%% file: cvae_results.tex
\begin{table*}[t]
\centering
\caption{Normalized D4RL scores (mean $\pm$ population standard deviation
across three seeds). The lowest disturbed mean in each policy row is bolded.
Dist. Variance is the population variance of the eight disturbance means.}
\label{tab:d4rl_giro_robustness}
\resizebox{\textwidth}{!}{%
\begin{tabular}{llcccccccccc}
\toprule
Dataset & Policy & Nominal & State-IID & State-Static & Action-IID &
Action-Static & Mass $\times 0.95$ & Mass $\times 1.05$ &
Friction $\times 0.95$ & Friction $\times 1.05$ & Dist. Variance \\
\midrule
HC-M & Model-based SAC & $69.2 \pm 1.5$ & \worst{66.2 \pm 1.8} & $67.5 \pm 1.3$ & $68.3 \pm 1.8$ & $67.6 \pm 2.5$ & $70.4 \pm 1.7$ & $68.2 \pm 1.5$ & $68.7 \pm 2.0$ & $69.6 \pm 1.7$ & $1.46$ \\
 & CQL & $49.2 \pm 0.3$ & $48.7 \pm 0.1$ & $48.5 \pm 0.1$ & $48.5 \pm 0.2$ & $48.4 \pm 0.0$ & $51.0 \pm 0.1$ & \worst{47.7 \pm 0.2} & $49.5 \pm 0.1$ & $49.5 \pm 0.1$ & $0.91$ \\
 & MOPO & $69.3 \pm 6.9$ & $71.7 \pm 5.3$ & $73.2 \pm 4.1$ & $72.9 \pm 2.1$ & $70.7 \pm 4.6$ & $73.2 \pm 0.6$ & \worst{69.9 \pm 5.6} & $70.9 \pm 5.8$ & $76.2 \pm 1.7$ & $3.47$ \\
 & IQL & $47.5 \pm 0.3$ & $47.0 \pm 0.3$ & $46.7 \pm 0.1$ & $46.6 \pm 0.3$ & $46.5 \pm 0.4$ & $48.3 \pm 0.6$ & \worst{46.3 \pm 0.4} & $47.3 \pm 0.5$ & $47.5 \pm 0.5$ & $0.37$ \\
 & RAMBO & $78.4 \pm 0.7$ & $76.6 \pm 0.6$ & $76.9 \pm 0.6$ & $76.7 \pm 2.0$ & \worst{76.2 \pm 0.8} & $78.7 \pm 0.4$ & $77.4 \pm 0.4$ & $76.4 \pm 1.9$ & $78.3 \pm 0.2$ & $0.73$ \\
 & Mobile & $73.4 \pm 2.9$ & \worst{70.7 \pm 5.3} & $74.2 \pm 2.0$ & $71.9 \pm 3.8$ & $73.7 \pm 2.4$ & $75.7 \pm 2.2$ & $73.5 \pm 1.6$ & $75.5 \pm 0.5$ & $75.1 \pm 2.3$ & $2.69$ \\
 & \textbf{GIRO } (VAE)& $66.2 \pm 2.2$ & $65.0 \pm 1.6$ & \worst{64.6 \pm 1.3} & $65.7 \pm 2.0$ & $65.0 \pm 1.7$ & $66.7 \pm 2.3$ & $65.6 \pm 2.2$ & $66.1 \pm 2.2$ & $66.5 \pm 2.2$ & $0.51$ \\
 & \textbf{GIRO } (Diffusion)& $70.7 \pm 0.2$ & \worst{68.3 \pm 0.3} & $68.6 \pm 0.6$ & $69.7 \pm 0.2$ & $69.8 \pm 0.4$ & $71.2 \pm 0.3$ & $69.8 \pm 0.4$ & $70.4 \pm 0.2$ & $71.0 \pm 0.1$ & $0.93$ \\
\addlinespace
HC-MR & Model-based SAC & $58.7 \pm 11.2$ & \worst{32.8 \pm 12.1} & $50.9 \pm 4.6$ & $52.4 \pm 14.3$ & $55.3 \pm 9.6$ & $53.6 \pm 17.2$ & $61.9 \pm 5.3$ & $58.5 \pm 11.3$ & $57.0 \pm 9.4$ & $67.95$ \\
 & CQL & $47.2 \pm 0.4$ & $42.3 \pm 0.1$ & \worst{42.0 \pm 0.4} & $46.3 \pm 0.4$ & $45.9 \pm 0.3$ & $47.8 \pm 0.6$ & $46.2 \pm 0.3$ & $47.3 \pm 0.4$ & $47.4 \pm 0.4$ & $4.42$ \\
 & MOPO & $73.1 \pm 3.6$ & \worst{55.5 \pm 1.2} & $59.4 \pm 1.4$ & $71.7 \pm 3.4$ & $72.1 \pm 3.3$ & $74.3 \pm 3.4$ & $71.9 \pm 3.8$ & $73.1 \pm 3.9$ & $72.7 \pm 3.3$ & $45.01$ \\
 & IQL & $43.6 \pm 0.5$ & $40.3 \pm 0.8$ & \worst{39.5 \pm 2.1} & $43.0 \pm 1.0$ & $43.1 \pm 0.8$ & $43.3 \pm 0.5$ & $44.1 \pm 0.1$ & $44.7 \pm 0.4$ & $44.0 \pm 0.8$ & $3.02$ \\
 & RAMBO & $70.4 \pm 1.9$ & \worst{60.0 \pm 0.4} & $62.8 \pm 0.6$ & $69.4 \pm 1.3$ & $69.1 \pm 0.8$ & $70.3 \pm 2.5$ & $69.6 \pm 1.2$ & $70.4 \pm 1.6$ & $69.5 \pm 1.8$ & $13.57$ \\
 & Mobile & $72.7 \pm 3.4$ & \worst{56.3 \pm 1.4} & $58.7 \pm 1.6$ & $71.0 \pm 3.7$ & $71.1 \pm 3.4$ & $73.5 \pm 2.8$ & $70.4 \pm 3.5$ & $72.5 \pm 3.0$ & $71.7 \pm 2.9$ & $38.99$ \\
 & \textbf{GIRO } (VAE)& $56.9 \pm 1.3$ & \worst{47.1 \pm 1.1} & $49.2 \pm 1.3$ & $56.8 \pm 1.2$ & $57.1 \pm 1.6$ & $57.6 \pm 1.2$ & $56.5 \pm 1.2$ & $56.7 \pm 1.3$ & $57.1 \pm 1.1$ & $14.94$ \\
 & \textbf{GIRO } (Diffusion)& $64.4 \pm 0.9$ & \worst{55.5 \pm 0.2} & $56.0 \pm 1.1$ & $64.6 \pm 1.2$ & $64.7 \pm 1.2$ & $65.9 \pm 1.5$ & $63.8 \pm 0.7$ & $65.2 \pm 1.5$ & $65.4 \pm 1.4$ & $16.16$ \\
\addlinespace
HC-ME & Model-based SAC & $86.3 \pm 1.7$ & \worst{62.9 \pm 7.0} & $73.4 \pm 5.4$ & $78.8 \pm 3.7$ & $84.6 \pm 5.7$ & $85.3 \pm 1.7$ & $92.9 \pm 4.1$ & $92.3 \pm 3.0$ & $89.8 \pm 5.9$ & $94.10$ \\
 & CQL & $91.8 \pm 1.1$ & \worst{68.0 \pm 4.4} & $78.8 \pm 0.2$ & $84.8 \pm 3.5$ & $83.7 \pm 6.5$ & $90.1 \pm 4.5$ & $89.7 \pm 2.7$ & $90.3 \pm 2.1$ & $91.8 \pm 1.4$ & $56.43$ \\
 & MOPO & $83.3 \pm 8.3$ & \worst{45.8 \pm 5.1} & $74.8 \pm 6.5$ & $65.9 \pm 6.8$ & $67.7 \pm 13.1$ & $72.5 \pm 14.5$ & $71.6 \pm 14.1$ & $76.4 \pm 12.8$ & $73.2 \pm 7.9$ & $83.69$ \\
 & IQL & $88.3 \pm 2.1$ & \worst{65.9 \pm 1.4} & $73.3 \pm 2.2$ & $75.6 \pm 1.3$ & $80.7 \pm 1.2$ & $88.8 \pm 1.6$ & $87.9 \pm 1.2$ & $90.9 \pm 1.4$ & $91.2 \pm 1.2$ & $77.64$ \\
 & RAMBO & $97.1 \pm 3.5$ & \worst{68.8 \pm 6.9} & $83.1 \pm 8.3$ & $90.9 \pm 6.8$ & $95.0 \pm 3.1$ & $95.4 \pm 6.1$ & $97.0 \pm 7.1$ & $96.8 \pm 6.5$ & $96.0 \pm 3.9$ & $85.40$ \\
 & Mobile & $100.5 \pm 1.6$ & \worst{62.8 \pm 6.1} & $81.2 \pm 3.9$ & $95.8 \pm 1.8$ & $95.5 \pm 4.0$ & $99.7 \pm 0.6$ & $101.6 \pm 1.3$ & $100.9 \pm 1.7$ & $98.4 \pm 1.3$ & $158.32$ \\
 & \textbf{GIRO } (VAE)& $86.4 \pm 5.4$ & \worst{68.8 \pm 4.4} & $73.2 \pm 3.9$ & $81.8 \pm 0.7$ & $84.3 \pm 3.1$ & $73.7 \pm 8.7$ & $89.9 \pm 1.8$ & $89.6 \pm 2.7$ & $88.4 \pm 5.0$ & $60.34$ \\
 & \textbf{GIRO } (Diffusion)& $96.2 \pm 1.6$ & \worst{70.8 \pm 3.6} & $87.5 \pm 0.3$ & $88.4 \pm 2.2$ & $91.3 \pm 5.0$ & $96.7 \pm 4.0$ & $93.0 \pm 7.6$ & $95.8 \pm 1.2$ & $96.8 \pm 3.3$ & $64.11$ \\
\addlinespace
Hopper-M & Model-based SAC & $66.3 \pm 46.3$ & $43.9 \pm 31.0$ & $61.1 \pm 42.6$ & \worst{40.4 \pm 29.5} & $51.2 \pm 36.6$ & $68.5 \pm 47.9$ & $57.8 \pm 40.4$ & $55.7 \pm 41.3$ & $56.9 \pm 40.2$ & $72.51$ \\
 & CQL & $58.6 \pm 1.6$ & $58.9 \pm 1.2$ & $62.0 \pm 4.1$ & \worst{48.3 \pm 0.9} & $52.9 \pm 1.0$ & $68.4 \pm 3.9$ & $55.9 \pm 2.0$ & $59.1 \pm 2.6$ & $49.3 \pm 1.2$ & $39.44$ \\
 & MOPO & $63.0 \pm 37.1$ & $41.2 \pm 17.9$ & $50.1 \pm 24.9$ & \worst{30.9 \pm 11.7} & $51.2 \pm 26.6$ & $71.9 \pm 43.1$ & $39.4 \pm 21.0$ & $46.0 \pm 24.9$ & $64.3 \pm 38.1$ & $156.55$ \\
 & IQL & $70.5 \pm 1.6$ & $69.8 \pm 6.4$ & $68.3 \pm 3.6$ & \worst{57.1 \pm 3.8} & $60.6 \pm 5.2$ & $84.8 \pm 5.2$ & $60.5 \pm 6.6$ & $72.4 \pm 3.0$ & $57.3 \pm 4.3$ & $78.60$ \\
 & RAMBO & $69.6 \pm 38.3$ & \worst{53.2 \pm 17.7} & $68.7 \pm 18.8$ & $66.7 \pm 2.9$ & $69.4 \pm 18.5$ & $75.8 \pm 42.1$ & $70.0 \pm 27.9$ & $66.7 \pm 32.9$ & $70.2 \pm 38.2$ & $36.56$ \\
 & Mobile & $103.6 \pm 0.6$ & $93.4 \pm 12.6$ & $92.2 \pm 10.2$ & $86.6 \pm 16.5$ & $88.6 \pm 6.4$ & $104.1 \pm 0.8$ & $101.2 \pm 4.2$ & \worst{82.4 \pm 29.0} & $105.8 \pm 0.6$ & $64.08$ \\
 & \textbf{GIRO } (VAE)& $99.7 \pm 1.4$ & $100.3 \pm 1.4$ & $99.5 \pm 1.4$ & $100.5 \pm 2.0$ & $99.7 \pm 1.8$ & $99.5 \pm 1.4$ & $99.9 \pm 1.6$ & $100.3 \pm 2.2$ & \worst{97.9 \pm 1.4} & $0.59$ \\
 & \textbf{GIRO }(Diffusion) & $106.1 \pm 0.6$ & $100.0 \pm 5.9$ & \worst{90.2 \pm 9.1} & $104.0 \pm 0.7$ & $96.0 \pm 1.3$ & $107.1 \pm 0.4$ & $105.2 \pm 0.7$ & $104.4 \pm 0.8$ & $108.1 \pm 0.2$ & $32.79$ \\
\addlinespace
Hopper-MR & Model-based SAC & $37.0 \pm 1.7$ & $45.7 \pm 2.3$ & $58.0 \pm 2.2$ & $55.7 \pm 1.5$ & $44.0 \pm 1.6$ & $37.9 \pm 2.1$ & $44.4 \pm 5.9$ & $47.8 \pm 9.3$ & \worst{35.9 \pm 2.5} & $51.85$ \\
 & CQL & $96.9 \pm 4.9$ & $87.1 \pm 4.8$ & $75.6 \pm 3.6$ & $82.2 \pm 6.3$ & $83.8 \pm 8.2$ & $98.3 \pm 1.1$ & $91.9 \pm 6.6$ & $91.7 \pm 3.1$ & \worst{70.0 \pm 28.1} & $74.52$ \\
 & MOPO & $88.5 \pm 22.1$ & $87.4 \pm 12.0$ & $92.5 \pm 7.3$ & \worst{83.5 \pm 19.2} & $86.8 \pm 10.6$ & $94.8 \pm 13.7$ & $102.9 \pm 1.4$ & $103.8 \pm 0.7$ & $101.2 \pm 6.5$ & $54.28$ \\
 & IQL & $94.3 \pm 8.7$ & $86.1 \pm 9.5$ & \worst{65.9 \pm 9.7} & $77.9 \pm 15.2$ & $81.0 \pm 6.2$ & $98.0 \pm 3.1$ & $83.6 \pm 17.3$ & $94.3 \pm 7.7$ & $78.3 \pm 14.0$ & $88.00$ \\
 & RAMBO & $89.5 \pm 17.6$ & $79.1 \pm 16.9$ & $85.4 \pm 10.8$ & \worst{73.4 \pm 20.8} & $77.7 \pm 16.2$ & $90.7 \pm 16.8$ & $83.9 \pm 25.3$ & $84.5 \pm 23.7$ & $90.9 \pm 17.3$ & $33.06$ \\
 & Mobile & $104.8 \pm 1.4$ & $96.5 \pm 6.6$ & \worst{80.1 \pm 13.5} & $81.8 \pm 27.4$ & $82.5 \pm 9.9$ & $105.2 \pm 1.2$ & $96.8 \pm 11.3$ & $95.2 \pm 12.2$ & $104.4 \pm 3.0$ & $88.87$ \\
 & \textbf{GIRO } (VAE)& $98.4 \pm 2.0$ & $99.8 \pm 1.7$ & $97.5 \pm 1.6$ & $98.6 \pm 2.0$ & \worst{95.9 \pm 0.8} & $98.4 \pm 2.0$ & $98.5 \pm 2.0$ & $97.9 \pm 2.1$ & $99.9 \pm 1.8$ & $1.38$ \\
 & \textbf{GIRO } (Diffusion)& $104.8 \pm 1.3$ & $100.8 \pm 2.3$ & \worst{91.1 \pm 7.5} & $99.9 \pm 2.1$ & $91.2 \pm 0.3$ & $105.3 \pm 1.7$ & $103.8 \pm 1.0$ & $103.5 \pm 1.2$ & $105.9 \pm 1.3$ & $30.83$ \\
\addlinespace
Hopper-ME & Model-based SAC & $90.0 \pm 24.6$ & $69.6 \pm 8.8$ & $84.7 \pm 11.4$ & $65.6 \pm 15.3$ & $75.7 \pm 11.9$ & $79.6 \pm 22.1$ & \worst{63.4 \pm 14.4} & $76.6 \pm 23.9$ & $82.4 \pm 18.6$ & $52.85$ \\
 & CQL & $108.5 \pm 1.7$ & $90.9 \pm 6.4$ & \worst{75.8 \pm 2.0} & $90.3 \pm 4.2$ & $86.9 \pm 1.8$ & $106.8 \pm 3.8$ & $100.5 \pm 5.9$ & $105.6 \pm 4.1$ & $102.2 \pm 7.5$ & $101.12$ \\
 & MOPO & $75.0 \pm 51.0$ & $73.6 \pm 39.3$ & $69.8 \pm 24.5$ & $68.7 \pm 45.8$ & \worst{63.9 \pm 42.1} & $78.7 \pm 47.3$ & $74.3 \pm 50.6$ & $74.6 \pm 49.7$ & $86.8 \pm 36.0$ & $42.13$ \\
 & IQL & $103.7 \pm 9.6$ & $67.3 \pm 7.9$ & \worst{56.8 \pm 10.9} & $58.2 \pm 3.7$ & $65.8 \pm 12.4$ & $87.7 \pm 18.8$ & $84.2 \pm 11.0$ & $89.7 \pm 11.3$ & $95.6 \pm 16.1$ & $205.16$ \\
 & RAMBO & $102.7 \pm 3.1$ & $101.3 \pm 2.1$ & $98.1 \pm 2.5$ & $96.8 \pm 7.2$ & \worst{96.2 \pm 4.9} & $102.9 \pm 3.0$ & $102.1 \pm 3.0$ & $101.3 \pm 2.0$ & $104.4 \pm 4.2$ & $7.90$ \\
 & Mobile & $112.4 \pm 0.2$ & $106.1 \pm 8.0$ & \worst{78.7 \pm 4.4} & $106.6 \pm 4.2$ & $95.2 \pm 2.2$ & $111.7 \pm 1.6$ & $111.7 \pm 0.4$ & $110.6 \pm 0.4$ & $112.8 \pm 2.0$ & $120.68$ \\
 & \textbf{GIRO } (VAE)& $91.5 \pm 8.4$ & $87.0 \pm 3.3$ & $87.7 \pm 4.5$ & $81.6 \pm 13.7$ & \worst{78.3 \pm 4.6} & $97.4 \pm 10.0$ & $82.4 \pm 14.4$ & $84.7 \pm 15.7$ & $87.4 \pm 13.2$ & $28.64$ \\
 & \rev{\textbf{GIRO} (Diffusion)}
& \rev{$104.4 \pm 3.5$}
& \rev{$71.2 \pm 5.4$}
& \rev{\worst{70.7 \pm 6.4}}
& \rev{$71.7 \pm 2.4$}
& \rev{$77.0 \pm 5.2$}
& \rev{$88.1 \pm 17.5$}
& \rev{$90.6 \pm 8.3$}
& \rev{$95.9 \pm 6.4$}
& \rev{$78.1 \pm 17.9$}
& \rev{$84.49$} \\
\addlinespace
Walker2d-M & Model-based SAC & $87.0 \pm 18.1$ & $76.4 \pm 8.9$ & $78.3 \pm 15.8$ & $73.9 \pm 9.7$ & \worst{68.8 \pm 9.8} & $85.9 \pm 20.9$ & $71.4 \pm 10.7$ & $73.8 \pm 33.5$ & $76.9 \pm 21.4$ & $23.20$ \\
 & CQL & $83.8 \pm 0.5$ & $83.1 \pm 0.8$ & $83.3 \pm 0.6$ & $84.1 \pm 0.7$ & \worst{82.0 \pm 1.1} & $83.3 \pm 0.4$ & $84.7 \pm 0.9$ & $83.1 \pm 0.4$ & $83.8 \pm 0.8$ & $0.56$ \\
 & MOPO & $85.0 \pm 2.9$ & $85.6 \pm 2.0$ & $86.3 \pm 2.2$ & $85.9 \pm 3.2$ & $83.3 \pm 1.7$ & \worst{82.5 \pm 2.3} & $87.7 \pm 2.4$ & $84.7 \pm 2.9$ & $87.7 \pm 2.8$ & $3.17$ \\
 & IQL & $80.2 \pm 2.2$ & $83.1 \pm 1.6$ & \worst{74.5 \pm 8.5} & $79.8 \pm 2.0$ & $80.8 \pm 1.2$ & $81.8 \pm 1.1$ & $82.1 \pm 0.9$ & $80.8 \pm 3.4$ & $80.3 \pm 0.9$ & $5.84$ \\
 & RAMBO & $86.7 \pm 0.7$ & $86.8 \pm 0.9$ & $87.1 \pm 0.1$ & $86.7 \pm 0.6$ & $86.5 \pm 0.5$ & \worst{86.3 \pm 1.2} & $87.2 \pm 0.5$ & $86.4 \pm 1.7$ & $86.7 \pm 0.4$ & $0.08$ \\
 & Mobile & $87.8 \pm 2.6$ & $87.5 \pm 3.4$ & $84.4 \pm 8.5$ & $82.8 \pm 6.8$ & \worst{75.5 \pm 8.0} & $88.7 \pm 3.0$ & $80.9 \pm 12.7$ & $89.8 \pm 2.3$ & $89.1 \pm 3.1$ & $21.67$ \\
 & \textbf{GIRO } (VAE)& $84.1 \pm 0.8$ & $84.6 \pm 1.0$ & $84.7 \pm 1.2$ & $84.4 \pm 0.9$ & $84.6 \pm 0.8$ & $83.9 \pm 1.4$ & $85.1 \pm 0.9$ & \worst{83.9 \pm 0.6} & $84.2 \pm 0.7$ & $0.15$ \\
 & \textbf{GIRO }(Diffusion) & $89.7 \pm 17.7$ & $82.4 \pm 19.6$ & $89.9 \pm 11.7$ & \worst{75.9 \pm 19.3} & $76.9 \pm 9.9$ & $85.5 \pm 20.7$ & $87.4 \pm 10.4$ & $85.7 \pm 15.9$ & $84.6 \pm 22.3$ & $21.09$ \\
\addlinespace
Walker2d-MR & Model-based SAC & $83.2 \pm 3.2$ & $81.8 \pm 2.3$ & $81.2 \pm 3.6$ & \worst{79.2 \pm 5.6} & $81.8 \pm 6.6$ & $85.8 \pm 5.3$ & $85.5 \pm 3.7$ & $81.2 \pm 6.4$ & $84.3 \pm 5.2$ & $4.84$ \\
 & CQL & $75.8 \pm 15.9$ & $83.6 \pm 4.1$ & \worst{63.4 \pm 18.7} & $68.6 \pm 18.8$ & $70.6 \pm 17.7$ & $80.2 \pm 7.9$ & $66.7 \pm 22.3$ & $77.9 \pm 5.8$ & $74.0 \pm 18.8$ & $43.16$ \\
 & MOPO & $81.1 \pm 10.2$ & $82.9 \pm 7.9$ & \worst{73.5 \pm 16.0} & $80.5 \pm 10.7$ & $82.6 \pm 8.4$ & $81.3 \pm 9.4$ & $75.4 \pm 15.4$ & $81.0 \pm 9.2$ & $84.5 \pm 9.3$ & $12.76$ \\
 & IQL & $83.1 \pm 6.5$ & $69.9 \pm 9.6$ & \worst{65.7 \pm 6.9} & $70.2 \pm 8.3$ & $73.1 \pm 5.0$ & $73.8 \pm 9.4$ & $73.8 \pm 7.2$ & $76.2 \pm 12.6$ & $77.0 \pm 8.2$ & $11.97$ \\
 & RAMBO & $70.5 \pm 9.6$ & $76.8 \pm 2.4$ & $77.5 \pm 2.5$ & $72.8 \pm 6.8$ & $72.8 \pm 7.6$ & $74.2 \pm 6.0$ & \worst{72.3 \pm 8.4} & $74.1 \pm 6.5$ & $73.2 \pm 6.3$ & $3.21$ \\
 & Mobile & $90.0 \pm 1.4$ & $90.2 \pm 1.2$ & \worst{87.8 \pm 0.7} & $89.6 \pm 1.2$ & $89.1 \pm 1.1$ & $89.5 \pm 2.0$ & $89.7 \pm 0.7$ & $89.9 \pm 1.6$ & $89.2 \pm 1.4$ & $0.46$ \\
 & \textbf{GIRO } (VAE)& $83.0 \pm 4.6$ & $84.4 \pm 5.0$ & $86.2 \pm 3.9$ & $84.0 \pm 3.2$ & $79.7 \pm 7.8$ & $85.6 \pm 1.6$ & $82.8 \pm 6.4$ & \worst{79.1 \pm 8.6} & $89.3 \pm 0.8$ & $9.88$ \\
 & \textbf{GIRO} (Diffusion) & $93.0 \pm 3.3$ & $90.2 \pm 6.9$ & $93.2 \pm 1.5$ & $91.6 \pm 5.2$ & $92.5 \pm 3.2$ & $91.8 \pm 5.0$ & \worst{89.7 \pm 6.3} & $94.1 \pm 1.7$ & $94.1 \pm 1.0$ & $2.38$ \\
\addlinespace
Walker2d-ME & Model-based SAC & $98.0 \pm 18.5$ & \worst{97.4 \pm 13.9} & $98.0 \pm 12.5$ & $100.3 \pm 11.7$ & $100.0 \pm 11.6$ & $109.9 \pm 2.4$ & $111.0 \pm 4.0$ & $102.9 \pm 8.1$ & $106.4 \pm 9.3$ & $24.35$ \\
 & CQL & $109.6 \pm 0.2$ & $108.7 \pm 0.3$ & $108.5 \pm 0.5$ & $108.8 \pm 0.3$ & \worst{108.1 \pm 1.4} & $109.4 \pm 1.0$ & $108.8 \pm 0.8$ & $109.1 \pm 0.0$ & $109.5 \pm 0.5$ & $0.19$ \\
 & MOPO & $109.9 \pm 2.8$ & $111.6 \pm 2.1$ & $109.6 \pm 1.2$ & $111.9 \pm 2.1$ & $106.1 \pm 2.6$ & \worst{106.1 \pm 5.5} & $112.9 \pm 2.2$ & $111.2 \pm 2.1$ & $111.2 \pm 1.9$ & $5.94$ \\
 & IQL & $109.3 \pm 0.7$ & $105.8 \pm 4.1$ & $105.6 \pm 3.2$ & $108.2 \pm 1.4$ & \worst{102.9 \pm 2.1} & $107.6 \pm 2.5$ & $109.0 \pm 0.2$ & $107.5 \pm 2.1$ & $108.4 \pm 3.7$ & $3.46$ \\
 & RAMBO & $69.3 \pm 45.1$ & $75.8 \pm 38.5$ & $72.3 \pm 38.2$ & $68.6 \pm 38.4$ & $71.2 \pm 42.7$ & $77.1 \pm 46.7$ & \worst{62.5 \pm 37.0} & $71.9 \pm 39.7$ & $68.5 \pm 44.6$ & $18.54$ \\
 & Mobile & $114.8 \pm 2.3$ & $114.2 \pm 2.2$ & $113.9 \pm 1.9$ & $113.7 \pm 2.2$ & \worst{112.8 \pm 2.5} & $114.2 \pm 2.6$ & $113.5 \pm 2.0$ & $114.6 \pm 1.9$ & $114.7 \pm 2.7$ & $0.33$ \\
 & \textbf{GIRO} (VAE) & $110.9 \pm 2.7$ & \worst{98.7 \pm 16.1} & $101.4 \pm 11.0$ & $108.3 \pm 2.4$ & $101.8 \pm 8.8$ & $110.5 \pm 2.9$ & $110.4 \pm 2.0$ & $109.3 \pm 2.4$ & $110.9 \pm 3.0$ & $21.34$ \\
 & \textbf{GIRO} (Diffusion) & $105.1 \pm 3.7$ & $103.7 \pm 3.5$ & \worst{94.5 \pm 14.6} & $99.9 \pm 3.6$ & $96.9 \pm 14.4$ & $109.3 \pm 7.0$ & $98.3 \pm 15.0$ & $98.8 \pm 11.2$ & $100.9 \pm 9.7$ & $18.07$ \\
\bottomrule
\end{tabular}%
}

\end{table*}

%% file: diffusion_results.tex
\begin{table}[h]
\centering
\caption{Aggregate robustness across nine D4RL tasks.
Worst-Case Sum is the sum of the lowest disturbed mean for each task;
Variance Sum is the sum of the reported task-level disturbance variances.}
\label{tab:d4rl_nine_task_aggregate_robustness}
\begin{tabular}{lcc}
\toprule
Policy & Worst-Case Sum $\uparrow$ & Variance Sum $\downarrow$ \\
\midrule
Model-based SAC & $547.0$ & $393.11$ \\
CQL & $605.4$ & $320.75$ \\
MOPO & $611.6$ & $407.00$ \\
IQL & $574.6$ & $474.06$ \\
RAMBO & $648.9$ & $199.05$ \\
\textbf{GIRO} (VAE) & $\mathbf{714.2}$ & $\mathbf{137.77}$ \\
Mobile & $707.1$ & $496.09$ \\
\rev{\textbf{GIRO} (Diffusion)} & \rev{$706.7$} & \rev{$270.85$} \\
\bottomrule
\end{tabular}
\end{table}

%% file: large_disturbance.tex
\begin{table*}[t]
\centering
\renewcommand{\worst}[1]{\underline{#1}}
\caption{Body-mass and friction robustness on D4RL locomotion (normalized score, mean $\pm$ std over three seeds, two for MOPO on Walker2d-MR; 20 episodes per condition). FT: fine-tuned for 200k steps with one setting for all datasets; RAMBO and Mobile change only their robustness hyperparameters. Bold: best mean per dataset and column; \worst{underlined}: each algorithm's worst disturbance, repeated in the Worst column.}

\label{tab:mass_friction_robustness}
\resizebox{\textwidth}{!}{%
\begin{tabular}{llccccccccccccc|c}
\toprule
 & & & \multicolumn{6}{c}{Body mass scale} & \multicolumn{6}{c|}{Friction scale} & \\
\cmidrule(lr){4-9} \cmidrule(lr){10-15}
Dataset & Policy & Nominal & $\times0.8$ & $\times0.9$ & $\times0.95$ & $\times1.05$ & $\times1.1$ & $\times1.2$ & $\times0.8$ & $\times0.9$ & $\times0.95$ & $\times1.05$ & $\times1.1$ & $\times1.2$ & Worst \\
\midrule
HC-M & Model-based SAC & 69.2 $\pm$ 1.5 & 70.9 $\pm$ 0.6 & 69.6 $\pm$ 2.4 & 70.4 $\pm$ 1.7 & 68.2 $\pm$ 1.5 & 67.5 $\pm$ 1.2 & \worst{64.6 $\pm$ 0.3} & 68.7 $\pm$ 1.6 & 69.0 $\pm$ 1.6 & 68.7 $\pm$ 2.0 & 69.6 $\pm$ 1.7 & 69.8 $\pm$ 1.7 & 69.7 $\pm$ 2.1 & 64.6 \\
 & CQL & 49.2 $\pm$ 0.3 & 52.0 $\pm$ 0.2 & 51.5 $\pm$ 0.0 & 51.0 $\pm$ 0.1 & 47.7 $\pm$ 0.2 & 45.4 $\pm$ 0.3 & \worst{41.1 $\pm$ 0.3} & 49.0 $\pm$ 0.4 & 49.2 $\pm$ 0.2 & 49.5 $\pm$ 0.1 & 49.5 $\pm$ 0.1 & 49.8 $\pm$ 0.2 & 49.9 $\pm$ 0.2 & 41.1 \\
 & MOPO & 69.3 $\pm$ 6.9 & 65.7 $\pm$ 9.5 & 72.9 $\pm$ 4.6 & 73.2 $\pm$ 0.6 & 69.9 $\pm$ 5.6 & 71.4 $\pm$ 2.5 & 67.0 $\pm$ 6.2 & 76.2 $\pm$ 1.9 & 71.1 $\pm$ 4.2 & 70.9 $\pm$ 5.8 & 76.2 $\pm$ 1.7 & 72.0 $\pm$ 2.8 & \worst{64.5 $\pm$ 7.3} & 64.5 \\
 & IQL & 47.5 $\pm$ 0.3 & 48.8 $\pm$ 0.8 & 48.9 $\pm$ 0.5 & 48.3 $\pm$ 0.6 & 46.3 $\pm$ 0.4 & 44.7 $\pm$ 0.1 & \worst{41.9 $\pm$ 0.2} & 47.2 $\pm$ 0.5 & 47.2 $\pm$ 0.3 & 47.3 $\pm$ 0.4 & 47.5 $\pm$ 0.5 & 47.6 $\pm$ 0.4 & 47.8 $\pm$ 0.5 & 41.9 \\
 & RAMBO & 78.4 $\pm$ 0.7 & 76.3 $\pm$ 1.1 & \textbf{79.4 $\pm$ 1.0} & 78.7 $\pm$ 0.4 & \textbf{77.4 $\pm$ 0.4} & \textbf{76.0 $\pm$ 0.5} & \worst{\textbf{73.3 $\pm$ 0.9}} & 76.7 $\pm$ 0.8 & 77.9 $\pm$ 0.4 & 76.4 $\pm$ 1.9 & \textbf{78.3 $\pm$ 0.2} & 78.1 $\pm$ 0.6 & \textbf{78.6 $\pm$ 0.3} & \textbf{73.3} \\
 & RAMBO (FT) & \textbf{78.5 $\pm$ 0.8} & \textbf{78.4 $\pm$ 3.0} & 78.6 $\pm$ 1.1 & \textbf{79.3 $\pm$ 0.5} & 77.2 $\pm$ 0.6 & 75.9 $\pm$ 0.4 & \worst{72.4 $\pm$ 0.4} & \textbf{77.6 $\pm$ 0.7} & \textbf{78.0 $\pm$ 0.5} & \textbf{77.4 $\pm$ 1.6} & 78.1 $\pm$ 0.7 & \textbf{79.1 $\pm$ 0.6} & 77.1 $\pm$ 2.0 & 72.4 \\
 & Mobile & 73.4 $\pm$ 2.9 & 72.4 $\pm$ 3.4 & 74.9 $\pm$ 2.2 & 75.7 $\pm$ 2.2 & 73.5 $\pm$ 1.6 & 73.8 $\pm$ 0.7 & \worst{71.9 $\pm$ 0.5} & 75.7 $\pm$ 0.6 & 74.2 $\pm$ 3.1 & 75.5 $\pm$ 0.5 & 75.1 $\pm$ 2.3 & 72.9 $\pm$ 2.7 & 73.2 $\pm$ 5.2 & 71.9 \\
 & Mobile (FT) & 74.2 $\pm$ 1.4 & 77.2 $\pm$ 1.6 & 77.8 $\pm$ 0.6 & 74.8 $\pm$ 1.6 & 74.3 $\pm$ 0.8 & 73.5 $\pm$ 1.2 & \worst{70.1 $\pm$ 0.7} & 74.2 $\pm$ 1.4 & 74.7 $\pm$ 1.2 & 73.6 $\pm$ 1.7 & 75.5 $\pm$ 0.8 & 74.7 $\pm$ 0.8 & 74.1 $\pm$ 2.2 & 70.1 \\
 & \textbf{GIRO} (VAE) & 66.2 $\pm$ 2.2 & 65.1 $\pm$ 1.3 & 66.6 $\pm$ 2.5 & 66.7 $\pm$ 2.2 & 65.6 $\pm$ 2.2 & 64.7 $\pm$ 2.2 & \worst{62.9 $\pm$ 2.2} & 65.5 $\pm$ 2.1 & 65.9 $\pm$ 2.2 & 66.1 $\pm$ 2.2 & 66.5 $\pm$ 2.2 & 66.7 $\pm$ 2.3 & 67.2 $\pm$ 2.2 & 62.9 \\
 & \textbf{GIRO} (VAE, FT) & 66.6 $\pm$ 2.6 & 68.2 $\pm$ 3.1 & 67.8 $\pm$ 2.3 & 67.1 $\pm$ 2.5 & 66.0 $\pm$ 2.5 & 65.0 $\pm$ 2.6 & \worst{62.8 $\pm$ 2.4} & 65.6 $\pm$ 2.2 & 66.1 $\pm$ 2.4 & 66.5 $\pm$ 2.5 & 67.0 $\pm$ 2.7 & 67.0 $\pm$ 2.6 & 67.6 $\pm$ 2.6 & 62.8 \\
\midrule
HC-MR & Model-based SAC & 58.7 $\pm$ 11.2 & 55.0 $\pm$ 9.2 & 55.8 $\pm$ 11.3 & \worst{53.6 $\pm$ 17.2} & 61.9 $\pm$ 5.3 & 62.3 $\pm$ 3.9 & 59.5 $\pm$ 3.5 & 59.2 $\pm$ 10.3 & 58.5 $\pm$ 11.4 & 58.5 $\pm$ 11.3 & 57.0 $\pm$ 9.4 & 59.5 $\pm$ 9.8 & 55.4 $\pm$ 13.0 & 53.6 \\
 & CQL & 47.2 $\pm$ 0.4 & 48.4 $\pm$ 0.5 & 46.7 $\pm$ 0.6 & 47.8 $\pm$ 0.6 & 46.2 $\pm$ 0.3 & 44.1 $\pm$ 0.5 & \worst{39.1 $\pm$ 0.6} & 47.0 $\pm$ 0.4 & 47.4 $\pm$ 0.4 & 47.3 $\pm$ 0.4 & 47.4 $\pm$ 0.4 & 47.4 $\pm$ 0.3 & 47.0 $\pm$ 0.9 & 39.1 \\
 & MOPO & 73.1 $\pm$ 3.6 & 71.4 $\pm$ 2.5 & \textbf{75.9 $\pm$ 2.7} & 74.3 $\pm$ 3.4 & 71.9 $\pm$ 3.8 & \textbf{70.4 $\pm$ 3.7} & \worst{\textbf{67.2 $\pm$ 3.2}} & 72.6 $\pm$ 4.3 & 72.9 $\pm$ 4.0 & \textbf{73.1 $\pm$ 3.9} & 72.7 $\pm$ 3.3 & 73.3 $\pm$ 3.8 & \textbf{73.7 $\pm$ 3.4} & \textbf{67.2} \\
 & IQL & 43.6 $\pm$ 0.5 & \worst{37.5 $\pm$ 2.1} & 40.7 $\pm$ 2.8 & 43.3 $\pm$ 0.4 & 44.1 $\pm$ 0.1 & 42.4 $\pm$ 0.6 & 38.8 $\pm$ 0.2 & 44.3 $\pm$ 0.8 & 44.6 $\pm$ 0.3 & 44.7 $\pm$ 0.4 & 44.0 $\pm$ 0.8 & 43.6 $\pm$ 0.7 & 44.1 $\pm$ 0.9 & 37.5 \\
 & RAMBO & 70.4 $\pm$ 1.9 & 71.1 $\pm$ 0.8 & 71.7 $\pm$ 2.2 & 70.3 $\pm$ 2.5 & 69.6 $\pm$ 1.2 & 68.9 $\pm$ 1.3 & \worst{66.6 $\pm$ 0.4} & 70.2 $\pm$ 2.2 & 69.6 $\pm$ 0.9 & 70.4 $\pm$ 1.6 & 69.5 $\pm$ 1.8 & 70.8 $\pm$ 1.5 & 68.0 $\pm$ 1.1 & 66.6 \\
 & RAMBO (FT) & 69.5 $\pm$ 1.0 & 69.6 $\pm$ 1.9 & 71.1 $\pm$ 0.8 & 69.7 $\pm$ 0.1 & 68.5 $\pm$ 0.3 & 67.9 $\pm$ 0.8 & \worst{65.9 $\pm$ 0.5} & 69.2 $\pm$ 1.3 & 69.5 $\pm$ 1.4 & 69.6 $\pm$ 1.1 & 69.2 $\pm$ 0.6 & 69.2 $\pm$ 0.3 & 70.0 $\pm$ 0.5 & 65.9 \\
 & Mobile & 72.7 $\pm$ 3.4 & \textbf{74.9 $\pm$ 3.2} & 75.1 $\pm$ 4.3 & 73.5 $\pm$ 2.8 & 70.4 $\pm$ 3.5 & 68.7 $\pm$ 2.7 & \worst{66.1 $\pm$ 2.3} & 72.5 $\pm$ 3.5 & 72.9 $\pm$ 3.4 & 72.6 $\pm$ 3.0 & 71.7 $\pm$ 2.9 & 73.1 $\pm$ 4.0 & 71.9 $\pm$ 4.5 & 66.1 \\
 & Mobile (FT) & \textbf{73.5 $\pm$ 3.5} & 74.2 $\pm$ 3.5 & 75.8 $\pm$ 4.1 & \textbf{74.8 $\pm$ 4.2} & \textbf{72.2 $\pm$ 3.8} & 68.3 $\pm$ 4.6 & \worst{65.9 $\pm$ 3.7} & \textbf{73.3 $\pm$ 3.6} & \textbf{72.9 $\pm$ 3.8} & 72.6 $\pm$ 3.0 & \textbf{74.0 $\pm$ 4.1} & \textbf{73.6 $\pm$ 3.4} & 73.4 $\pm$ 4.5 & 65.9 \\
 & \textbf{GIRO} (VAE) & 56.9 $\pm$ 1.3 & 59.4 $\pm$ 1.8 & 58.4 $\pm$ 1.2 & 57.6 $\pm$ 1.2 & 56.5 $\pm$ 1.2 & 56.0 $\pm$ 1.1 & \worst{55.6 $\pm$ 1.0} & 56.5 $\pm$ 1.3 & 56.6 $\pm$ 1.3 & 56.7 $\pm$ 1.3 & 57.1 $\pm$ 1.1 & 57.2 $\pm$ 1.3 & 57.3 $\pm$ 1.4 & 55.6 \\
 & \textbf{GIRO} (VAE, FT) & 62.6 $\pm$ 1.4 & 65.4 $\pm$ 1.3 & 63.3 $\pm$ 1.5 & 62.7 $\pm$ 1.7 & 61.7 $\pm$ 1.2 & 60.8 $\pm$ 1.1 & \worst{58.8 $\pm$ 0.5} & 61.5 $\pm$ 1.6 & 62.0 $\pm$ 1.4 & 62.3 $\pm$ 1.4 & 62.8 $\pm$ 1.4 & 63.0 $\pm$ 1.3 & 63.6 $\pm$ 1.1 & 58.8 \\
\midrule
HC-ME & Model-based SAC & 86.3 $\pm$ 1.7 & \worst{55.1 $\pm$ 0.3} & 79.4 $\pm$ 8.9 & 85.3 $\pm$ 1.7 & 92.9 $\pm$ 4.1 & 92.3 $\pm$ 1.0 & 81.1 $\pm$ 1.7 & 87.0 $\pm$ 3.0 & 91.1 $\pm$ 2.8 & 92.3 $\pm$ 3.0 & 89.8 $\pm$ 5.9 & 90.1 $\pm$ 1.0 & 89.8 $\pm$ 4.4 & 55.1 \\
 & CQL & 91.8 $\pm$ 1.1 & \worst{57.2 $\pm$ 13.4} & 86.3 $\pm$ 9.4 & 90.1 $\pm$ 4.5 & 89.7 $\pm$ 2.7 & 84.7 $\pm$ 4.2 & 76.5 $\pm$ 2.1 & 88.6 $\pm$ 3.7 & 91.2 $\pm$ 1.3 & 90.3 $\pm$ 2.1 & 91.8 $\pm$ 1.4 & 92.3 $\pm$ 1.1 & 91.9 $\pm$ 2.3 & 57.2 \\
 & MOPO & 83.3 $\pm$ 8.3 & \worst{53.8 $\pm$ 7.9} & 77.8 $\pm$ 7.8 & 72.5 $\pm$ 14.5 & 71.6 $\pm$ 14.1 & 79.4 $\pm$ 15.4 & 82.0 $\pm$ 7.5 & 75.5 $\pm$ 7.8 & 78.1 $\pm$ 0.8 & 76.4 $\pm$ 12.8 & 73.1 $\pm$ 7.9 & 70.2 $\pm$ 17.3 & 75.5 $\pm$ 11.9 & 53.8 \\
 & IQL & 88.3 $\pm$ 2.1 & \worst{53.4 $\pm$ 2.8} & 73.5 $\pm$ 2.9 & 88.8 $\pm$ 1.6 & 87.9 $\pm$ 1.2 & 86.6 $\pm$ 0.6 & 69.2 $\pm$ 0.3 & 87.5 $\pm$ 2.8 & 89.9 $\pm$ 2.0 & 90.9 $\pm$ 1.4 & 91.1 $\pm$ 1.2 & 89.8 $\pm$ 2.9 & 82.9 $\pm$ 1.1 & 53.4 \\
 & RAMBO & 97.1 $\pm$ 3.5 & \worst{66.8 $\pm$ 6.8} & 91.1 $\pm$ 4.5 & 95.4 $\pm$ 6.1 & 97.0 $\pm$ 7.1 & 95.3 $\pm$ 1.3 & 83.2 $\pm$ 6.8 & 100.6 $\pm$ 6.1 & 100.4 $\pm$ 3.8 & 96.8 $\pm$ 6.5 & 96.0 $\pm$ 3.9 & 100.3 $\pm$ 5.3 & 99.8 $\pm$ 3.2 & 66.8 \\
 & RAMBO (FT) & 100.4 $\pm$ 7.4 & \worst{83.8 $\pm$ 7.8} & \textbf{99.8 $\pm$ 2.4} & 99.9 $\pm$ 4.9 & 97.8 $\pm$ 6.2 & \textbf{97.7 $\pm$ 2.9} & \textbf{85.7 $\pm$ 6.5} & 99.0 $\pm$ 5.3 & 101.2 $\pm$ 1.9 & 102.3 $\pm$ 2.6 & \textbf{103.5 $\pm$ 2.4} & 99.1 $\pm$ 6.9 & \textbf{103.4 $\pm$ 2.7} & \textbf{83.8} \\
 & Mobile & 100.5 $\pm$ 1.6 & 83.4 $\pm$ 3.1 & 97.4 $\pm$ 0.7 & 99.7 $\pm$ 0.6 & \textbf{101.6 $\pm$ 1.3} & 95.5 $\pm$ 1.4 & \worst{78.6 $\pm$ 2.9} & 99.9 $\pm$ 1.5 & 101.0 $\pm$ 2.0 & 100.9 $\pm$ 1.7 & 98.4 $\pm$ 1.3 & 100.5 $\pm$ 1.7 & 98.9 $\pm$ 0.9 & 78.6 \\
 & Mobile (FT) & \textbf{101.6 $\pm$ 1.9} & \textbf{85.1 $\pm$ 2.8} & 98.3 $\pm$ 0.9 & \textbf{101.8 $\pm$ 0.2} & 101.6 $\pm$ 1.3 & 96.2 $\pm$ 4.5 & \worst{75.2 $\pm$ 2.1} & \textbf{102.0 $\pm$ 1.2} & \textbf{102.7 $\pm$ 1.0} & \textbf{103.3 $\pm$ 1.1} & 102.5 $\pm$ 1.9 & \textbf{101.5 $\pm$ 1.9} & 100.4 $\pm$ 3.0 & 75.2 \\
 & \textbf{GIRO} (VAE) & 86.4 $\pm$ 5.4 & \worst{59.3 $\pm$ 5.5} & 77.0 $\pm$ 3.6 & 73.7 $\pm$ 8.7 & 89.9 $\pm$ 1.8 & 84.9 $\pm$ 3.0 & 83.5 $\pm$ 2.7 & 89.1 $\pm$ 1.5 & 87.2 $\pm$ 1.8 & 89.6 $\pm$ 2.7 & 88.4 $\pm$ 5.0 & 86.1 $\pm$ 3.4 & 85.0 $\pm$ 8.2 & 59.3 \\
 & \textbf{GIRO} (VAE, FT) & 94.6 $\pm$ 1.9 & \worst{57.1 $\pm$ 7.6} & 81.2 $\pm$ 8.5 & 93.8 $\pm$ 3.7 & 92.8 $\pm$ 1.7 & 90.7 $\pm$ 3.4 & 81.7 $\pm$ 3.1 & 96.5 $\pm$ 1.8 & 94.0 $\pm$ 3.0 & 96.1 $\pm$ 0.9 & 92.4 $\pm$ 0.5 & 96.9 $\pm$ 1.3 & 92.2 $\pm$ 4.8 & 57.1 \\
\midrule
Hopper-M & Model-based SAC & 66.3 $\pm$ 46.3 & 71.4 $\pm$ 49.9 & 68.4 $\pm$ 47.9 & 68.5 $\pm$ 47.9 & 57.8 $\pm$ 40.4 & 34.5 $\pm$ 23.8 & 30.9 $\pm$ 21.4 & 23.5 $\pm$ 18.0 & 61.0 $\pm$ 42.8 & 55.8 $\pm$ 41.3 & 56.9 $\pm$ 40.2 & 33.4 $\pm$ 23.8 & \worst{21.1 $\pm$ 14.4} & 21.1 \\
 & CQL & 58.6 $\pm$ 1.6 & 91.3 $\pm$ 7.5 & 77.2 $\pm$ 9.0 & 68.4 $\pm$ 3.9 & 55.9 $\pm$ 2.0 & 50.5 $\pm$ 2.3 & 43.7 $\pm$ 1.0 & 47.7 $\pm$ 1.9 & 53.8 $\pm$ 2.6 & 59.1 $\pm$ 2.6 & 49.3 $\pm$ 1.2 & 38.6 $\pm$ 1.4 & \worst{25.1 $\pm$ 0.9} & 25.1 \\
 & MOPO & 63.0 $\pm$ 37.1 & 30.4 $\pm$ 23.0 & 59.2 $\pm$ 34.9 & 71.9 $\pm$ 43.1 & 39.4 $\pm$ 21.0 & 30.6 $\pm$ 14.2 & \worst{18.2 $\pm$ 2.7} & 25.1 $\pm$ 10.9 & 34.6 $\pm$ 21.9 & 46.0 $\pm$ 24.9 & 64.3 $\pm$ 38.1 & 38.4 $\pm$ 23.5 & 19.1 $\pm$ 5.6 & 18.2 \\
 & IQL & 70.5 $\pm$ 1.6 & 100.2 $\pm$ 1.6 & 87.8 $\pm$ 3.6 & 84.8 $\pm$ 5.2 & 60.5 $\pm$ 6.6 & 52.0 $\pm$ 3.1 & 44.6 $\pm$ 3.0 & 50.8 $\pm$ 9.0 & 72.6 $\pm$ 5.4 & 72.4 $\pm$ 3.0 & 57.3 $\pm$ 4.3 & 58.6 $\pm$ 8.0 & \worst{27.7 $\pm$ 3.4} & 27.7 \\
 & RAMBO & 69.6 $\pm$ 38.3 & 47.2 $\pm$ 41.2 & 76.1 $\pm$ 42.2 & 75.8 $\pm$ 42.1 & 70.0 $\pm$ 27.9 & 82.7 $\pm$ 11.7 & 60.4 $\pm$ 30.4 & 57.9 $\pm$ 30.0 & 65.4 $\pm$ 27.4 & 66.7 $\pm$ 32.9 & 70.2 $\pm$ 38.2 & 83.6 $\pm$ 7.4 & \worst{29.7 $\pm$ 2.6} & 29.7 \\
 & RAMBO (FT) & 86.9 $\pm$ 25.6 & 89.0 $\pm$ 25.0 & 101.9 $\pm$ 6.6 & 95.5 $\pm$ 17.5 & 79.7 $\pm$ 25.9 & 75.0 $\pm$ 25.1 & 69.3 $\pm$ 26.7 & 51.8 $\pm$ 29.0 & 73.9 $\pm$ 24.7 & 83.6 $\pm$ 26.8 & 92.5 $\pm$ 17.9 & 73.8 $\pm$ 26.1 & \worst{32.7 $\pm$ 1.2} & 32.7 \\
 & Mobile & \textbf{103.6 $\pm$ 0.5} & \textbf{104.4 $\pm$ 1.1} & \textbf{104.1 $\pm$ 0.9} & \textbf{104.1 $\pm$ 0.8} & 101.2 $\pm$ 4.2 & 98.1 $\pm$ 8.1 & 54.9 $\pm$ 34.6 & 24.5 $\pm$ 2.5 & 58.5 $\pm$ 30.5 & 82.4 $\pm$ 29.0 & \textbf{105.8 $\pm$ 0.6} & \textbf{108.4 $\pm$ 0.7} & \worst{22.8 $\pm$ 8.2} & 22.8 \\
 & Mobile (FT) & 103.0 $\pm$ 1.1 & 103.5 $\pm$ 1.6 & 103.3 $\pm$ 1.2 & 102.7 $\pm$ 1.7 & \textbf{103.2 $\pm$ 0.6} & \textbf{101.6 $\pm$ 2.2} & 89.4 $\pm$ 10.2 & \worst{25.4 $\pm$ 1.3} & 75.5 $\pm$ 36.4 & 98.2 $\pm$ 6.1 & 104.9 $\pm$ 0.8 & 107.8 $\pm$ 1.0 & 26.6 $\pm$ 1.0 & 25.4 \\
 & \textbf{GIRO} (VAE) & 99.7 $\pm$ 1.4 & 97.2 $\pm$ 1.4 & 99.2 $\pm$ 1.4 & 99.5 $\pm$ 1.4 & 99.9 $\pm$ 1.6 & 100.2 $\pm$ 1.7 & 100.5 $\pm$ 2.2 & \textbf{97.4 $\pm$ 1.1} & 100.1 $\pm$ 2.0 & 100.3 $\pm$ 2.2 & 97.9 $\pm$ 1.4 & 71.6 $\pm$ 19.9 & \worst{30.6 $\pm$ 3.9} & 30.6 \\
 & \textbf{GIRO} (VAE, FT) & 100.9 $\pm$ 1.0 & 99.6 $\pm$ 0.8 & 100.4 $\pm$ 0.8 & 100.7 $\pm$ 0.9 & 101.2 $\pm$ 1.3 & 101.1 $\pm$ 1.3 & \textbf{101.3 $\pm$ 1.6} & 97.0 $\pm$ 0.5 & \textbf{100.6 $\pm$ 1.2} & \textbf{101.3 $\pm$ 1.3} & 98.4 $\pm$ 0.9 & 87.0 $\pm$ 12.7 & \worst{\textbf{35.7 $\pm$ 7.7}} & \textbf{35.7} \\
\midrule
Hopper-MR & Model-based SAC & 37.0 $\pm$ 1.7 & 95.4 $\pm$ 8.6 & 47.3 $\pm$ 11.8 & 37.9 $\pm$ 2.1 & 44.4 $\pm$ 5.9 & 61.0 $\pm$ 7.7 & 42.5 $\pm$ 4.4 & 45.7 $\pm$ 1.6 & 55.7 $\pm$ 2.1 & 47.8 $\pm$ 9.3 & 35.9 $\pm$ 2.5 & 38.8 $\pm$ 4.5 & \worst{29.2 $\pm$ 5.3} & 29.2 \\
 & CQL & 96.9 $\pm$ 4.9 & 98.2 $\pm$ 1.9 & 100.5 $\pm$ 0.8 & 98.3 $\pm$ 1.1 & 91.9 $\pm$ 6.6 & 80.7 $\pm$ 7.7 & 66.2 $\pm$ 15.5 & 78.3 $\pm$ 8.7 & 89.6 $\pm$ 5.6 & 91.7 $\pm$ 3.1 & 70.0 $\pm$ 28.1 & 31.1 $\pm$ 2.8 & \worst{25.7 $\pm$ 1.8} & 25.7 \\
 & MOPO & 88.5 $\pm$ 22.1 & \textbf{106.0 $\pm$ 1.1} & \textbf{105.8 $\pm$ 1.0} & 94.8 $\pm$ 13.7 & \textbf{102.9 $\pm$ 1.4} & 90.2 $\pm$ 18.1 & 56.9 $\pm$ 29.8 & 65.3 $\pm$ 26.6 & 82.6 $\pm$ 27.2 & \textbf{103.7 $\pm$ 0.7} & 101.2 $\pm$ 6.5 & \textbf{104.6 $\pm$ 3.6} & \worst{23.4 $\pm$ 8.0} & 23.4 \\
 & IQL & 94.3 $\pm$ 8.7 & 91.1 $\pm$ 4.7 & 97.1 $\pm$ 4.1 & 98.0 $\pm$ 3.1 & 83.6 $\pm$ 17.3 & 79.6 $\pm$ 13.7 & 41.1 $\pm$ 3.9 & 51.8 $\pm$ 3.9 & 89.9 $\pm$ 13.0 & 94.3 $\pm$ 7.7 & 78.3 $\pm$ 14.0 & 30.0 $\pm$ 1.9 & \worst{26.4 $\pm$ 1.7} & 26.4 \\
 & RAMBO & 89.5 $\pm$ 17.6 & 98.0 $\pm$ 7.8 & 96.6 $\pm$ 8.8 & 90.6 $\pm$ 16.8 & 83.9 $\pm$ 25.3 & 66.6 $\pm$ 24.5 & 79.2 $\pm$ 27.5 & 54.5 $\pm$ 24.6 & 77.4 $\pm$ 25.9 & 84.5 $\pm$ 23.7 & 90.9 $\pm$ 17.3 & 86.3 $\pm$ 16.9 & \worst{37.1 $\pm$ 2.9} & 37.1 \\
 & RAMBO (FT) & 76.4 $\pm$ 14.3 & 105.7 $\pm$ 1.4 & 84.9 $\pm$ 15.9 & 74.7 $\pm$ 3.8 & 62.4 $\pm$ 19.5 & 45.4 $\pm$ 5.0 & 35.3 $\pm$ 2.2 & 51.5 $\pm$ 11.1 & 40.3 $\pm$ 4.1 & 77.2 $\pm$ 11.5 & 61.2 $\pm$ 2.9 & 67.0 $\pm$ 9.2 & \worst{22.8 $\pm$ 3.4} & 22.8 \\
 & Mobile & \textbf{104.8 $\pm$ 1.4} & 73.6 $\pm$ 46.4 & 86.6 $\pm$ 28.1 & \textbf{105.2 $\pm$ 1.2} & 96.8 $\pm$ 11.3 & 82.5 $\pm$ 30.3 & 36.5 $\pm$ 3.8 & 50.9 $\pm$ 13.3 & 81.8 $\pm$ 29.2 & 95.2 $\pm$ 12.2 & \textbf{104.4 $\pm$ 3.0} & 47.8 $\pm$ 43.3 & \worst{22.1 $\pm$ 2.4} & 22.1 \\
 & Mobile (FT) & 77.0 $\pm$ 39.3 & 54.5 $\pm$ 36.4 & 77.5 $\pm$ 39.4 & 76.6 $\pm$ 39.9 & 92.6 $\pm$ 16.5 & 75.5 $\pm$ 26.0 & 37.7 $\pm$ 6.1 & 37.2 $\pm$ 6.7 & 73.2 $\pm$ 30.3 & 102.0 $\pm$ 2.3 & 77.2 $\pm$ 41.0 & 56.1 $\pm$ 37.7 & \worst{23.7 $\pm$ 0.6} & 23.7 \\
 & \textbf{GIRO} (VAE) & 98.4 $\pm$ 2.0 & 98.2 $\pm$ 2.3 & 98.5 $\pm$ 2.0 & 98.4 $\pm$ 2.0 & 98.5 $\pm$ 2.0 & 98.5 $\pm$ 2.0 & 98.2 $\pm$ 1.9 & 96.1 $\pm$ 2.1 & 97.6 $\pm$ 2.4 & 97.9 $\pm$ 2.1 & 99.9 $\pm$ 1.8 & 102.3 $\pm$ 1.8 & \worst{51.7 $\pm$ 22.2} & 51.7 \\
 & \textbf{GIRO} (VAE, FT) & 100.4 $\pm$ 2.0 & 101.2 $\pm$ 2.3 & 100.9 $\pm$ 2.2 & 100.7 $\pm$ 2.1 & 100.1 $\pm$ 1.9 & \textbf{100.0 $\pm$ 1.8} & \textbf{99.5 $\pm$ 1.4} & \textbf{96.5 $\pm$ 1.2} & \textbf{98.8 $\pm$ 2.0} & 99.6 $\pm$ 2.0 & 101.8 $\pm$ 1.9 & 104.1 $\pm$ 1.3 & \worst{\textbf{54.8 $\pm$ 28.0}} & \textbf{54.8} \\
\midrule
Hopper-ME & Model-based SAC & 90.0 $\pm$ 24.6 & 111.9 $\pm$ 1.9 & 105.1 $\pm$ 7.5 & 79.6 $\pm$ 22.1 & 63.4 $\pm$ 14.4 & 70.5 $\pm$ 16.7 & \worst{49.3 $\pm$ 5.7} & 56.6 $\pm$ 16.6 & 72.1 $\pm$ 23.9 & 76.6 $\pm$ 23.9 & 82.4 $\pm$ 18.6 & 68.1 $\pm$ 6.5 & 59.7 $\pm$ 16.4 & 49.3 \\
 & CQL & 108.5 $\pm$ 1.7 & 39.3 $\pm$ 24.6 & 81.4 $\pm$ 1.4 & 106.8 $\pm$ 3.8 & 100.5 $\pm$ 5.9 & 73.1 $\pm$ 10.4 & \worst{26.9 $\pm$ 4.3} & 32.3 $\pm$ 4.0 & 95.0 $\pm$ 6.6 & 105.6 $\pm$ 4.1 & 102.2 $\pm$ 7.5 & 64.5 $\pm$ 16.6 & 33.9 $\pm$ 4.8 & 26.9 \\
 & MOPO & 75.0 $\pm$ 51.0 & \textbf{114.5 $\pm$ 0.9} & 100.5 $\pm$ 18.0 & 78.7 $\pm$ 47.3 & 74.3 $\pm$ 50.6 & 62.4 $\pm$ 44.9 & 29.9 $\pm$ 31.9 & \worst{28.0 $\pm$ 19.6} & 41.9 $\pm$ 47.5 & 74.6 $\pm$ 49.7 & 86.8 $\pm$ 36.0 & 88.0 $\pm$ 36.4 & 62.4 $\pm$ 46.6 & 28.0 \\
 & IQL & 103.7 $\pm$ 9.6 & 45.6 $\pm$ 15.9 & 92.5 $\pm$ 8.7 & 87.7 $\pm$ 18.8 & 84.2 $\pm$ 11.0 & 39.2 $\pm$ 1.9 & \worst{22.2 $\pm$ 6.0} & 31.1 $\pm$ 7.6 & 67.7 $\pm$ 16.0 & 89.7 $\pm$ 11.3 & 95.6 $\pm$ 16.1 & 57.6 $\pm$ 16.0 & 33.3 $\pm$ 8.2 & 22.2 \\
 & RAMBO & 102.7 $\pm$ 3.1 & 99.8 $\pm$ 5.1 & 102.9 $\pm$ 2.5 & 102.9 $\pm$ 3.0 & 102.1 $\pm$ 3.0 & 100.8 $\pm$ 3.4 & 89.7 $\pm$ 15.5 & 90.7 $\pm$ 9.9 & 99.3 $\pm$ 1.0 & 101.3 $\pm$ 2.0 & 104.4 $\pm$ 4.2 & 107.1 $\pm$ 5.3 & \worst{61.0 $\pm$ 27.5} & 61.0 \\
 & RAMBO (FT) & 98.5 $\pm$ 18.8 & 84.5 $\pm$ 43.8 & \textbf{113.9 $\pm$ 1.4} & 107.6 $\pm$ 9.2 & 92.7 $\pm$ 28.1 & 75.0 $\pm$ 28.6 & 54.0 $\pm$ 21.4 & 47.4 $\pm$ 7.7 & 86.1 $\pm$ 29.8 & 96.2 $\pm$ 21.4 & 82.0 $\pm$ 18.6 & 53.2 $\pm$ 8.8 & \worst{47.2 $\pm$ 6.1} & 47.2 \\
 & Mobile & \textbf{112.4 $\pm$ 0.2} & 82.5 $\pm$ 45.3 & 87.3 $\pm$ 37.1 & 111.7 $\pm$ 1.6 & \textbf{111.7 $\pm$ 0.4} & 97.7 $\pm$ 17.1 & \worst{24.3 $\pm$ 11.5} & \textbf{103.7 $\pm$ 3.1} & \textbf{109.3 $\pm$ 0.5} & 110.6 $\pm$ 0.4 & 112.8 $\pm$ 2.0 & 85.9 $\pm$ 27.3 & 59.7 $\pm$ 14.0 & 24.3 \\
 & Mobile (FT) & 112.2 $\pm$ 0.8 & 82.9 $\pm$ 44.1 & 113.5 $\pm$ 1.1 & \textbf{113.0 $\pm$ 1.1} & 109.2 $\pm$ 3.4 & 74.3 $\pm$ 43.1 & \worst{40.9 $\pm$ 8.4} & 95.7 $\pm$ 10.9 & 107.7 $\pm$ 2.1 & \textbf{110.6 $\pm$ 0.5} & \textbf{113.9 $\pm$ 1.3} & \textbf{115.2 $\pm$ 1.9} & 101.4 $\pm$ 17.6 & 40.9 \\
 & \textbf{GIRO} (VAE) & 91.5 $\pm$ 8.4 & 95.1 $\pm$ 22.3 & 104.6 $\pm$ 6.6 & 97.4 $\pm$ 10.0 & 82.4 $\pm$ 14.4 & 68.6 $\pm$ 24.9 & 40.4 $\pm$ 2.5 & \worst{37.5 $\pm$ 3.0} & 65.8 $\pm$ 25.5 & 84.7 $\pm$ 15.7 & 87.4 $\pm$ 13.2 & 64.4 $\pm$ 9.3 & 43.4 $\pm$ 7.2 & 37.5 \\
 & \textbf{GIRO} (VAE, FT) & 105.8 $\pm$ 1.4 & 103.9 $\pm$ 2.9 & 106.7 $\pm$ 2.0 & 106.3 $\pm$ 1.8 & 105.6 $\pm$ 1.3 & \textbf{106.0 $\pm$ 1.1} & \textbf{106.1 $\pm$ 0.8} & \worst{102.6 $\pm$ 1.5} & 104.9 $\pm$ 1.9 & 105.2 $\pm$ 1.2 & 106.4 $\pm$ 1.8 & 108.9 $\pm$ 3.7 & \textbf{103.7 $\pm$ 8.2} & \textbf{102.6} \\
\midrule
Walker2d-M & Model-based SAC & 87.0 $\pm$ 18.1 & 82.7 $\pm$ 29.0 & 84.9 $\pm$ 23.5 & 85.9 $\pm$ 20.9 & 71.4 $\pm$ 10.7 & 54.6 $\pm$ 35.4 & \worst{28.8 $\pm$ 15.6} & 70.1 $\pm$ 32.7 & 83.6 $\pm$ 21.8 & 73.8 $\pm$ 33.5 & 76.9 $\pm$ 21.4 & 83.3 $\pm$ 15.1 & 75.3 $\pm$ 23.5 & 28.8 \\
 & CQL & 83.8 $\pm$ 0.5 & 79.7 $\pm$ 1.3 & 82.1 $\pm$ 0.5 & 83.3 $\pm$ 0.4 & 84.7 $\pm$ 0.9 & 83.5 $\pm$ 1.1 & \worst{56.8 $\pm$ 24.3} & 82.5 $\pm$ 0.4 & 82.0 $\pm$ 0.4 & 83.1 $\pm$ 0.4 & 83.8 $\pm$ 0.8 & 84.7 $\pm$ 0.9 & 82.6 $\pm$ 0.7 & 56.8 \\
 & MOPO & 85.0 $\pm$ 2.9 & 81.4 $\pm$ 1.3 & 81.7 $\pm$ 2.2 & 82.5 $\pm$ 2.3 & 87.7 $\pm$ 2.4 & 88.0 $\pm$ 2.6 & \worst{57.9 $\pm$ 28.1} & 84.1 $\pm$ 2.9 & 82.9 $\pm$ 2.8 & 84.7 $\pm$ 2.9 & 87.7 $\pm$ 2.8 & \textbf{91.0 $\pm$ 1.7} & \textbf{88.8 $\pm$ 2.5} & 57.9 \\
 & IQL & 80.2 $\pm$ 2.2 & 80.7 $\pm$ 1.1 & 79.9 $\pm$ 4.2 & 81.8 $\pm$ 1.0 & 82.1 $\pm$ 0.9 & 81.8 $\pm$ 3.6 & \worst{49.8 $\pm$ 8.3} & 77.9 $\pm$ 1.7 & 75.0 $\pm$ 1.9 & 80.8 $\pm$ 3.4 & 80.3 $\pm$ 0.9 & 80.2 $\pm$ 2.9 & 76.6 $\pm$ 5.6 & 49.8 \\
 & RAMBO & 86.7 $\pm$ 0.7 & 85.3 $\pm$ 1.1 & 86.0 $\pm$ 0.8 & 86.3 $\pm$ 1.2 & 87.2 $\pm$ 0.5 & 87.5 $\pm$ 1.4 & 85.9 $\pm$ 3.3 & 86.4 $\pm$ 1.3 & 86.6 $\pm$ 1.6 & 86.4 $\pm$ 1.7 & 86.6 $\pm$ 0.4 & 86.5 $\pm$ 0.8 & \worst{84.3 $\pm$ 1.8} & 84.3 \\
 & RAMBO (FT) & 86.9 $\pm$ 1.7 & 83.1 $\pm$ 2.8 & 85.3 $\pm$ 1.3 & 85.9 $\pm$ 1.3 & 87.3 $\pm$ 1.1 & 87.1 $\pm$ 0.4 & \worst{78.4 $\pm$ 12.5} & 86.7 $\pm$ 1.3 & 86.2 $\pm$ 1.4 & 86.4 $\pm$ 1.5 & 86.3 $\pm$ 1.6 & 85.6 $\pm$ 1.1 & 85.2 $\pm$ 0.4 & 78.4 \\
 & Mobile & \textbf{87.8 $\pm$ 2.6} & \textbf{86.3 $\pm$ 1.1} & \textbf{88.0 $\pm$ 2.5} & 88.7 $\pm$ 3.0 & 80.9 $\pm$ 12.7 & 65.0 $\pm$ 31.1 & \worst{36.8 $\pm$ 25.5} & 89.0 $\pm$ 1.9 & 89.2 $\pm$ 1.7 & \textbf{89.8 $\pm$ 2.3} & \textbf{89.1 $\pm$ 3.1} & 75.6 $\pm$ 4.8 & 70.4 $\pm$ 27.7 & 36.8 \\
 & Mobile (FT) & 69.6 $\pm$ 28.2 & 86.1 $\pm$ 1.0 & 87.6 $\pm$ 1.3 & \textbf{89.1 $\pm$ 1.1} & 67.3 $\pm$ 31.6 & 69.2 $\pm$ 25.9 & \worst{48.8 $\pm$ 30.2} & \textbf{89.5 $\pm$ 0.9} & \textbf{89.5 $\pm$ 0.9} & 89.7 $\pm$ 1.1 & 67.4 $\pm$ 32.4 & 50.5 $\pm$ 27.2 & 59.0 $\pm$ 29.8 & 48.8 \\
 & \textbf{GIRO} (VAE) & 84.1 $\pm$ 0.8 & 79.2 $\pm$ 1.6 & 82.9 $\pm$ 2.6 & 83.9 $\pm$ 1.4 & 85.1 $\pm$ 0.9 & 85.7 $\pm$ 0.6 & \worst{65.8 $\pm$ 28.5} & 84.6 $\pm$ 0.9 & 84.4 $\pm$ 0.8 & 83.9 $\pm$ 0.6 & 84.2 $\pm$ 0.7 & 84.1 $\pm$ 0.6 & 81.9 $\pm$ 1.5 & 65.8 \\
 & \textbf{GIRO} (VAE, FT) & 87.4 $\pm$ 2.1 & \worst{84.4 $\pm$ 2.7} & 86.5 $\pm$ 2.3 & 86.8 $\pm$ 1.6 & \textbf{88.5 $\pm$ 1.6} & \textbf{88.5 $\pm$ 0.4} & \textbf{87.0 $\pm$ 2.3} & 87.8 $\pm$ 3.1 & 87.8 $\pm$ 2.6 & 87.4 $\pm$ 2.6 & 87.3 $\pm$ 1.5 & 86.2 $\pm$ 2.4 & 84.8 $\pm$ 2.8 & \textbf{84.4} \\
\midrule
Walker2d-MR & Model-based SAC & 83.2 $\pm$ 3.2 & 87.4 $\pm$ 4.0 & 87.3 $\pm$ 2.7 & 85.8 $\pm$ 5.3 & 85.5 $\pm$ 3.7 & 86.4 $\pm$ 2.1 & 78.7 $\pm$ 4.6 & \worst{78.0 $\pm$ 8.0} & 84.5 $\pm$ 5.1 & 81.2 $\pm$ 6.4 & 84.3 $\pm$ 5.2 & 84.2 $\pm$ 1.2 & 78.9 $\pm$ 4.9 & 78.0 \\
 & CQL & 75.8 $\pm$ 15.9 & 84.1 $\pm$ 1.4 & 77.9 $\pm$ 8.6 & 80.2 $\pm$ 7.9 & 66.7 $\pm$ 22.3 & 53.3 $\pm$ 25.8 & \worst{50.6 $\pm$ 0.7} & 73.4 $\pm$ 11.4 & 81.3 $\pm$ 7.3 & 77.9 $\pm$ 5.8 & 74.0 $\pm$ 18.8 & 72.3 $\pm$ 24.4 & 64.0 $\pm$ 27.6 & 50.6 \\
 & MOPO & 81.1 $\pm$ 10.2 & 76.1 $\pm$ 8.9 & 77.7 $\pm$ 11.1 & 81.3 $\pm$ 9.4 & 75.4 $\pm$ 15.4 & 76.8 $\pm$ 13.7 & \worst{57.3 $\pm$ 4.3} & 86.2 $\pm$ 7.3 & 85.0 $\pm$ 7.6 & 81.0 $\pm$ 9.2 & 84.5 $\pm$ 9.3 & 82.4 $\pm$ 13.6 & 71.5 $\pm$ 20.9 & 57.3 \\
 & IQL & 83.1 $\pm$ 6.4 & 78.7 $\pm$ 7.2 & 76.0 $\pm$ 10.7 & 73.8 $\pm$ 9.4 & 73.8 $\pm$ 7.2 & 76.8 $\pm$ 8.2 & \worst{51.7 $\pm$ 8.5} & 77.3 $\pm$ 9.2 & 74.4 $\pm$ 10.6 & 76.2 $\pm$ 12.6 & 77.0 $\pm$ 8.2 & 76.6 $\pm$ 14.5 & 82.5 $\pm$ 3.7 & 51.7 \\
 & RAMBO & 70.5 $\pm$ 9.6 & \worst{63.8 $\pm$ 19.1} & 70.9 $\pm$ 11.2 & 74.2 $\pm$ 6.0 & 72.3 $\pm$ 8.4 & 73.7 $\pm$ 6.7 & 75.7 $\pm$ 5.6 & 76.0 $\pm$ 2.5 & 73.2 $\pm$ 4.7 & 74.1 $\pm$ 6.5 & 73.2 $\pm$ 6.3 & 73.4 $\pm$ 5.7 & 71.0 $\pm$ 3.7 & 63.8 \\
 & RAMBO (FT) & 50.3 $\pm$ 35.2 & \worst{46.5 $\pm$ 32.7} & 50.0 $\pm$ 34.9 & 50.2 $\pm$ 35.1 & 51.1 $\pm$ 35.9 & 52.0 $\pm$ 36.7 & 49.0 $\pm$ 34.2 & 49.1 $\pm$ 34.4 & 49.2 $\pm$ 34.4 & 50.7 $\pm$ 35.4 & 51.8 $\pm$ 36.2 & 46.6 $\pm$ 34.2 & 47.9 $\pm$ 33.4 & 46.5 \\
 & Mobile & \textbf{90.1 $\pm$ 1.4} & \textbf{87.6 $\pm$ 2.6} & \textbf{88.5 $\pm$ 1.9} & \textbf{89.5 $\pm$ 2.0} & 89.7 $\pm$ 0.7 & 87.9 $\pm$ 2.6 & \worst{\textbf{84.7 $\pm$ 5.5}} & 89.8 $\pm$ 1.4 & 90.0 $\pm$ 1.4 & 89.9 $\pm$ 1.6 & 89.3 $\pm$ 1.4 & 88.9 $\pm$ 0.8 & \textbf{89.1 $\pm$ 2.2} & \textbf{84.7} \\
 & Mobile (FT) & 89.9 $\pm$ 1.2 & 82.3 $\pm$ 8.8 & \worst{73.5 $\pm$ 22.2} & 84.9 $\pm$ 6.8 & \textbf{89.8 $\pm$ 2.5} & \textbf{90.2 $\pm$ 2.7} & 79.7 $\pm$ 14.9 & \textbf{91.2 $\pm$ 2.4} & \textbf{90.6 $\pm$ 2.6} & \textbf{90.6 $\pm$ 2.4} & \textbf{90.7 $\pm$ 2.1} & \textbf{89.7 $\pm$ 0.8} & 74.7 $\pm$ 23.4 & 73.5 \\
 & \textbf{GIRO} (VAE) & 83.0 $\pm$ 4.6 & 83.4 $\pm$ 2.6 & 86.3 $\pm$ 1.6 & 85.6 $\pm$ 1.6 & 82.8 $\pm$ 6.4 & 75.2 $\pm$ 14.2 & \worst{49.2 $\pm$ 26.8} & 82.8 $\pm$ 3.7 & 83.9 $\pm$ 3.9 & 79.1 $\pm$ 8.6 & 89.3 $\pm$ 0.8 & 85.4 $\pm$ 3.0 & 85.1 $\pm$ 6.0 & 49.2 \\
 & \textbf{GIRO} (VAE, FT) & 86.7 $\pm$ 2.5 & 86.3 $\pm$ 1.9 & 86.7 $\pm$ 2.3 & 87.4 $\pm$ 2.6 & 87.5 $\pm$ 2.3 & 83.7 $\pm$ 7.0 & \worst{61.1 $\pm$ 16.8} & 86.8 $\pm$ 2.5 & 86.5 $\pm$ 2.9 & 86.9 $\pm$ 2.2 & 87.4 $\pm$ 2.2 & 87.4 $\pm$ 1.5 & 85.8 $\pm$ 1.4 & 61.1 \\
\midrule
Walker2d-ME & Model-based SAC & 98.0 $\pm$ 18.5 & 109.6 $\pm$ 2.7 & 106.7 $\pm$ 4.6 & 109.9 $\pm$ 2.4 & 111.0 $\pm$ 4.1 & 104.5 $\pm$ 8.9 & \worst{74.0 $\pm$ 45.2} & 98.6 $\pm$ 13.0 & 97.1 $\pm$ 17.1 & 102.9 $\pm$ 8.1 & 106.4 $\pm$ 9.3 & 106.7 $\pm$ 9.0 & 113.6 $\pm$ 4.8 & 74.0 \\
 & CQL & 109.6 $\pm$ 0.2 & 101.0 $\pm$ 5.3 & 108.3 $\pm$ 1.0 & 109.5 $\pm$ 1.0 & 108.8 $\pm$ 0.8 & 107.5 $\pm$ 0.3 & \worst{86.4 $\pm$ 11.7} & 108.1 $\pm$ 1.4 & 108.4 $\pm$ 0.5 & 109.1 $\pm$ 0.0 & 109.5 $\pm$ 0.5 & 109.7 $\pm$ 0.5 & 109.7 $\pm$ 0.9 & 86.4 \\
 & MOPO & 109.9 $\pm$ 2.8 & 110.9 $\pm$ 1.7 & 111.1 $\pm$ 2.8 & 106.1 $\pm$ 5.5 & 112.9 $\pm$ 2.2 & \textbf{111.9 $\pm$ 2.1} & \textbf{108.6 $\pm$ 3.2} & \worst{95.3 $\pm$ 15.5} & 109.1 $\pm$ 1.3 & 111.2 $\pm$ 2.1 & 111.2 $\pm$ 1.9 & 112.1 $\pm$ 1.6 & 110.5 $\pm$ 3.4 & \textbf{95.3} \\
 & IQL & 109.3 $\pm$ 0.7 & 97.7 $\pm$ 2.3 & 109.5 $\pm$ 0.8 & 107.6 $\pm$ 2.5 & 109.0 $\pm$ 0.2 & 107.5 $\pm$ 1.9 & \worst{84.9 $\pm$ 20.2} & 104.2 $\pm$ 6.0 & 105.2 $\pm$ 3.0 & 107.5 $\pm$ 2.1 & 108.4 $\pm$ 3.7 & 111.1 $\pm$ 0.6 & 111.9 $\pm$ 0.1 & 84.9 \\
 & RAMBO & 69.3 $\pm$ 45.1 & 72.8 $\pm$ 47.8 & 74.9 $\pm$ 48.7 & 77.1 $\pm$ 46.7 & 62.5 $\pm$ 37.0 & 54.1 $\pm$ 42.5 & \worst{47.9 $\pm$ 43.4} & 73.3 $\pm$ 40.5 & 64.5 $\pm$ 38.8 & 71.9 $\pm$ 39.7 & 68.5 $\pm$ 44.6 & 73.3 $\pm$ 47.6 & 73.3 $\pm$ 51.5 & 47.9 \\
 & RAMBO (FT) & 98.6 $\pm$ 11.9 & 74.3 $\pm$ 25.2 & 83.1 $\pm$ 15.2 & 104.4 $\pm$ 8.9 & 91.0 $\pm$ 14.4 & 86.3 $\pm$ 15.5 & \worst{65.5 $\pm$ 26.6} & 96.0 $\pm$ 18.3 & 89.6 $\pm$ 19.9 & 89.3 $\pm$ 24.8 & 85.4 $\pm$ 23.9 & 88.8 $\pm$ 20.4 & 88.2 $\pm$ 17.0 & 65.5 \\
 & Mobile & \textbf{114.8 $\pm$ 2.3} & \textbf{111.5 $\pm$ 4.2} & \textbf{112.7 $\pm$ 3.0} & \textbf{114.2 $\pm$ 2.6} & \textbf{113.5 $\pm$ 2.1} & 110.6 $\pm$ 2.6 & \worst{76.1 $\pm$ 43.3} & \textbf{114.0 $\pm$ 1.2} & \textbf{114.4 $\pm$ 1.6} & \textbf{114.6 $\pm$ 2.0} & \textbf{114.7 $\pm$ 2.7} & \textbf{114.9 $\pm$ 3.0} & 113.1 $\pm$ 0.2 & 76.1 \\
 & Mobile (FT) & 114.4 $\pm$ 1.6 & 104.5 $\pm$ 9.1 & 111.5 $\pm$ 1.8 & 113.2 $\pm$ 2.0 & 112.3 $\pm$ 2.1 & 100.5 $\pm$ 9.7 & \worst{76.1 $\pm$ 43.4} & 113.6 $\pm$ 2.0 & 113.9 $\pm$ 1.9 & 113.9 $\pm$ 1.9 & 113.6 $\pm$ 1.4 & 113.8 $\pm$ 1.2 & \textbf{113.8 $\pm$ 2.4} & 76.1 \\
 & \textbf{GIRO} (VAE) & 110.9 $\pm$ 2.7 & 109.3 $\pm$ 1.9 & 110.6 $\pm$ 2.5 & 110.5 $\pm$ 2.9 & 110.4 $\pm$ 2.0 & 87.0 $\pm$ 30.4 & \worst{63.8 $\pm$ 41.4} & 109.6 $\pm$ 2.4 & 111.1 $\pm$ 1.5 & 109.3 $\pm$ 2.4 & 110.9 $\pm$ 3.0 & 110.6 $\pm$ 3.0 & 110.0 $\pm$ 2.6 & 63.8 \\
 & \textbf{GIRO} (VAE, FT) & 110.7 $\pm$ 0.4 & 102.5 $\pm$ 10.4 & 99.8 $\pm$ 17.7 & 109.2 $\pm$ 5.7 & 111.5 $\pm$ 0.2 & 110.9 $\pm$ 0.6 & \worst{86.1 $\pm$ 16.3} & 111.5 $\pm$ 1.0 & 111.4 $\pm$ 0.5 & 111.4 $\pm$ 0.5 & 111.9 $\pm$ 0.8 & 111.6 $\pm$ 1.7 & 110.9 $\pm$ 0.5 & 86.1 \\
\bottomrule
\end{tabular}}
\end{table*}

\begin{table}[h]
\centering
\caption{Aggregate results over nine D4RL tasks under body-mass and friction scaling ($\times 0.8$--$\times 1.2$). Worst-Case Sum: sum of each task's lowest disturbed mean. Variance Sum: sum of each task's variance over the twelve disturbance means. FT: fine-tuned for 200k steps with one setting for all datasets.}

\label{tab:mass_friction_aggregate}
\begin{tabular}{lcc}
\toprule
Policy & Worst-Case Sum $\uparrow$ & Variance Sum $\downarrow$ \\
\midrule
Model-based SAC & $453.5$ & $1366.7$ \\
CQL & $408.9$ & $2078.1$ \\
MOPO & $465.6$ & $1753.2$ \\
IQL & $395.4$ & $2029.6$ \\
RAMBO & $530.5$ & $829.0$ \\
RAMBO (FT) & $515.2$ & $1466.5$ \\
Mobile & $483.6$ & $2703.2$ \\
Mobile (FT) & $499.7$ & $2241.9$ \\
\textbf{GIRO} (VAE) & $476.4$ & $1445.4$ \\
\textbf{GIRO} (VAE, FT) & $\mathbf{603.4}$ & $\mathbf{711.5}$ \\
\bottomrule
\end{tabular}
\end{table}